\PassOptionsToPackage{expansion=false}{microtype}
\documentclass{article}
\usepackage{tikz}
\usepackage{graphicx}
\usetikzlibrary{arrows.meta, positioning, calc}
\usepackage[T1]{fontenc}
\usepackage{graphicx,xcolor,url,amsfonts,amssymb,textcomp}
\usepackage{microtype}
\DeclareUnicodeCharacter{2011}{-}

\usepackage{booktabs}
\usepackage{float}
\usepackage{array}
\usepackage{multirow}
\usepackage{amsmath,amsthm}
\usepackage{bm}
\usepackage{etoc}
\usepackage{xurl}
\usepackage[hidelinks]{hyperref}
\let\appendixcontentsline\addcontentsline
\usepackage[preprint]{icml2027}
\ifdefined\ispreprint\hypersetup{pdfsubject={}}\fi

\newcolumntype{L}[1]{>{\raggedright\arraybackslash}p{#1}}
\newcolumntype{C}[1]{>{\centering\arraybackslash}p{#1}}
\newcolumntype{V}[1]{>{\raggedright\arraybackslash}m{#1}}
\newcolumntype{M}[1]{>{\centering\arraybackslash}m{#1}}
\newcommand{\domainrule}{%
  \leaders\hrule height .283em depth -.237em\hskip 0pt plus 1000fill}
\newcommand{\domgroup}[2]{%
  \multicolumn{#1}{@{}c@{}}{%
    \kern0pt\color{black!45}\domainrule\hspace{.9em}%
    {\color{black}\itshape #2}%
    \hspace{.9em}\domainrule\kern0pt}\\}

\definecolor{markerblue}{HTML}{17365D}
\newcommand{\defaulttarget}{\textcolor{markerblue}{[d]}}
\newcommand{\notarget}{\textcolor{markerblue}{\ensuremath{\times}}}
\newcommand{\stddev}[1]{\ensuremath{\,{\scriptstyle\pm #1}}}

\usepackage{subcaption}
\newcommand{\taskkey}{R -- regression, C -- classification, F -- forecasting, A -- anomaly detection.}
\icmltitlerunning{Towards a Universal Sequence Embedding}
\begin{document}
\raggedbottom
\setlength{\textfloatsep}{12pt plus 2pt minus 2pt}
\setlength{\dbltextfloatsep}{12pt plus 2pt minus 2pt}
\interfootnotelinepenalty=10000
\widowpenalty=10000
\twocolumn[
\icmltitle{Towards a Universal Sequence Embedding: A Multi-Domain, Multi-Task Benchmark for Self-Supervised Methods}
\begin{icmlauthorlist}
\icmlauthor{Egor Surkov}{appliedai}
\icmlauthor{Andrey Savochkin}{appliedai}
\icmlauthor{Grigorii Gulii}{appliedai}
\icmlauthor{Konstantin Sozykin}{appliedai}
\icmlauthor{Dmitry Osin}{appliedai}
\icmlauthor{Albert Bogdanov}{appliedai}
\icmlauthor{Aleksei Shestov}{sb}
\icmlauthor{Artem Sakhno}{sb}
\icmlauthor{Maksim Makarenko}{sb}
\icmlauthor{Andrey Savchenko}{sb}
\icmlauthor{Evgeny Burnaev}{appliedai}
\icmlauthor{Egor Shvetsov}{appliedai}
\end{icmlauthorlist}
\icmlaffiliation{appliedai}{Applied AI Institute, Moscow, Russia}
\icmlaffiliation{sb}{SB AI Lab, Moscow, Russia}
\icmlcorrespondingauthor{Egor Surkov}{\mbox{egorsurkov.ds@gmail.com}}

\icmlkeywords{Sequence embeddings, self-supervised learning, event sequences, multi-task evaluation, multi-domain benchmark, model selection, embedding fusion}
\vskip 0.3in
]
\printAffiliationsAndNotice{}

\begin{abstract}
Self-supervised learning (SSL) aims to learn reusable representations. However, existing benchmarks, particularly for event-sequence data, provide limited evidence of how effectively the same pretrained encoder can serve multiple downstream tasks. The focus on individual domains also limits comparisons of SSL objectives across different types of sequential data. We introduce a benchmark spanning 12 datasets, four domains, and 42 dataset–task settings. Using this benchmark, we evaluate seven SSL methods alongside two types of non-pretrained baselines, using one multi-objective hyperparameter search per SSL method and dataset. This comprehensive evaluation enables a detailed analysis of how learned representations transfer across tasks and how SSL models can be selected. We find that neither the SSL loss nor the evaluated label-free metrics enable reliable selection of the best checkpoint along the pretraining trajectory. An encoder selected for one downstream task does not consistently perform best on others. We therefore investigate whether combining representations selected for different tasks can improve their cross-task utility. For some encoder pairs, a single fusion procedure yields higher mean scores than both encoders on all four tasks without exceeding the dimensionality of the larger input embedding.

\end{abstract}

\section{Introduction}
\label{sec:intro}
Self-supervised learning (SSL) is an important approach to learning representations of sequential data, with methods developed for transactions, recommender systems, time series, and text~\citep{coles2022,pragma2026,transactiongpt2025,fadeev2025lattelearningalignedtransactions,bert4rec2019,unisrec2022,wei2026fusionalignmentenhancementlarge,ts2vec2022,moment2024,dutta2025timeembedunlockingfoundation,zhang2025qwen3embeddingadvancingtext}. These methods use different pretraining objectives, including contrastive learning~\citep{coles2022}, masked modelling~\citep{pragma2026}, next-token prediction~\citep{shestov2025llm4es}, and latent prediction~\citep{dutta2025timeembedunlockingfoundation}. Previous results often guide the choice of an SSL method for a new application. Yet most evaluations cover a limited set of downstream tasks within a single domain. This makes it difficult to assess how effectively a single pretrained encoder can serve multiple tasks. Such evaluations also provide limited evidence of how competitive SSL objectives remain when adapted to other domains.

The same sequence data can support multiple downstream tasks~\citep{sakhno2026financialtransactionretrievalcontextual}, making it desirable to learn a single reusable representation. However, different tasks may rely on different temporal patterns, from short-term dynamics to long-term behaviour~\citep{moskvoretskii2024mlem,ts2vec2022,unisrec2022}. Consequently, strong performance on one task does not guarantee effective transfer to others~\citep{mteb2023,belikova2026managingproceduralmemoryllm}. Existing evaluation protocols provide limited guidance on which pretraining objectives and encoder configurations yield representations that generalise across tasks.

To evaluate cross-task transfer for sequential data, we introduce a benchmark of 12 datasets spanning four domains: transactions, recommender systems, time series, and text. We define up to four downstream tasks on each dataset, yielding 42 dataset-task settings across classification, regression, forecasting, and anomaly detection. We distinguish two types of targets to account for different temporal requirements: \emph{global targets}, defined for an entity or its complete observed history, and \emph{local targets}, defined over a limited future window. In these settings, we compare seven SSL methods with TSFresh~\citep{tsfresh2018} and two randomly initialised encoders. We release the benchmark annotations, data splits and sampled time frames, along with links to the original data and scripts to reproduce the splits.\footnote{\href{https://huggingface.co/datasets/On-Point-Rnd/ESdB-Embeddings-for-Sequential-data-Benchmark}{Benchmark annotations and data sources}; \href{https://github.com/On-Point-RND/ESdB-Embeddings-for-Sequential-data-Benchmark}{preprocessing and evaluation code}.}

\textbf{The experiments across datasets and downstream tasks show the following:}

\begin{figure*}[t]
\centering
\includegraphics[width=\linewidth]{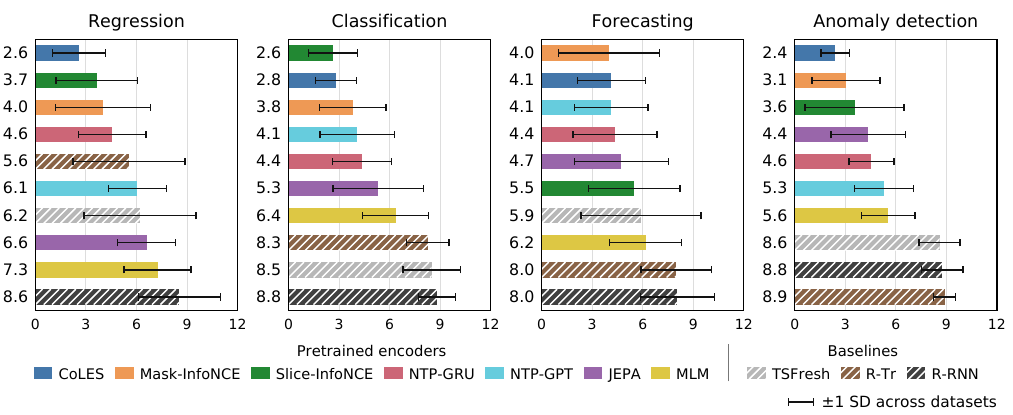}
 \caption{Mean method ranks by task family after task-specific selection. Lower is better. Error bars show one standard deviation of ranks across datasets, not variability across probe seeds.}
\label{fig:rank-barplots-main}
\end{figure*}

\emph{(1) Strong task-specific performance does not guarantee effective cross-task reuse.} Performance on one downstream task provides limited guidance for choosing an SSL method for another. Across six datasets, selecting an encoder for another task changes the method's rank in 73\% of substitutions.

\emph{(2) Untrained encoders are strong baselines.} On two regression tasks, a randomly initialised encoder with the same architecture as a pretrained model matches or exceeds every pretrained method. These findings highlight the importance of including non-pretrained baselines when evaluating SSL methods.

\emph{(3) Model selection without downstream labels remains challenging.} Across the configurations we examine, lower SSL loss does not consistently translate into better downstream performance. Alternative label-free selection criteria, such as RankMe~\citep{rankme2023}, LiDAR~\citep{lidar2023}, and aSMI~\citep{asmi2026}, do not consistently identify the best checkpoint for downstream tasks either.

\emph{(4) SSL objectives adapted from other domains can be competitive.} Slice-InfoNCE applies a contrastive loss from vision to sequence slices. It ranks ahead of CoLES on average in classification (Figure~\ref{fig:rank-barplots-main}), while CoLES ranks first overall (Appendix Table~\ref{tab:rank-table}).

\emph{(5) The choice of downstream probe and pooling rule affects representation evaluation.} Linear probes, MLPs, and LightGBM can rank the same frozen representations differently. Last-state pooling is selected more often for forecasting, while mean pooling is more common for classification.

\begin{figure}[th]
    \centering
    \includegraphics[width=\linewidth]{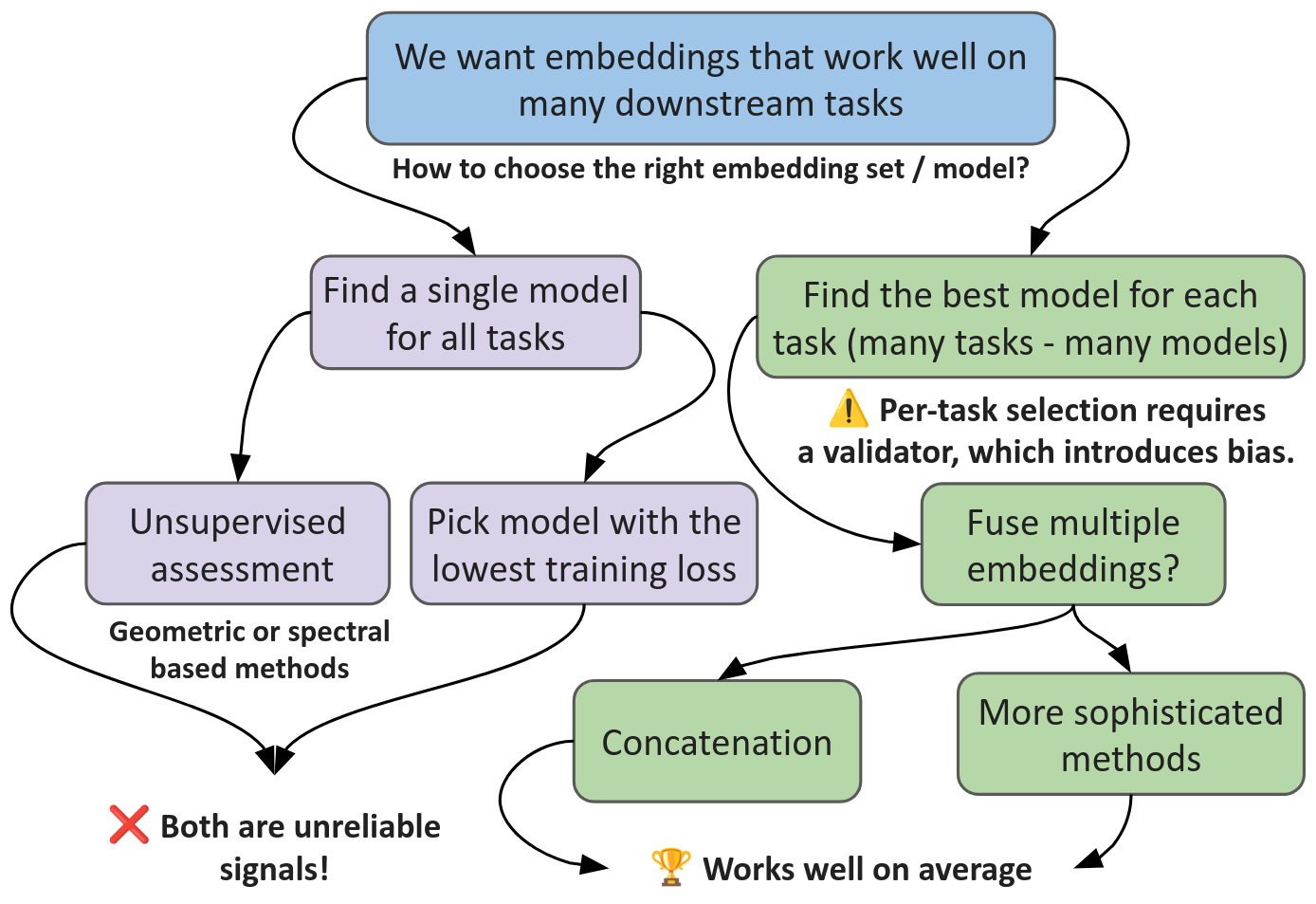}
    \caption{Strategies evaluated for selecting and combining sequence embeddings across downstream tasks.}
    \label{fig:schema}
\end{figure}
\emph{(6) Embedding fusion can preserve complementary strengths.} For some pairs, the same fusion procedure yields higher mean scores than both encoders on all four tasks. Gains vary by dataset and probe.

Figure~\ref{fig:schema} summarises the model selection challenges and fusion strategies we examine.

\textbf{Organisation.} Section~\ref{sec:related} reviews related work. Section~\ref{sec:dataset} introduces the datasets and downstream tasks. Appendix~\ref{app:datasets} covers the business applications that motivate the targets (\ref{app:target-motivation}), detailed target construction (\ref{app:target-construction}), and data sources and preprocessing (\ref{app:preprocessing-details}). Section~\ref{sec:methodology} describes the evaluation methodology, with further details on methods and baselines (\ref{app:objective-details}), data splits and downstream validators (\ref{app:evaluation-protocol}), and hyperparameter optimisation (\ref{app:hyperparams}). Section~\ref{sec:experiments} compares SSL methods and HPO strategies, examines model selection and cross-task reuse, and evaluates embedding fusion. The appendix provides full benchmark results (\ref{app:results}), additional analyses of label-free checkpoint selection (\ref{app:unsupervised-selection}), and fusion procedures and results (\ref{app:results:concat}). Sections~\ref{sec:discussion} and~\ref{sec:conclusion} discuss the findings and conclude the paper.

\section{Related Work}
\label{sec:related}
\label{app:related}

\textbf{Benchmarks and evaluation protocols.} MTEB compares text embeddings across tasks including retrieval, classification, and clustering~\citep{mteb2023}. SUPERB trains task-specific prediction heads on a shared frozen speech encoder~\citep{superb2021}. PEER and BEACON likewise bring multiple tasks together for protein and RNA sequences~\citep{peer2022,beacon2024}. For irregular event sequences, EBES standardises the comparison of models on sequence-level classification targets~\citep{ebes2025}. In sequential recommendation, \citet{timetosplit2025} show that model rankings vary across splitting strategies and that a global temporal split prevents overlap between training and test periods. We follow their Global Time Split for future-window targets on datasets with a shared timeline. Defining several targets on the same histories lets us vary the encoder selection task while keeping the dataset and evaluation task fixed.

\textbf{Self-supervised objectives for sequential data.} The choice of SSL objective and prediction targets determines which useful signals an encoder is trained to preserve~\citep{tian2020views,haochen2023inductivebias} and shapes the geometry of the resulting embeddings. We hypothesize that different downstream tasks, such as classification and regression, may benefit from different representation geometries determined by SSL objective. CoLES, for example, draws two slices from the same entity history and trains their representations to be close under a margin loss~\citep{coles2022}. The Slice-InfoNCE adaptation retains these views and applies the contrastive objective used in SimCLR~\citep{simclr2020}. Masked reconstruction and next-event prediction instead reward representations that preserve information about missing or future observations~\citep{bert4rec2019,sasrec2018}, while latent prediction uses an encoded target~\citep{jepa4rec2025}. These objectives can also be combined during pretraining~\citep{s3rec2020,mlem2024}. Evaluating them separately allows us to assess the contribution of each encoder before combining its embeddings with those of another encoder.

\textbf{Model selection and embedding fusion.} Model selection during SSL pretraining is a recognized challenge, as SSL loss cannot reliably serve as a model selection criterion~\citep{rankme2023}. To address this challenge in the absence of downstream labels, RankMe uses the effective rank of an embedding matrix to select hyperparameters and model checkpoint during pretraining~\citep{rankme2023}. LiDAR measures discriminability across groups of augmented views and evaluates its predictions against linear-probe performance~\citep{lidar2023}. Aligned Sliced Mutual Information (aSMI) estimates nonlinear dependence between representations of paired views~\citep{asmi2026}. We examine up to what extent we can rely on SSL loss and whether it ranks completed pretraining runs consistently with downstream validation performance, and whether checkpoints selected using unsupervised representation scores also perform well across downstream tasks.

When a single checkpoint cannot be reliably selected, we can combine the outputs of separately trained encoders. Projection methods let us control the dimensionality of the resulting embedding. PCA preserves directions of high variance in the combined features, CCA identifies correlated directions in paired embeddings~\citep{PCA,CCA}, and KrossFuse uses products of features to capture interactions between the two representations~\citep{wu2025when}. We compare these approaches, combining two models at most, with concatenation and a fusion method based on Tucker decomposition~\citep{Tucker1966}. For each downstream task, we evaluate the fused embedding alongside both constituent embeddings using the same probe to assess the extent to which fusion retains or improves upon the performance of the stronger encoder.

\section{Datasets and Downstream Tasks}
\label{sec:dataset}

We construct the benchmark from 12 source datasets spanning four \textbf{domains} (Table~\ref{tab:task-coverage}). The domains cover diverse \textbf{sequence structures}, \textbf{feature types}, and \textbf{categorical cardinalities}. We choose publicly available datasets with established use in SSL research and sequences long enough to support multiple downstream tasks.

\begin{table*}[t]
\caption{Dataset structure and downstream targets. Table~\ref{tab:target-rules} provides formal target definitions.}
\label{tab:task-coverage}
\centering
\scriptsize
\setlength{\tabcolsep}{2.7pt}
\setlength{\arrayrulewidth}{0.5pt}
\renewcommand{\arraystretch}{1.32}
\begin{tabular}{@{}V{0.07\textwidth}M{0.08\textwidth}M{0.065\textwidth}M{0.09\textwidth}V{0.166\textwidth}M{0.124\textwidth}M{0.11\textwidth}V{0.21\textwidth}@{}}
\toprule
Dataset & Structure & Features & Cardinality & Classification & Regression & Forecasting & Anomaly \\
\midrule
\domgroup{8}{Transactions}
AGE & & & & Age group \defaulttarget{} & & & High payment variability \\
AlphaBattle & & & & Product requested & & & Client default \defaulttarget{} \\
Retail & \multirow[c]{-3}{=}{\centering Irregular} & \multirow[c]{-3}{=}{\centering cat.~+~num.} & \multirow[c]{-3}{=}{\centering 50--1k categories} & Age group \defaulttarget{} & \multirow[c]{-3}{=}{\centering Purchase amount} & \multirow[c]{-3}{=}{\centering Remaining event~count} & High loyalty-point redemption \\
\addlinespace[2pt]
\domgroup{8}{RecSys}
Taobao & & & & Purchase-to-view ratio & Event count & & Purchase after favouriting \\
Zvuk & & & & Dominant track cluster & & & High listening-time variability \\
30Music & & & & Listening-time variability & \multirow[c]{-2}{=}{\centering Listening volume} & & High listening-time variability \\
Yambda & \multirow[c]{-4}{=}{\centering Irregular} & \multirow[c]{-4}{=}{\centering cat.~+~num.} & \multirow[c]{-4}{=}{\centering 100k--10M categories} & Listening source \defaulttarget{} & Total track length & \multirow[c]{-4}{=}{\centering Remaining event~count} & High dislike-to-listen ratio \\
\addlinespace[2pt]
\domgroup{8}{Time Series}
Electric\newline Devices & & & & Device type \defaulttarget{} & \multicolumn{1}{c}{\notarget} & Power demand change & \multicolumn{1}{c}{\notarget} \\
ETT & & & & \multicolumn{1}{c}{\notarget} & \multicolumn{1}{c}{\notarget} & Oil-temp change & \multicolumn{1}{c}{\notarget} \\
Favorita & & & & Store type & & Next-day sales & Only store in city \\
Rossmann & \multirow[c]{-4}{=}[1ex]{\centering Regular} & \multirow[c]{-4}{=}[1ex]{\centering num.; cat. + num. for Rossmann} & \multirow[c]{-4}{=}[1ex]{\centering Uni- and multivariate} & Store type \defaulttarget{} & \multirow[c]{-2}{=}[1ex]{\centering Sales volume} & Next-day sales & Sales spike \\
\addlinespace[2pt]
\domgroup{8}{Text}
Twitter & No timestamps & cat. & 190 categories & Sentiment \defaulttarget{} & Count of @ symbols & \multicolumn{1}{c}{\notarget} & High punctuation ratio \\
\bottomrule
\end{tabular}

\par\smallskip
\begin{minipage}{\textwidth}
\scriptsize
\raggedright
\defaulttarget{} source-provided target,
\notarget{} unavailable. Remaining event count measures how many events follow the observed history before the current hour or day ends.
\end{minipage}
\end{table*}

\subsection{Downstream Tasks}
\label{sec:downstream-tasks}

We consider four downstream task families: classification (C), regression (R), forecasting (F), and anomaly detection (A). Each target has either global or local scope. As discussed in Section~\ref{sec:related}, existing evaluations cover a limited range of downstream tasks. Assessing whether the same representation can serve different tasks requires multiple targets for the same underlying sequences. We retain seven compatible source targets and add 35 targets derived from sequence histories, metadata, and training-set statistics. We tailor their definitions to each dataset. Table~\ref{tab:task-coverage} lists all downstream targets and Appendix~\ref{app:datasets} describes dataset statistics and target construction in detail, including scopes and horizons in Table~\ref{tab:dataset-horizons}.

\subsection{Data Preprocessing}
\label{sec:preprocessing}
We encode categorical features and normalise numerical features. Appendix~\ref{app:preprocessing-details} details the feature transformations and storage format. For local targets, we sample multiple \emph{time frames} from each sequence. Each time frame consists of an observed history and a subsequent target window. The encoder processes the observed history, and we compute the target from events in the target window. This yields multiple downstream examples from a single sequence, which is particularly useful for datasets with few entities and long histories. Appendix~\ref{app:preprocessing-details} describes time frame sampling, and Table~\ref{tab:dataset-sampling} reports the resulting sample counts.

\subsection{Splitting Protocol}
\label{sec:splitting}

Following~\citet{timetosplit2025}, we apply the Global Time Split (\textbf{GTS}) to local targets to prevent pretraining from accessing future events or shared patterns from the \emph{test} period, and the Global User Split (\textbf{GUS}) to global targets. Under \textbf{GTS}, a single boundary $T_{\mathrm{test}}$, defined as the global 0.9 quantile of valid target times, separates \emph{training} and \emph{validation} from future \emph{test} events across all entities. We use these \emph{test} events only for final downstream evaluation. Target horizons determine which time frames are valid. Appendix Table~\ref{tab:dataset-horizons} lists these horizons. For AlphaBattle, which lacks a shared absolute timeline, we retain the source-provided chronological split, in which \emph{test} events occur after \emph{training} events. Under \textbf{GUS}, we assign complete entity histories to disjoint \emph{training} and \emph{test} sets in an approximately 90/10 proportion. Appendix Figure~\ref{fig:time-splits} summarises both protocols. Appendix~\ref{app:splits} gives implementation details, and Table~\ref{tab:dataset-sampling} reports processed sample counts.

\section{Evaluation Methodology}
\label{sec:methodology}

\subsection{Methods and Baselines}
\label{sec:methods}

We compare seven SSL methods spanning contrastive learning, masked modelling, latent prediction, and next-token prediction. Table~\ref{tab:method-design} lists the methods alongside representative domains that use these objective families. Two randomly initialised encoders, Random RNN (R-RNN) and Random Transformer (R-Tr), assess the representation quality available without pretraining. We use TSFresh to assess how much downstream information can be recovered from event timing alone. Section~\ref{sec:experiments:ranking} examines their competitive performance in several settings. Appendix~\ref{app:objective-details} describes each evaluated method in detail.

\begin{table*}[t]
\caption{Evaluated methods and baselines.}
\label{tab:method-design}
\small
\setlength{\tabcolsep}{4pt}
\centering
\begin{tabular}{@{}L{0.20\textwidth}L{0.22\textwidth}L{0.54\textwidth}@{}}
\toprule
Family & Implemented models & Origins and prior applications \\
\midrule
\textbf{Contrastive learning} & CoLES; Slice-InfoNCE; Mask-InfoNCE & \textbf{Transactions:} CoLES~\citep{coles2022}, MLEM~\citep{mlem2024}. \textbf{RecSys:} CL4SRec~\citep{cl4srec2022}. \textbf{Vision:} SimCLR~\citep{simclr2020}. \textbf{Text:} SimCSE~\citep{simcse2021}, E5~\citep{e52022}. \\
\addlinespace[4pt]
\textbf{Masked modelling} & MLM & \textbf{Text:} BERT~\citep{bert2019}. \textbf{RecSys:} BERT4Rec~\citep{bert4rec2019}, S$^3$-Rec~\citep{s3rec2020}. \textbf{Transactions:} PRAGMA~\citep{pragma2026}. \textbf{Time Series:} PatchTST~\citep{patchtst2023}, SimMTM~\citep{simmtm2023}, TimesBERT~\citep{timesbert2025}. \textbf{Vision:} SimMIM~\citep{simmim2022}. \\
\addlinespace[4pt]
\textbf{Latent prediction} & JEPA & \textbf{Vision:} I-JEPA~\citep{ijepa2023}. \textbf{RecSys:} JEPA4Rec~\citep{jepa4rec2025}. \textbf{Text:} LLM-JEPA~\citep{llmjepa2025}. \\
\addlinespace[4pt]
\textbf{Next-token prediction} & NTP-GPT; NTP-GRU & \textbf{Text:} GPT-2~\citep{gpt2}. \textbf{RecSys:} SASRec~\citep{sasrec2018}. \textbf{Transactions:} TransactionGPT~\citep{transactiongpt2025}. \textbf{Time Series:} Chronos~\citep{chronos2024}. \\
\addlinespace[4pt]
\textbf{Statistical baseline} & TSFresh & \textbf{Time Series and Event Sequences:} TSFresh~\citep{tsfresh2018}. \\
\addlinespace[4pt]
\textbf{Random baselines} & R-RNN; R-Tr & Untrained GRU and GPT-style Transformer sequence encoders. \\
\bottomrule
\end{tabular}
\end{table*}

\subsection{Training and Model Selection}
\label{sec:hpo}

When choosing SSL hyperparameters or a checkpoint, we need a criterion that reflects downstream utility. The experiments show that neither SSL loss nor the evaluated label-free representation metrics reliably guide this choice (Section~\ref{sec:experiments:selection}). We therefore use downstream validation metrics to select hyperparameter configurations.

\paragraph{Hyperparameter Optimisation.}
We conduct extensive hyperparameter optimisation (HPO) for each SSL method and dataset. To reduce computational cost, we run a single multi-objective Optuna study~\citep{optuna2019} for each method--dataset pair, jointly optimising validation performance across all available downstream tasks. We use method-specific search budgets and stopping criteria.

We use a multivariate Tree-structured Parzen Estimator. In each trial, we train an encoder using its SSL objective, freeze it, and evaluate its embeddings on all available downstream tasks. We also select the aggregation strategy for each task, choosing between mean pooling and the last hidden state. Section~\ref{sec:experiments:aggregation} analyses the selected aggregation rules. For large datasets, we perform the search on a fixed subsample to reduce computational cost.

Candidate configurations show task-dependent trade-offs (Figure~\ref{fig:selection-wins} and Appendix Tables~\ref{tab:sm-x5-ntpgru} and~\ref{tab:sm-x5-jepa}). We therefore select one configuration per task from the shared candidate pool according to its validation metric. Section~\ref{sec:experiments:singlemulti} compares this strategy with separate searches for each task. Appendix~\ref{app:hyperparams} gives the search spaces, stopping rules, compute budgets, and post-hoc HPO convergence analysis.

\paragraph{Final Model Training.}
We retrain each task-selected configuration from scratch on the full training data. We then freeze each encoder and evaluate it on all available downstream tasks within the same dataset. For each evaluation task, the test score of the encoder selected for that task serves as a reference for assessing encoders selected for other tasks (Section~\ref{sec:experiments:reuse}).

\subsection{Downstream Evaluation}
\label{sec:validators}

We evaluate frozen representations by training a downstream validator on their embeddings. We use a linear probe for both HPO and the main comparison, fitting logistic regression for categorical targets and linear regression for numerical targets (Appendix~\ref{app:validators}). We also assess sensitivity to the choice of downstream validator by comparing linear, MLP, and LightGBM probes on the same candidate embeddings (Appendix~\ref{app:results:finding2}).

We report accuracy for classification, $R^2$ for regression and forecasting, and ROC-AUC for anomaly detection. For the final method comparison and fusion experiments, we report the mean and standard deviation over three probe seeds with fixed embeddings. We rank methods by decreasing mean score. Consecutive methods whose mean $\pm$ SD intervals overlap the group leader's interval share the group's average rank.

\subsection{Embedding Fusion}
\label{sec:fusion}

Different downstream tasks favour different encoder configurations (Section~\ref{sec:experiments:reuse}). We therefore investigate whether embedding fusion can preserve the complementary strengths of two encoders selected for their strong performance on different tasks. We consider fusion procedures that maintain a dimensionality comparable to that of a single embedding, alongside direct concatenation. For each pair, we evaluate the fused representation and both original embeddings on all available downstream tasks using the same validator. Appendix~\ref{app:results:concat} describes the fusion procedures and encoder pairs. Section~\ref{sec:experiments:fusion} analyses their performance.

\begin{figure*}[tbp]
\centering
\includegraphics[width=\textwidth]{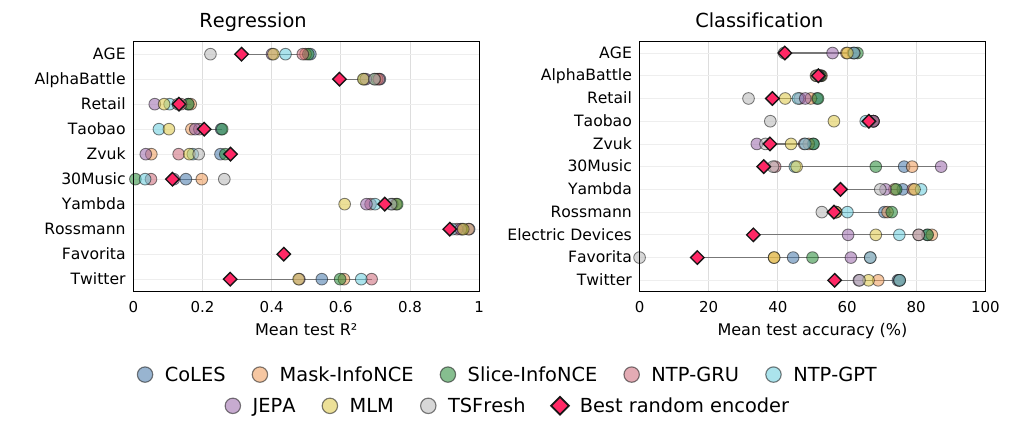}
\caption{Comparison of pretrained encoders with random encoders and TSFresh. The advantage of SSL pretraining varies across datasets and tasks, with random encoders outperforming all pretrained methods in some settings. Lines connect the strongest random and pretrained encoders. Negative $R^2$ values are omitted.}
\label{fig:abs-overview}
\end{figure*}

\section{Experiments}
\label{sec:experiments}

\subsection{Overall Method Comparison}
\label{sec:experiments:ranking}

We first evaluate each SSL method under task-specific model selection (Figure~\ref{fig:rank-barplots-main}). This establishes reference scores for individual tasks and allows us to assess whether methods that perform well on one task remain competitive on others.

\textbf{No method leads across all tasks.} CoLES has the best overall mean rank, but no method leads across all datasets and tasks (Appendix Table~\ref{tab:rank-table}).

\textbf{SSL objectives remain competitive beyond their original domains.} CoLES, originally developed for financial transactions, achieves the highest mean forecasting score on Zvuk, a music recommendation dataset. Slice-InfoNCE adapts the contrastive objective of SimCLR from computer vision to event sequences and achieves the highest classification accuracy on AGE. NTP-GPT, which adapts next-token prediction from language modelling, achieves the highest classification accuracy on Yambda. Notably, Slice-InfoNCE and NTP-GPT are the only methods to reach the leading rank group in all four domains (Tables~\ref{tab:delta-regression}--\ref{tab:delta-anomaly}).

\textbf{SSL pretraining does not always improve representation quality.} All seven SSL methods achieve higher mean test scores than the stronger of the two random encoders on 8 of 11 classification datasets and 4 of 10 regression datasets (Figure~\ref{fig:abs-overview}). R-Tr has a higher mean regression score than every pretrained method on Zvuk and Favorita. On Favorita, all pretrained encoders have negative $R^2$, whereas R-Tr achieves a positive score. TSFresh also outperforms every pretrained method on 30Music regression (Table~\ref{tab:delta-regression}). Appendix Figure~\ref{fig:absolute-points-all} shows all four task families. We also evaluate concatenated embeddings from multiple random encoders (Appendix~\ref{app:results:random-concatenation}). SSL pretraining therefore does not guarantee better downstream performance, highlighting the importance of including non-pretrained baselines in SSL benchmarks.

\begin{figure*}[!t]
\centering
\captionsetup[subfigure]{font=small,labelfont=normalfont,justification=raggedright,singlelinecheck=false,skip=3bp}
\begin{subfigure}[t]{\columnwidth}
  \vspace{0pt}\includegraphics[width=\linewidth]{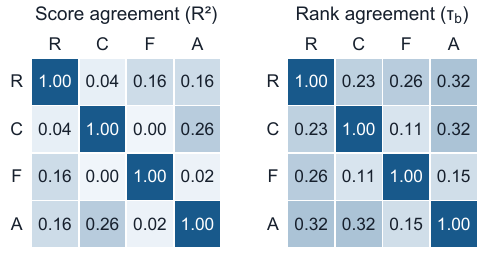}
  \caption{Scores ($R^2$) and rankings (mean Kendall's $\tau_b$) show limited agreement across tasks.}
  \label{fig:task-agreement}
\end{subfigure}\hfill%
\begin{subfigure}[t]{\columnwidth}
  \vspace{0pt}\includegraphics[width=\linewidth]{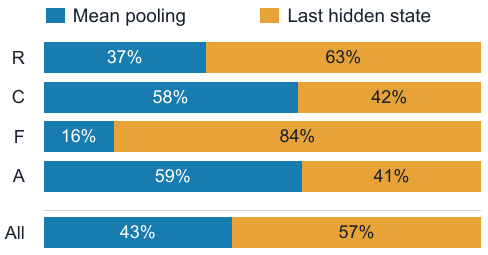}
  \caption{We select the last hidden state more often for regression and forecasting, and mean pooling more often for classification and anomaly detection.}
  \label{fig:agg-by-task}
\end{subfigure}\par\vspace{12bp}
\begin{subfigure}[t]{\columnwidth}
  \vspace{0pt}\includegraphics[width=\linewidth]{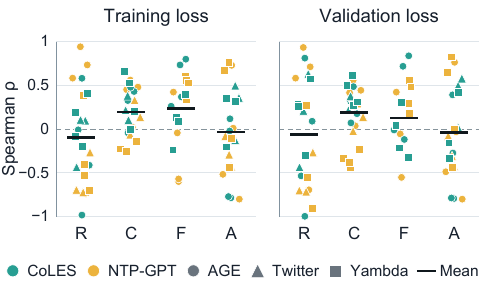}
  \caption{Lower SSL loss does not reliably predict better downstream scores. Each point represents a Spearman correlation across HPO trials (81 correlations for each loss type). Black bars show task means.}
  \label{fig:loss-corr}
\end{subfigure}\hfill%
\begin{subfigure}[t]{\columnwidth}
  \vspace{0pt}\includegraphics[width=\linewidth]{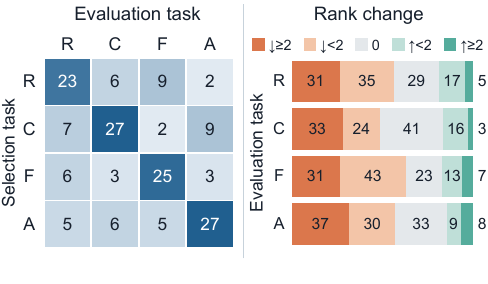}
  \caption{Cells count leading encoders by task. Bars count rank changes when a method uses an encoder selected for another task. Rank drops outnumber gains on all four tasks.}
  \label{fig:selection-wins}
\end{subfigure}\par
\caption{Model selection and cross-task encoder reuse. \taskkey}
\label{fig:task-comparison}
\end{figure*}

\textbf{Different downstream tasks favour different methods.} Figure~\ref{fig:task-agreement} compares how well scores on one task predict scores on another ($R^2$, after standardisation within each dataset-task setting) and how similarly tasks rank methods (Kendall's $\tau_b$, averaged across datasets). Both show limited agreement across tasks, so results on one task provide limited guidance for method choice on another. This comparison uses task-selected configurations. Section~\ref{sec:experiments:reuse} examines reuse of the same fixed encoder across tasks.

\subsection{Model Selection}
\label{sec:experiments:selection}
\label{sec:experiments:aggregation}

Model selection involves several choices beyond the SSL objective and encoder architecture. We examine how embedding aggregation and downstream evaluation affect the selection of encoder configurations. We then investigate whether SSL loss and representation metrics can guide model selection in the absence of downstream labels.

\textbf{Aggregation choices depend on the task.} The last hidden state is selected more often for forecasting and regression, whereas mean pooling is more frequent for classification and anomaly detection (Figure~\ref{fig:agg-by-task}). The comparison covers seven SSL methods and 11 datasets with complete pooling records (Appendix Figures~\ref{fig:agg-heatmap} and~\ref{fig:agg-matrix}).

\textbf{The choice of downstream validator complicates model selection.} Linear, MLP and LightGBM probes can rank the same candidate embeddings differently, and no probe consistently leads across all task families (Appendix~\ref{app:results:finding2}). Consequently, HPO may favour representations suited to a particular validator. Including the validator itself in HPO expands the search space and requires jointly optimising the encoder and the downstream model. Evaluating multiple validators also increases the computational cost of each trial. We therefore use linear probing throughout HPO, following common practice in representation learning~\citep{simclr2020,moment2024,pragma2026}. Linear probes require little additional tuning and can be trained efficiently on GPUs.

\textbf{Lower SSL loss does not reliably indicate better downstream performance.} Across HPO trials for CoLES and NTP-GPT on AGE, Twitter, and Yambda, Spearman correlations between SSL loss and downstream scores vary in sign and average close to zero for each task, for both training and validation loss (Figure~\ref{fig:loss-corr}). For each method and dataset, we pair each selection task with every available evaluation task, including itself.

\begin{figure*}[t]
\centering
\includegraphics[width=\textwidth]{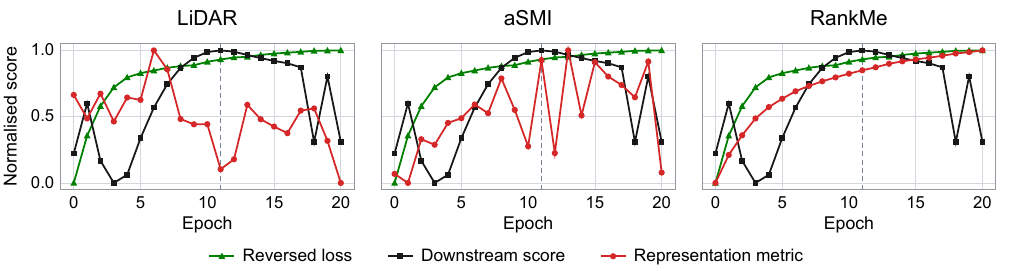}
\caption{Label-free representation metrics and downstream performance across training epochs for NTP-GPT on AGE. Forecasting performance peaks at epoch 11 (dashed lines), whereas LiDAR, aSMI and RankMe peak at epochs 6, 13 and 20, respectively. We normalise each trajectory independently.}
\label{fig:geometry-metric}
\end{figure*}

\textbf{Representation metrics do not consistently select the best checkpoint.} We evaluate RankMe~\citep{rankme2023}, LiDAR~\citep{lidar2023}, and aSMI~\citep{asmi2026} across tasks, encoders, representation layers, and metric parameters. None consistently identifies the checkpoint with the highest downstream score. Figure~\ref{fig:geometry-metric} illustrates this mismatch. Appendix~\ref{app:unsupervised-selection} gives metric definitions, parameter variants, and additional trajectories.

\begin{table}[!b]
\caption{Multi-target HPO (M) requires fewer trials than single-target HPO (S) for comparable test scores. \taskkey}
\label{tab:singlemulti}
\renewcommand{\arraystretch}{1.24}
\small
\setlength{\tabcolsep}{4.6pt}
\centering
\begin{tabular}{ll c cccc}
\toprule
Dataset & Model & HPO & R & C & F & A \\
\midrule
\multirow{2}{*}{Retail} & \multirow{2}{*}{NTP-GRU} & S & \textbf{0.160} & \textbf{0.454} & \textbf{0.431} & \textbf{0.683} \\
 & & M & 0.118 & 0.443 & 0.428 & 0.663 \\
\midrule
\multirow{2}{*}{Retail} & \multirow{2}{*}{JEPA} & S & 0.125 & \textbf{0.463} & 0.325 & 0.691 \\
 & & M & \textbf{0.146} & 0.434 & \textbf{0.336} & \textbf{0.692} \\
\midrule
\multirow{2}{*}{Twitter} & \multirow{2}{*}{NTP-GRU} & S & \textbf{0.685} & 0.744 & -- & \textbf{0.997} \\
 & & M & 0.677 & \textbf{0.751} & -- & \textbf{0.997} \\
\midrule
\multirow{2}{*}{Twitter} & \multirow{2}{*}{JEPA} & S & 0.389 & 0.601 & -- & \textbf{0.998} \\
 & & M & \textbf{0.480} & \textbf{0.646} & -- & 0.994 \\
\bottomrule
\end{tabular}\par\vspace{3bp}
{\scriptsize\textbf{Bold} marks the higher score or a tie after rounding.\par}
\end{table}

\subsection{Single-Target vs. Multi-Target HPO}
\label{sec:experiments:singlemulti}

The computational cost of task-specific hyperparameter optimisation grows with the number of downstream tasks. We investigate whether a single multi-target search can achieve comparable downstream performance at a lower computational cost.

We compare single-target and multi-target HPO for NTP-GRU and JEPA on Retail and Twitter (Table~\ref{tab:singlemulti}). For each task, we report the test score of the configuration selected on that task's validation set. With a fixed budget of 100 trials per study, single-target HPO requires 400 pretraining trials per method on Retail and 300 on Twitter, whereas multi-target HPO requires 100 on either dataset. Neither strategy consistently achieves higher downstream scores. Multi-target HPO thus remains competitive while reducing the number of pretraining trials by a factor equal to the number of downstream tasks. Appendix Tables~\ref{tab:sm-x5-ntpgru}--\ref{tab:sm-tw-jepa} report all scores.

\subsection{Cross-Task Encoder Reuse}
\label{sec:experiments:reuse}

\textbf{Cross-task reuse often leads to worse rankings.} Although multi-target HPO shares the search across tasks, it can still yield a different encoder for each task. In practice, however, a single pretrained encoder may need to serve multiple downstream tasks. To assess how well encoders transfer across tasks, we compare the four encoders selected for each SSL method. The encoder selected for the evaluation task ranks among the best in 65.4\% of comparisons (Figure~\ref{fig:selection-wins}, left). We further examine how cross-task reuse affects the relative performance of SSL methods. For example, we use an encoder selected for regression to solve classification. We replace one method's encoder at a time, keeping all other methods fixed. The method's rank changes in 73\% of cases, with the method losing positions in 56\% and gaining positions in 17\%. In one-third of cases, the rank shifts by at least two positions (Figure~\ref{fig:selection-wins}, right). Appendix~\ref{app:results:singlemulti} details the comparison protocol.

\subsection{Embedding Fusion}
\label{sec:experiments:fusion}

\textbf{Fusion can retain the strengths of task-selected encoders.} For four of the 18 encoder pairs, the same fusion procedure yields higher mean test scores than both encoders on all four tasks under a linear probe. One example is PCA applied to CoLES and NTP-GRU embeddings on AGE (Appendix Table~\ref{tab:fusion-age-main}). For each of these pairs, the fusion interval (mean $\pm$ SD) overlaps at least one source interval on one or more tasks. When we take the highest fusion mean separately for each task, as in Table~\ref{tab:fusion-main}, it exceeds both source means in 49 of 72 comparisons (Appendix~\ref{app:fusion-results}).

\begin{table}[!t]
\caption{Fusion often outperforms both encoders. Each Fusion cell reports the linear-probe test score (mean $\pm$ SD) of the best fusion method for that pair and task. \taskkey}
\label{tab:fusion-main}
\renewcommand{\arraystretch}{1.26}
\scriptsize
\setlength{\tabcolsep}{1.4pt}
\centering
\begin{tabular*}{\columnwidth}{@{\extracolsep{\fill}}lcccc@{}}
\toprule
\multirow{2}{*}{Selection task} & \multicolumn{4}{c}{Evaluation task} \\
\cmidrule(l){2-5}
& R & C & F & A \\
\midrule
\multicolumn{5}{@{}c@{}}{\textit{AGE}} \\
\addlinespace[2pt]
R (CoLES) & \underline{0.511}\stddev{0.001} & 0.597\stddev{0.002} & \underline{0.385}\stddev{0.002} & \underline{0.777}\stddev{0.003} \\
C (Slice-InfoNCE) & 0.459\stddev{0.002} & \textbf{0.630}\stddev{0.000} & 0.244\stddev{0.001} & 0.745\stddev{0.002} \\
Fusion & \textbf{0.512}\stddev{0.001} & \underline{0.625}\stddev{0.003} & \textbf{0.389}\stddev{0.001} & \textbf{0.810}\stddev{0.002} \\
\addlinespace[4pt]
R (CoLES) & \underline{0.511}\stddev{0.001} & 0.597\stddev{0.002} & 0.385\stddev{0.002} & \underline{0.777}\stddev{0.003} \\
F (NTP-GRU) & 0.491\stddev{0.000} & \underline{0.602}\stddev{0.003} & \underline{0.411}\stddev{0.002} & 0.673\stddev{0.006} \\
Fusion & \textbf{0.513}\stddev{0.002} & \textbf{0.620}\stddev{0.002} & \textbf{0.420}\stddev{0.000} & \textbf{0.799}\stddev{0.005} \\
\addlinespace[4pt]
C (Slice-InfoNCE) & \underline{0.459}\stddev{0.002} & \textbf{0.630}\stddev{0.000} & \textbf{0.244}\stddev{0.001} & 0.745\stddev{0.002} \\
A (JEPA) & 0.378\stddev{0.003} & 0.442\stddev{0.007} & -0.011\stddev{0.008} & \underline{0.982}\stddev{0.000} \\
Fusion & \textbf{0.460}\stddev{0.001} & \underline{0.627}\stddev{0.001} & \underline{0.230}\stddev{0.006} & \textbf{0.988}\stddev{0.000} \\
\midrule
\multicolumn{5}{@{}c@{}}{\textit{Rossmann}} \\
\addlinespace[2pt]
R (CoLES) & \textbf{0.972}\stddev{0.001} & 0.637\stddev{0.066} & -1.032\stddev{0.000} & 0.747\stddev{0.001} \\
A (CoLES) & 0.945\stddev{0.003} & \underline{0.688}\stddev{0.000} & \underline{0.053}\stddev{0.000} & \underline{0.904}\stddev{0.001} \\
Fusion & \underline{0.959}\stddev{0.001} & \textbf{0.702}\stddev{0.021} & \textbf{0.097}\stddev{0.000} & \textbf{0.920}\stddev{0.001} \\
\addlinespace[4pt]
C (Slice-InfoNCE) & \underline{0.951}\stddev{0.000} & \underline{0.729}\stddev{0.022} & -0.606\stddev{0.000} & \underline{0.901}\stddev{0.001} \\
F (JEPA) & 0.920\stddev{0.001} & 0.488\stddev{0.065} & \textbf{0.225}\stddev{0.000} & 0.789\stddev{0.015} \\
Fusion & \textbf{0.952}\stddev{0.001} & \textbf{0.750}\stddev{0.015} & \underline{0.190}\stddev{0.000} & \textbf{0.902}\stddev{0.002} \\
\addlinespace[4pt]
F (JEPA) & 0.920\stddev{0.001} & 0.488\stddev{0.065} & \underline{0.225}\stddev{0.000} & 0.789\stddev{0.015} \\
A (CoLES) & \underline{0.945}\stddev{0.003} & \underline{0.688}\stddev{0.000} & 0.053\stddev{0.000} & \underline{0.904}\stddev{0.001} \\
Fusion & \textbf{0.954}\stddev{0.003} & \textbf{0.723}\stddev{0.009} & \textbf{0.241}\stddev{0.000} & \textbf{0.917}\stddev{0.002} \\
\midrule
\multicolumn{5}{@{}c@{}}{\textit{Retail}} \\
\addlinespace[2pt]
R (CoLES) & \underline{0.159}\stddev{0.004} & 0.513\stddev{0.005} & 0.170\stddev{0.005} & \underline{0.676}\stddev{0.001} \\
C (Slice-InfoNCE) & 0.145\stddev{0.002} & \textbf{0.517}\stddev{0.005} & \textbf{0.309}\stddev{0.007} & \textbf{0.680}\stddev{0.006} \\
Fusion & \textbf{0.192}\stddev{0.001} & \underline{0.515}\stddev{0.003} & \underline{0.193}\stddev{0.003} & 0.670\stddev{0.002} \\
\addlinespace[4pt]
C (Slice-InfoNCE) & \underline{0.145}\stddev{0.002} & \textbf{0.517}\stddev{0.005} & 0.309\stddev{0.007} & \textbf{0.680}\stddev{0.006} \\
F (Mask-InfoNCE) & 0.045\stddev{0.006} & 0.312\stddev{0.003} & \textbf{0.371}\stddev{0.001} & 0.643\stddev{0.001} \\
Fusion & \textbf{0.169}\stddev{0.008} & \textbf{0.517}\stddev{0.001} & \underline{0.319}\stddev{0.005} & \underline{0.679}\stddev{0.001} \\
\addlinespace[4pt]
F (Mask-InfoNCE) & 0.045\stddev{0.006} & 0.312\stddev{0.003} & \underline{0.371}\stddev{0.001} & \underline{0.643}\stddev{0.001} \\
A (CoLES) & \underline{0.052}\stddev{0.004} & \textbf{0.502}\stddev{0.005} & 0.271\stddev{0.003} & \textbf{0.681}\stddev{0.003} \\
Fusion & \textbf{0.143}\stddev{0.002} & \underline{0.318}\stddev{0.004} & \textbf{0.383}\stddev{0.007} & 0.642\stddev{0.001} \\
\bottomrule
\end{tabular*}
\par\vspace{3bp}
{\scriptsize\textbf{Best} and \underline{second-best} mean scores within each group.\par}
\end{table}

\section{Discussion}
\label{sec:discussion}

An SSL method can score well on several tasks with a different encoder for each. Task-specific selection shows what the method achieves on each task within the search budget. To assess reuse, we fix one encoder, train a probe for each task, and compare its test score with the task-specific reference. Changing which task selects the encoder can change the method's rank even when the evaluation task stays the same (Figure~\ref{fig:selection-wins}).

When downstream labels are available, validation scores give a direct criterion for choosing an encoder. For several tasks, multi-target HPO evaluates the same candidates on each task, revealing where their preferred configurations coincide or differ (Table~\ref{tab:singlemulti} and Figure~\ref{fig:selection-wins}). When two encoders have complementary strengths, fusion can retain both in one representation, at the cost of running both encoders at inference (Table~\ref{tab:fusion-main}). Choosing an encoder before the downstream task is known remains an open problem. SSL loss is an unreliable guide across the configurations we examine, and the label-free representation metrics we test do not consistently identify the best checkpoint (Figures~\ref{fig:loss-corr} and~\ref{fig:geometry-metric}).

\paragraph{Limitations.} The reported SD measures variation across three probe seeds with fixed embeddings. We do not measure variation across SSL pretraining runs. We cap categorical vocabularies on datasets with high-cardinality features.

\section{Conclusion}
\label{sec:conclusion}

The distinction between a strong SSL method and a reusable pretrained encoder is central to evaluating self-supervised learning. A method may achieve competitive results across multiple tasks while requiring a different encoder configuration for each of them. Consequently, aggregating task-specific results can overestimate the versatility of individual representations.

For applications where downstream tasks are known in advance, multi-target optimisation and embedding fusion offer practical ways to accommodate their different requirements. Selecting a single encoder that remains competitive on previously unseen tasks remains an open problem. The proposed benchmark provides a framework for studying this problem across diverse types of sequential data.

\setlength{\textfloatsep}{20pt plus 2pt minus 4pt}
\setlength{\dbltextfloatsep}{20pt plus 2pt minus 4pt}
\widowpenalty=150
\bibliographystyle{icml2027}
\setlength{\bibsep}{1.2pt plus .5pt minus .3pt}
\bibliography{references}

\begin{thebibliography}{76}
\providecommand{\natexlab}[1]{#1}
\providecommand{\url}[1]{\texttt{#1}}
\expandafter\ifx\csname urlstyle\endcsname\relax
  \providecommand{\doi}[1]{doi: #1}\else
  \providecommand{\doi}{doi: \begingroup \urlstyle{rm}\Url}\fi

\bibitem[Akiba et~al.(2019)Akiba, Sano, Yanase, Ohta, and Koyama]{optuna2019}
Akiba, T., Sano, S., Yanase, T., Ohta, T., and Koyama, M.
\newblock Optuna: A next-generation hyperparameter optimization framework.
\newblock In \emph{Proceedings of the 25th ACM SIGKDD International Conference
  on Knowledge Discovery and Data Mining (KDD)}, pp.\  2623--2631, 2019.
\newblock \doi{10.1145/3292500.3330701}.

\bibitem[Ansari et~al.(2024)Ansari, Stella, Turkmen, Zhang, Mercado, Shen,
  Shchur, Rangapuram, Pineda~Arango, Kapoor, Maddix, Wang, Mahoney, Torkkola,
  Wilson, Bohlke-Schneider, and Wang]{chronos2024}
Ansari, A.~F., Stella, L., Turkmen, C., Zhang, X., Mercado, P., Shen, H.,
  Shchur, O., Rangapuram, S.~S., Pineda~Arango, S., Kapoor, S., Maddix, D.~C.,
  Wang, H., Mahoney, M.~W., Torkkola, K., Wilson, A.~G., Bohlke-Schneider, M.,
  and Wang, Y.
\newblock Chronos: Learning the language of time series.
\newblock \emph{arXiv preprint arXiv:2403.07815}, 2024.
\newblock URL \url{https://arxiv.org/abs/2403.07815}.

\bibitem[Assran et~al.(2023)Assran, Duval, Misra, Bojanowski, Vincent, Rabbat,
  LeCun, and Ballas]{ijepa2023}
Assran, M., Duval, Q., Misra, I., Bojanowski, P., Vincent, P., Rabbat, M.,
  LeCun, Y., and Ballas, N.
\newblock Self-supervised learning from images with a joint-embedding
  predictive architecture.
\newblock In \emph{Proceedings of the IEEE/CVF Conference on Computer Vision
  and Pattern Recognition (CVPR)}, pp.\  15619--15629, 2023.
\newblock URL \url{https://arxiv.org/abs/2301.08243}.

\bibitem[Babaev et~al.(2022)Babaev, Ovsov, Kireev, Ivanova, Gusev, Nazarov, and
  Tuzhilin]{coles2022}
Babaev, D., Ovsov, N., Kireev, I., Ivanova, M., Gusev, G., Nazarov, I., and
  Tuzhilin, A.
\newblock {CoLES}: Contrastive learning for event sequences with
  self-supervision.
\newblock In \emph{Proceedings of the 2022 International Conference on
  Management of Data}, pp.\  1190--1199, 2022.
\newblock \doi{10.1145/3514221.3526129}.
\newblock URL \url{https://arxiv.org/abs/2002.08232}.

\bibitem[Belikova et~al.(2026)Belikova, Parchiev, Egorov, Davydenko, Gusev,
  Savchenko, and Makarenko]{belikova2026managingproceduralmemoryllm}
Belikova, J., Parchiev, R., Egorov, E., Davydenko, G., Gusev, G., Savchenko,
  A., and Makarenko, M.
\newblock Managing procedural memory in llm agents: Control, adaptation, and
  evaluation, 2026.
\newblock URL \url{https://arxiv.org/abs/2606.23127}.

\bibitem[Chapman et~al.(2021)Chapman, Wang, Wells, and Wiesner]{Chapman2021}
Chapman, J., Wang, H.-T., Wells, L., and Wiesner, J.
\newblock {CCA-Zoo}: A collection of regularized, deep learning based, kernel,
  and probabilistic {CCA} methods in a scikit-learn style framework.
\newblock \emph{Journal of Open Source Software}, 6\penalty0 (68):\penalty0
  3823, 2021.
\newblock \doi{10.21105/joss.03823}.

\bibitem[Chen et~al.(2020)Chen, Kornblith, Norouzi, and Hinton]{simclr2020}
Chen, T., Kornblith, S., Norouzi, M., and Hinton, G.
\newblock A simple framework for contrastive learning of visual
  representations.
\newblock In \emph{Proceedings of the 37th International Conference on Machine
  Learning (ICML)}, pp.\  1597--1607, 2020.
\newblock URL \url{https://arxiv.org/abs/2002.05709}.

\bibitem[Christ et~al.(2018)Christ, Braun, Neuffer, and
  Kempa-Liehr]{tsfresh2018}
Christ, M., Braun, N., Neuffer, J., and Kempa-Liehr, A.~W.
\newblock Time series feature extraction on basis of scalable hypothesis tests
  ({tsfresh} --- a python package).
\newblock \emph{Neurocomputing}, 307:\penalty0 72--77, 2018.
\newblock URL \url{https://doi.org/10.1016/j.neucom.2018.03.067}.

\bibitem[Cichocki et~al.(2016)Cichocki, Lee, Oseledets, Phan, Zhao, and
  Mandic]{tn_part1}
Cichocki, A., Lee, N., Oseledets, I., Phan, A.-H., Zhao, Q., and Mandic, D.~P.
\newblock Tensor networks for dimensionality reduction and large-scale
  optimization part 1 low-rank tensor decompositions.
\newblock \emph{Foundations and Trends in Machine Learning}, 9\penalty0
  (4-5):\penalty0 249--429, 12 2016.
\newblock ISSN 1935-8237.
\newblock \doi{10.1561/2200000059}.
\newblock URL \url{https://doi.org/10.1561/2200000059}.

\bibitem[Conneau et~al.(2018)Conneau, Kruszewski, Lample, Barrault, and
  Baroni]{conneau2018you}
Conneau, A., Kruszewski, G., Lample, G., Barrault, L., and Baroni, M.
\newblock What you can cram into a single {\$}{\&}!{\#}* vector: Probing
  sentence embeddings for linguistic properties.
\newblock In \emph{Proceedings of the 56th Annual Meeting of the Association
  for Computational Linguistics (Volume 1: Long Papers)}, pp.\  2126--2136,
  2018.
\newblock \doi{10.18653/v1/P18-1198}.
\newblock URL \url{https://aclanthology.org/P18-1198/}.

\bibitem[Devlin et~al.(2019)Devlin, Chang, Lee, and Toutanova]{bert2019}
Devlin, J., Chang, M.-W., Lee, K., and Toutanova, K.
\newblock {BERT}: Pre-training of deep bidirectional transformers for language
  understanding.
\newblock In \emph{Proceedings of the 2019 Conference of the North American
  Chapter of the Association for Computational Linguistics: Human Language
  Technologies}, pp.\  4171--4186, 2019.
\newblock URL \url{https://arxiv.org/abs/1810.04805}.

\bibitem[Ding et~al.(2019)Ding, Zhang, Pan, Yang, and He]{ding2019modeling}
Ding, D., Zhang, M., Pan, X., Yang, M., and He, X.
\newblock Modeling extreme events in time series prediction.
\newblock In \emph{Proceedings of the 25th ACM SIGKDD International Conference
  on Knowledge Discovery and Data Mining}, pp.\  1114--1122, 2019.

\bibitem[Dong et~al.(2023)Dong, Wu, Zhang, Zhang, Wang, and Long]{simmtm2023}
Dong, J., Wu, H., Zhang, H., Zhang, L., Wang, J., and Long, M.
\newblock {SimMTM}: A simple pre-training framework for masked time-series
  modeling.
\newblock In \emph{Advances in Neural Information Processing Systems}, 2023.
\newblock URL \url{https://arxiv.org/abs/2302.00861}.

\bibitem[Dorotic et~al.(2014)Dorotic, Verhoef, Fok, and
  Bijmolt]{dorotic2014redemption}
Dorotic, M., Verhoef, P.~C., Fok, D., and Bijmolt, T. H.~A.
\newblock Reward redemption effects in a loyalty program when customers choose
  how much and when to redeem.
\newblock \emph{International Journal of Research in Marketing}, 31\penalty0
  (4):\penalty0 339--355, 2014.
\newblock \doi{10.1016/j.ijresmar.2014.06.001}.

\bibitem[Dou et~al.(2025)Dou, Jiang, Zhang, Hu, Xu, Jain, Saini, Fan, Sun, Pan,
  Wang, Dai, Wang, Yeh, Fan, Rakesh, Chen, Bendre, Zhuang, Li, Aboagye, Lai,
  Xu, Yang, Cai, Das, and Chen]{transactiongpt2025}
Dou, Y., Jiang, Z., Zhang, T., Hu, M., Xu, Z., Jain, S., Saini, U.~S., Fan, X.,
  Sun, J., Pan, M., Wang, J., Dai, X., Wang, L., Yeh, C.-C.~M., Fan, Y.,
  Rakesh, V., Chen, H., Bendre, M., Zhuang, Z., Li, X., Aboagye, P., Lai, V.,
  Xu, M., Yang, H., Cai, Y., Das, M., and Chen, Y.
\newblock {TransactionGPT}.
\newblock \emph{arXiv preprint arXiv:2511.08939}, 2025.
\newblock URL \url{https://arxiv.org/abs/2511.08939}.

\bibitem[Dutta et~al.(2025)Dutta, Pakazad, and
  Ohlsson]{dutta2025timeembedunlockingfoundation}
Dutta, U., Pakazad, S.~K., and Ohlsson, H.
\newblock Time to embed: Unlocking foundation models for time series with
  channel descriptions, 2025.
\newblock URL \url{https://arxiv.org/abs/2505.14543}.

\bibitem[Fadeev et~al.(2025)Fadeev, Mollaev, Shestov, Zoloev, Sakhno, Korolev,
  Kireev, Savchenko, and Makarenko]{fadeev2025lattelearningalignedtransactions}
Fadeev, E., Mollaev, D., Shestov, A., Zoloev, O., Sakhno, A., Korolev, D.,
  Kireev, I., Savchenko, A., and Makarenko, M.
\newblock Latte: Learning aligned transactions and textual embeddings for bank
  clients, 2025.
\newblock URL \url{https://arxiv.org/abs/2508.10021}.

\bibitem[Fader \& Hardie(2009)Fader and Hardie]{fader2009probability}
Fader, P.~S. and Hardie, B. G.~S.
\newblock Probability models for customer-base analysis.
\newblock \emph{Journal of Interactive Marketing}, 23\penalty0 (1):\penalty0
  61--69, 2009.
\newblock \doi{10.1016/j.intmar.2008.11.003}.

\bibitem[Gao et~al.(2021)Gao, Yao, and Chen]{simcse2021}
Gao, T., Yao, X., and Chen, D.
\newblock {SimCSE}: Simple contrastive learning of sentence embeddings.
\newblock In \emph{Proceedings of the 2021 Conference on Empirical Methods in
  Natural Language Processing}, pp.\  6894--6910, 2021.
\newblock URL \url{https://arxiv.org/abs/2104.08821}.

\bibitem[Garrido et~al.(2023)Garrido, Balestriero, Najman, and
  LeCun]{rankme2023}
Garrido, Q., Balestriero, R., Najman, L., and LeCun, Y.
\newblock {RankMe}: Assessing the downstream performance of pretrained
  self-supervised representations by their rank.
\newblock In \emph{Proceedings of the 40th International Conference on Machine
  Learning (ICML)}, pp.\  10929--10974, 2023.
\newblock URL \url{https://arxiv.org/abs/2210.02885}.

\bibitem[Goi{\'c} et~al.(2025)Goi{\'c}, Montoya, and
  Troncoso]{goic2025breakage}
Goi{\'c}, M., Montoya, R., and Troncoso, I.
\newblock Breakage analysis for profitability management in high-value,
  low-frequency loyalty programs.
\newblock \emph{International Journal of Research in Marketing}, 42\penalty0
  (2):\penalty0 450--466, 2025.
\newblock \doi{10.1016/j.ijresmar.2024.10.002}.

\bibitem[Goswami et~al.(2024)Goswami, Szafer, Choudhry, Cai, Li, and
  Dubrawski]{moment2024}
Goswami, M., Szafer, K., Choudhry, A., Cai, Y., Li, S., and Dubrawski, A.
\newblock {MOMENT}: A family of open time-series foundation models.
\newblock In \emph{Proceedings of the 41st International Conference on Machine
  Learning (ICML)}, 2024.
\newblock URL \url{https://arxiv.org/abs/2402.03885}.

\bibitem[Gusak et~al.(2025)Gusak, Volodkevich, Klenitskiy, Vasilev, and
  Frolov]{timetosplit2025}
Gusak, D., Volodkevich, A., Klenitskiy, A., Vasilev, A., and Frolov, E.
\newblock Time to split: Exploring data splitting strategies for offline
  evaluation of sequential recommenders.
\newblock \emph{arXiv preprint arXiv:2507.16289}, 2025.
\newblock \doi{10.1145/3705328.3748164}.
\newblock URL \url{https://arxiv.org/abs/2507.16289}.

\bibitem[Hansen et~al.(2020)Hansen, Hansen, Maystre, Mehrotra, Brost, Tomasi,
  and Lalmas]{hansen2020contextual}
Hansen, C., Hansen, C., Maystre, L., Mehrotra, R., Brost, B., Tomasi, F., and
  Lalmas, M.
\newblock Contextual and sequential user embeddings for large-scale music
  recommendation.
\newblock In \emph{Proceedings of the 14th {ACM} Conference on Recommender
  Systems ({RecSys})}, pp.\  53--62, 2020.
\newblock \doi{10.1145/3383313.3412248}.

\bibitem[HaoChen \& Ma(2023)HaoChen and Ma]{haochen2023inductivebias}
HaoChen, J.~Z. and Ma, T.
\newblock A theoretical study of inductive biases in contrastive learning.
\newblock \emph{arXiv preprint arXiv:2211.14699}, 2023.
\newblock URL \url{https://arxiv.org/abs/2211.14699}.

\bibitem[Hardoon et~al.(2004)Hardoon, Szedmak, and Shawe-Taylor]{CCA}
Hardoon, D.~R., Szedmak, S., and Shawe-Taylor, J.
\newblock Canonical correlation analysis: An overview with application to
  learning methods.
\newblock \emph{Neural Computation}, 16\penalty0 (12):\penalty0 2639--2664, 12
  2004.
\newblock ISSN 0899-7667.
\newblock \doi{10.1162/0899766042321814}.
\newblock URL \url{https://doi.org/10.1162/0899766042321814}.

\bibitem[Hou et~al.(2022)Hou, Mu, Zhao, Li, Ding, and Wen]{unisrec2022}
Hou, Y., Mu, S., Zhao, W.~X., Li, Y., Ding, B., and Wen, J.-R.
\newblock Towards universal sequence representation learning for recommender
  systems.
\newblock In \emph{Proceedings of the 28th ACM SIGKDD Conference on Knowledge
  Discovery and Data Mining}, pp.\  585--593, 2022.
\newblock \doi{10.1145/3534678.3539381}.
\newblock URL \url{https://arxiv.org/abs/2206.05941}.

\bibitem[Huang et~al.(2025)Huang, LeCun, and Balestriero]{llmjepa2025}
Huang, H., LeCun, Y., and Balestriero, R.
\newblock {LLM-JEPA}: Large language models meet joint embedding predictive
  architectures.
\newblock \emph{arXiv preprint arXiv:2509.14252}, 2025.
\newblock URL \url{https://arxiv.org/abs/2509.14252}.

\bibitem[Huang et~al.(2023)Huang, Poursafaei, Danovitch, Fey, Hu, Rossi,
  Leskovec, Bronstein, Rabusseau, and Rabbany]{huang2023temporal}
Huang, S., Poursafaei, F., Danovitch, J., Fey, M., Hu, W., Rossi, E., Leskovec,
  J., Bronstein, M., Rabusseau, G., and Rabbany, R.
\newblock Temporal graph benchmark for machine learning on temporal graphs.
\newblock In \emph{Advances in Neural Information Processing Systems},
  volume~36, 2023.
\newblock URL \url{https://arxiv.org/abs/2307.01026}.

\bibitem[Kang \& McAuley(2018)Kang and McAuley]{sasrec2018}
Kang, W.-C. and McAuley, J.
\newblock Self-attentive sequential recommendation.
\newblock In \emph{2018 IEEE International Conference on Data Mining (ICDM)},
  pp.\  197--206, 2018.
\newblock URL \url{https://arxiv.org/abs/1808.09781}.

\bibitem[Kolda \& Bader(2009)Kolda and Bader]{kolda2009tensor}
Kolda, T.~G. and Bader, B.~W.
\newblock Tensor decompositions and applications.
\newblock \emph{SIAM Review}, 51\penalty0 (3):\penalty0 455--500, 2009.
\newblock \doi{10.1137/07070111X}.

\bibitem[Kuznetsov et~al.(2026)Kuznetsov, Butakov, Munkhoeva, Frolov, and
  Oseledets]{asmi2026}
Kuznetsov, M., Butakov, I., Munkhoeva, M., Frolov, A., and Oseledets, I.
\newblock Information-theoretic unsupervised embedding quality evaluation.
\newblock \emph{ICLR 2026 Workshop on Representational Alignment (Re-Align)},
  2026.
\newblock URL \url{https://openreview.net/forum?id=EwaNoLlEXT}.

\bibitem[Makridakis et~al.(2022)Makridakis, Spiliotis, and
  Assimakopoulos]{makridakis2022m5}
Makridakis, S., Spiliotis, E., and Assimakopoulos, V.
\newblock {M5} accuracy competition: Results, findings, and conclusions.
\newblock \emph{International Journal of Forecasting}, 38\penalty0
  (4):\penalty0 1346--1364, 2022.
\newblock \doi{10.1016/j.ijforecast.2021.11.013}.

\bibitem[Mei et~al.(2024)Mei, Bembom, and Ehmann]{mei2024negative}
Mei, M.~J., Bembom, O., and Ehmann, A.~F.
\newblock Negative feedback for music personalization.
\newblock In \emph{Proceedings of the 32nd ACM Conference on User Modeling,
  Adaptation and Personalization}, pp.\  195--200, 2024.
\newblock \doi{10.1145/3627043.3659553}.

\bibitem[Miller et~al.(2014)Miller, Dickinson, Deitrick, Hu, and
  Wang]{miller2014twitter}
Miller, Z., Dickinson, B., Deitrick, W., Hu, W., and Wang, A.~H.
\newblock {Twitter} spammer detection using data stream clustering.
\newblock \emph{Information Sciences}, 260:\penalty0 64--73, 2014.
\newblock \doi{10.1016/j.ins.2013.11.016}.

\bibitem[Moskvoretskii et~al.(2024{\natexlab{a}})Moskvoretskii, Osin, Shvetsov,
  Udovichenko, Zhelnin, Dukhovny, Zhimerikina, and
  Burnaev]{moskvoretskii2024mlem}
Moskvoretskii, V., Osin, D., Shvetsov, E., Udovichenko, I., Zhelnin, M.,
  Dukhovny, A., Zhimerikina, A., and Burnaev, E.
\newblock Mlem: Generative and contrastive learning as distinct modalities for
  event sequences.
\newblock \emph{arXiv preprint arXiv:2401.15935}, 2024{\natexlab{a}}.

\bibitem[Moskvoretskii et~al.(2024{\natexlab{b}})Moskvoretskii, Osin, Shvetsov,
  Udovichenko, Zhelnin, Dukhovny, Zhimerikina, Efimov, and Burnaev]{mlem2024}
Moskvoretskii, V., Osin, D., Shvetsov, E., Udovichenko, I., Zhelnin, M.,
  Dukhovny, A., Zhimerikina, A., Efimov, A., and Burnaev, E.
\newblock Self-supervised learning in event sequences: A comparative study and
  hybrid approach of generative modeling and contrastive learning.
\newblock \emph{arXiv preprint arXiv:2401.15935}, 2024{\natexlab{b}}.
\newblock URL \url{https://arxiv.org/abs/2401.15935}.

\bibitem[Muennighoff et~al.(2023{\natexlab{a}})Muennighoff, Tazi, Magne, and
  Reimers]{mteb2023}
Muennighoff, N., Tazi, N., Magne, L., and Reimers, N.
\newblock {MTEB}: Massive text embedding benchmark.
\newblock In \emph{Proceedings of EACL}, 2023{\natexlab{a}}.

\bibitem[Muennighoff et~al.(2023{\natexlab{b}})Muennighoff, Tazi, Magne, and
  Reimers]{muennighoff2023mteb}
Muennighoff, N., Tazi, N., Magne, L., and Reimers, N.
\newblock {MTEB}: Massive text embedding benchmark.
\newblock In \emph{Proceedings of the 17th Conference of the European Chapter
  of the Association for Computational Linguistics}, pp.\  2014--2037,
  2023{\natexlab{b}}.
\newblock \doi{10.18653/v1/2023.eacl-main.148}.
\newblock URL \url{https://aclanthology.org/2023.eacl-main.148/}.

\bibitem[Nguyen \& Le(2025)Nguyen and Le]{jepa4rec2025}
Nguyen, M.-A. and Le, D.~D.
\newblock {JEPA4Rec}: Learning effective language representations for
  sequential recommendation via joint embedding predictive architecture.
\newblock In \emph{Proceedings of the Conference on Language Modeling (COLM)},
  2025.
\newblock URL \url{https://arxiv.org/abs/2504.10512}.

\bibitem[Nie et~al.(2023)Nie, Nguyen, Sinthong, and Kalagnanam]{patchtst2023}
Nie, Y., Nguyen, N.~H., Sinthong, P., and Kalagnanam, J.
\newblock A time series is worth 64 words: Long-term forecasting with
  transformers.
\newblock In \emph{International Conference on Learning Representations}, 2023.
\newblock URL \url{https://arxiv.org/abs/2211.14730}.

\bibitem[Osin et~al.(2025)Osin, Udovichenko, Shvetsov, Moskvoretskii, and
  Burnaev]{ebes2025}
Osin, D., Udovichenko, I., Shvetsov, E., Moskvoretskii, V., and Burnaev, E.
\newblock {EBES}: Easy benchmarking for event sequences.
\newblock In \emph{Proceedings of the 31st ACM SIGKDD Conference on Knowledge
  Discovery and Data Mining}, pp.\  5730--5741, 2025.
\newblock URL \url{https://arxiv.org/abs/2410.03399}.

\bibitem[Ostroukhov et~al.(2026)Ostroukhov, Mikhailov, Iashin, Sokolov,
  Akshonov, Protasov, Beloborodov, Mullin, Enzmann, Kolovos, Renders, Nesterov,
  and Repushko]{pragma2026}
Ostroukhov, M., Mikhailov, R., Iashin, V., Sokolov, A., Akshonov, A., Protasov,
  V., Beloborodov, D., Mullin, V., Enzmann, R.~Y., Kolovos, G., Renders, J.,
  Nesterov, P., and Repushko, A.
\newblock {PRAGMA}: Revolut foundation model.
\newblock \emph{arXiv preprint arXiv:2604.08649}, 2026.
\newblock URL \url{https://arxiv.org/abs/2604.08649}.

\bibitem[Pancras et~al.(2012)Pancras, Sriram, and Kumar]{pancras2012empirical}
Pancras, J., Sriram, S., and Kumar, V.
\newblock Empirical investigation of retail expansion and cannibalization in a
  dynamic environment.
\newblock \emph{Management Science}, 58\penalty0 (11):\penalty0 2001--2018,
  2012.
\newblock \doi{10.1287/mnsc.1120.1540}.

\bibitem[Radford et~al.(2019)Radford, Wu, Child, Luan, Amodei, and
  Sutskever]{gpt2}
Radford, A., Wu, J., Child, R., Luan, D., Amodei, D., and Sutskever, I.
\newblock Language models are unsupervised multitask learners.
\newblock \emph{OpenAI technical report}, 2019.
\newblock URL
  \url{https://cdn.openai.com/better-language-models/language_models_are_unsupervised_multitask_learners.pdf}.

\bibitem[Ren et~al.(2024)Ren, Chen, Qiao, Jing, and Others]{beacon2024}
Ren, Y., Chen, Z., Qiao, L., Jing, H., and Others.
\newblock {BEACON}: Benchmark for comprehensive {RNA} tasks and language
  models.
\newblock In \emph{Advances in Neural Information Processing Systems 37
  (NeurIPS), Datasets and Benchmarks Track}, 2024.

\bibitem[Robinson et~al.(2024)Robinson, Ranjan, Hu, Huang, Han, Dobles, Fey,
  Lenssen, Yuan, Zhang, He, and Leskovec]{robinson2024relbench}
Robinson, J., Ranjan, R., Hu, W., Huang, K., Han, J., Dobles, A., Fey, M.,
  Lenssen, J.~E., Yuan, Y., Zhang, Z., He, X., and Leskovec, J.
\newblock {RelBench}: A benchmark for deep learning on relational databases.
\newblock In \emph{Advances in Neural Information Processing Systems},
  volume~37, 2024.
\newblock URL \url{https://arxiv.org/abs/2407.20060}.

\bibitem[Sakhno et~al.(2026)Sakhno, Tomilov, Shakhvalieva, Fedorova, Ruzanova,
  Zoloev, Savchenko, and
  Makarenko]{sakhno2026financialtransactionretrievalcontextual}
Sakhno, A., Tomilov, D., Shakhvalieva, Y., Fedorova, I., Ruzanova, D., Zoloev,
  O., Savchenko, A., and Makarenko, M.
\newblock Financial transaction retrieval and contextual evidence for
  knowledge-grounded reasoning, 2026.
\newblock URL \url{https://arxiv.org/abs/2603.15459}.

\bibitem[Scott \& Nowak(2006)Scott and Nowak]{scott2006learning}
Scott, C. and Nowak, R.~D.
\newblock Learning minimum volume sets.
\newblock \emph{Journal of Machine Learning Research}, 7:\penalty0 665--704,
  2006.
\newblock URL \url{https://jmlr.org/papers/v7/scott06a.html}.

\bibitem[Shestov et~al.(2025)Shestov, Zoloev, Makarenko, Orlov, Fadeev, Kireev,
  and Savchenko]{shestov2025llm4es}
Shestov, A., Zoloev, O., Makarenko, M., Orlov, M., Fadeev, E., Kireev, I., and
  Savchenko, A.
\newblock {LLM4ES}: Learning user embeddings from event sequences via large
  language models.
\newblock In \emph{Proceedings of the 34th ACM International Conference on
  Information and Knowledge Management}, pp.\  5238--5242. Association for
  Computing Machinery, 2025.
\newblock \doi{10.1145/3746252.3760828}.
\newblock URL \url{https://arxiv.org/abs/2508.05688}.

\bibitem[Shi et~al.(2024)Shi, Shirali, and Narasimhan]{shi2024refine}
Shi, J., Shirali, A., and Narasimhan, G.
\newblock {ReFine}: Boosting time series prediction of extreme events by
  reweighting and fine-tuning.
\newblock \emph{arXiv preprint arXiv:2409.14232}, 2024.
\newblock URL \url{https://arxiv.org/abs/2409.14232}.

\bibitem[Shlens(2014)]{PCA}
Shlens, J.
\newblock A tutorial on principal component analysis, 2014.
\newblock URL \url{https://arxiv.org/abs/1404.1100}.

\bibitem[Siffer et~al.(2017)Siffer, Fouque, Termier, and
  Largou{\"e}t]{siffer2017anomaly}
Siffer, A., Fouque, P.-A., Termier, A., and Largou{\"e}t, C.
\newblock Anomaly detection in streams with extreme value theory.
\newblock In \emph{Proceedings of the 23rd ACM SIGKDD International Conference
  on Knowledge Discovery and Data Mining}, pp.\  1067--1075, 2017.
\newblock \doi{10.1145/3097983.3098144}.

\bibitem[Simon(2025)]{simon2025pareto}
Simon, L.
\newblock A generalised comparison of {Pareto/NBD} based forecasts using
  {MCMC}, maximum likelihood, and heuristics.
\newblock \emph{Journal of Business Economics}, 95:\penalty0 1079--1105, 2025.
\newblock \doi{10.1007/s11573-025-01237-8}.

\bibitem[Sun et~al.(2019)Sun, Liu, Wu, Pei, Lin, Ou, and Jiang]{bert4rec2019}
Sun, F., Liu, J., Wu, J., Pei, C., Lin, X., Ou, W., and Jiang, P.
\newblock {BERT4Rec}: Sequential recommendation with bidirectional encoder
  representations from transformer.
\newblock In \emph{Proceedings of the 28th ACM International Conference on
  Information and Knowledge Management (CIKM)}, pp.\  1441--1450, 2019.
\newblock URL \url{https://arxiv.org/abs/1904.06690}.

\bibitem[Tang et~al.(2020)Tang, Liu, Shah, Shi, Mitra, and Wang]{tang2020fate}
Tang, X., Liu, Y., Shah, N., Shi, X., Mitra, P., and Wang, S.
\newblock Knowing your {FATE}: Friendship, action and temporal explanations for
  user engagement prediction on social apps.
\newblock In \emph{Proceedings of the 26th ACM SIGKDD International Conference
  on Knowledge Discovery and Data Mining}, pp.\  2269--2279, 2020.
\newblock \doi{10.1145/3394486.3403276}.

\bibitem[Thilak et~al.(2023)Thilak, Huang, Saremi, Dinh, Goh, Nakkiran,
  Susskind, and Littwin]{lidar2023}
Thilak, V., Huang, C., Saremi, O., Dinh, L., Goh, H., Nakkiran, P., Susskind,
  J.~M., and Littwin, E.
\newblock {LiDAR}: Sensing linear probing performance in joint embedding {SSL}
  architectures.
\newblock \emph{arXiv preprint arXiv:2312.04000}, 2023.
\newblock URL \url{https://arxiv.org/abs/2312.04000}.

\bibitem[Tian et~al.(2020)Tian, Sun, Poole, Krishnan, Schmid, and
  Isola]{tian2020views}
Tian, Y., Sun, C., Poole, B., Krishnan, D., Schmid, C., and Isola, P.
\newblock What makes for good views for contrastive learning?
\newblock In \emph{Advances in Neural Information Processing Systems 33
  (NeurIPS)}, 2020.

\bibitem[Tovanich et~al.(2021)Tovanich, Centellegher, Bennacer~Seghouani,
  Gladstone, Matz, and Lepri]{tovanich2021spending}
Tovanich, N., Centellegher, S., Bennacer~Seghouani, N., Gladstone, J., Matz,
  S., and Lepri, B.
\newblock Inferring psychological traits from spending categories and dynamic
  consumption patterns.
\newblock \emph{EPJ Data Science}, 10:\penalty0 24, 2021.
\newblock \doi{10.1140/epjds/s13688-021-00281-y}.

\bibitem[Tucker(1966)]{Tucker1966}
Tucker, L.~R.
\newblock Some mathematical notes on three-mode factor analysis.
\newblock \emph{Psychometrika}, 31\penalty0 (3):\penalty0 279--311, sep 1966.
\newblock ISSN 1860-0980.
\newblock \doi{10.1007/BF02289464}.
\newblock URL \url{https://doi.org}.

\bibitem[{UEA and UCR Time Series Classification
  Archives}(2018)]{data_electric_devices}
{UEA and UCR Time Series Classification Archives}.
\newblock Electric devices dataset, 2018.
\newblock URL
  \url{https://www.timeseriesclassification.com/description.php?Dataset=ElectricDevices}.
\newblock Accessed 2026-07-25.

\bibitem[Wang et~al.(2015)Wang, Zubiaga, Liakata, and Procter]{wang2015tweet}
Wang, B., Zubiaga, A., Liakata, M., and Procter, R.
\newblock Making the most of tweet-inherent features for social spam detection
  on {Twitter}.
\newblock In \emph{Proceedings of the 5th Workshop on Making Sense of
  Microposts}, pp.\  10--16, 2015.
\newblock URL \url{https://ceur-ws.org/Vol-1395/paper_07.pdf}.

\bibitem[Wang et~al.(2022)Wang, Yang, Huang, Jiao, Yang, Jiang, Majumder, and
  Wei]{e52022}
Wang, L., Yang, N., Huang, X., Jiao, B., Yang, L., Jiang, D., Majumder, R., and
  Wei, F.
\newblock Text embeddings by weakly-supervised contrastive pre-training.
\newblock \emph{arXiv preprint arXiv:2212.03533}, 2022.
\newblock URL \url{https://arxiv.org/abs/2212.03533}.

\bibitem[Wei et~al.(2026)Wei, Dang, Guo, Zhao, and
  Sun]{wei2026fusionalignmentenhancementlarge}
Wei, Z., Dang, Y., Guo, G., Zhao, C., and Sun, Z.
\newblock Fusion and alignment enhancement with large language models for
  tail-item sequential recommendation, 2026.
\newblock URL \url{https://arxiv.org/abs/2604.03688}.

\bibitem[Wolters \& Huchzermeier(2021)Wolters and
  Huchzermeier]{wolters2021joint}
Wolters, J. and Huchzermeier, A.
\newblock Joint in-season and out-of-season promotion demand forecasting in a
  retail environment.
\newblock \emph{Journal of Retailing}, 97\penalty0 (4):\penalty0 726--745,
  2021.
\newblock \doi{10.1016/j.jretai.2021.01.003}.

\bibitem[WU et~al.(2025)WU, Zhang, and Farnia]{wu2025when}
WU, Y., Zhang, J., and Farnia, F.
\newblock When kernels multiply, clusters unify: Fusing embeddings with the
  kronecker product.
\newblock In \emph{The Thirty-ninth Annual Conference on Neural Information
  Processing Systems}, 2025.
\newblock URL \url{https://openreview.net/forum?id=XougXwZAHI}.

\bibitem[Xie et~al.(2022{\natexlab{a}})Xie, Sun, Liu, Wu, Gao, Ding, and
  Cui]{cl4srec2022}
Xie, X., Sun, F., Liu, Z., Wu, S., Gao, J., Ding, B., and Cui, B.
\newblock Contrastive learning for sequential recommendation.
\newblock In \emph{Proceedings of the 38th IEEE International Conference on
  Data Engineering}, 2022{\natexlab{a}}.
\newblock URL \url{https://arxiv.org/abs/2010.14395}.

\bibitem[Xie et~al.(2022{\natexlab{b}})Xie, Zhang, Cao, Lin, Bao, Yao, Dai, and
  Hu]{simmim2022}
Xie, Z., Zhang, Z., Cao, Y., Lin, Y., Bao, J., Yao, Z., Dai, Q., and Hu, H.
\newblock {SimMIM}: A simple framework for masked image modeling.
\newblock In \emph{Proceedings of the IEEE/CVF Conference on Computer Vision
  and Pattern Recognition}, pp.\  9653--9663, 2022{\natexlab{b}}.
\newblock URL \url{https://arxiv.org/abs/2111.09886}.

\bibitem[Xu et~al.(2022)Xu, Lu, Zhang, Zhu, Ma, Zhang, Liu, and Tang]{peer2022}
Xu, M., Lu, J., Zhang, Z., Zhu, Z., Ma, C., Zhang, Y., Liu, R., and Tang, J.
\newblock {PEER}: A comprehensive and multi-task benchmark for protein sequence
  understanding.
\newblock In \emph{Advances in Neural Information Processing Systems 35
  (NeurIPS), Datasets and Benchmarks Track}, 2022.

\bibitem[Yang et~al.(2021)Yang, Chi, Chuang, Lai, Lakhotia, Lin, Liu, Shi,
  Chang, Lin, Huang, Tseng, Lee, Liu, Huang, Dong, Li, Watanabe, Mohamed, and
  Lee]{superb2021}
Yang, S.-w., Chi, P.-H., Chuang, Y.-S., Lai, C.-I.~J., Lakhotia, K., Lin,
  Y.~Y., Liu, A.~T., Shi, J., Chang, X., Lin, G.-T., Huang, T.-H., Tseng,
  W.-C., Lee, K.-t., Liu, D.-R., Huang, Z., Dong, S., Li, S.-W., Watanabe, S.,
  Mohamed, A., and Lee, H.-y.
\newblock {SUPERB}: Speech processing universal {PERformance} benchmark.
\newblock In \emph{Interspeech}, 2021.

\bibitem[Yue et~al.(2022)Yue, Wang, Duan, Yang, Huang, Tong, and
  Xu]{ts2vec2022}
Yue, Z., Wang, Y., Duan, J., Yang, T., Huang, C., Tong, Y., and Xu, B.
\newblock {TS2Vec}: Towards universal representation of time series.
\newblock In \emph{Proceedings of the AAAI Conference on Artificial
  Intelligence}, volume~36, pp.\  8980--8987, 2022.
\newblock URL \url{https://arxiv.org/abs/2106.10466}.

\bibitem[Zhang et~al.(2025{\natexlab{a}})Zhang, Liu, Qiu, Liu, Pei, Wang, and
  Long]{timesbert2025}
Zhang, H., Liu, Y., Qiu, Y., Liu, H., Pei, Z., Wang, J., and Long, M.
\newblock {TimesBERT}: A {BERT}-style foundation model for time series
  understanding.
\newblock \emph{arXiv preprint arXiv:2502.21245}, 2025{\natexlab{a}}.
\newblock URL \url{https://arxiv.org/abs/2502.21245}.

\bibitem[Zhang et~al.(2024)Zhang, Wu, Dascalu, and Harris]{zhang2024novel}
Zhang, Y., Wu, R., Dascalu, S.~M., and Harris, Jr., F.~C.
\newblock A novel extreme adaptive {GRU} for multivariate time series
  forecasting.
\newblock \emph{Scientific Reports}, 14\penalty0 (1):\penalty0 2991, 2024.
\newblock \doi{10.1038/s41598-024-53460-y}.

\bibitem[Zhang et~al.(2025{\natexlab{b}})Zhang, Li, Long, Zhang, Lin, Yang,
  Xie, Yang, Liu, Lin, Huang, and Zhou]{zhang2025qwen3embeddingadvancingtext}
Zhang, Y., Li, M., Long, D., Zhang, X., Lin, H., Yang, B., Xie, P., Yang, A.,
  Liu, D., Lin, J., Huang, F., and Zhou, J.
\newblock Qwen3 embedding: Advancing text embedding and reranking through
  foundation models, 2025{\natexlab{b}}.
\newblock URL \url{https://arxiv.org/abs/2506.05176}.

\bibitem[Zhou(2021)]{data_ett}
Zhou, H.
\newblock {ETDataset}: Electricity transformer temperature dataset, 2021.
\newblock URL \url{https://github.com/zhouhaoyi/ETDataset}.
\newblock Accessed 2026-07-25.

\bibitem[Zhou et~al.(2020)Zhou, Wang, Zhao, Zhu, Wang, Zhang, Wang, and
  Wen]{s3rec2020}
Zhou, K., Wang, H., Zhao, W.~X., Zhu, Y., Wang, S., Zhang, F., Wang, Z., and
  Wen, J.-R.
\newblock {$S^3$-Rec}: Self-supervised learning for sequential recommendation
  with mutual information maximization.
\newblock In \emph{Proceedings of the 29th ACM International Conference on
  Information and Knowledge Management}, 2020.
\newblock URL \url{https://arxiv.org/abs/2008.07873}.

\end{thebibliography}
\clearpage

\appendix
\section*{Appendix Contents}
\begingroup
\small
\etocsettocstyle{}{}
\etocsetnexttocdepth{subsection}
\tableofcontents
\endgroup
\renewcommand{\addcontentsline}[3]{%
  \ifstrequal{#2}{section}{\appendixcontentsline{#1}{#2}{#3}}{}%
  \ifstrequal{#2}{subsection}{\appendixcontentsline{#1}{#2}{#3}}{}}
\setcounter{section}{0}
\setcounter{subsection}{0}
\setcounter{subsubsection}{0}
\renewcommand{\thesection}{S.\arabic{section}}
\renewcommand{\thesubsection}{\thesection.\arabic{subsection}}
\renewcommand{\thesubsubsection}{\thesubsection.\arabic{subsubsection}}
\renewcommand{\theHsection}{supplement.\arabic{section}}
\renewcommand{\theHsubsection}{\theHsection.\arabic{subsection}}
\renewcommand{\theHsubsubsection}{\theHsubsection.\arabic{subsubsection}}
\setcounter{figure}{0}
\setcounter{table}{0}
\setcounter{equation}{0}
\renewcommand{\thefigure}{S\arabic{figure}}
\renewcommand{\thetable}{S\arabic{table}}
\renewcommand{\theequation}{S\arabic{equation}}
\renewcommand{\theHfigure}{supplement.\arabic{figure}}
\renewcommand{\theHtable}{supplement.\arabic{table}}
\renewcommand{\theHequation}{supplement.\arabic{equation}}
\section{Datasets}
\label{app:datasets}
\newlength{\originalparskip}
\setlength{\originalparskip}{\parskip}
\setlength{\parskip}{10pt plus 1pt minus .5pt}

We selected 12 public datasets across four domains to study how well the same sequence representation supports different downstream tasks. The datasets vary in event frequency, sequence length and feature types. We retained seven source-provided targets and constructed 35 additional targets, yielding 42 dataset--task settings (Table~\ref{tab:target-rules}).

\subsection{Practical Relevance of the Targets}
\label{app:target-motivation}

\paragraph{Transactions.}
Financial institutions use transaction histories for a variety of downstream tasks. For example, Revolut evaluates a shared encoder on credit scoring, fraud detection, customer lifetime value prediction, and product recommendation, among other tasks~\citep{pragma2026}. Visa similarly evaluates TransactionGPT on transaction prediction and anomaly detection~\citep{transactiongpt2025}.

To capture this diversity, we complement the original dataset labels with targets describing customer spending and activity. Predicting purchase frequency and expenditure is a well-established problem in customer behaviour modelling~\citep{fader2009probability,simon2025pareto}. We evaluate these quantities at different temporal scales, from short-term transaction activity to cumulative expenditure over 10 to 30 days.

In AGE, we use the coefficient of variation of payment amounts to characterise individual spending variability~\citep{tovanich2021spending} and identify customers in the upper tail of its distribution. In Retail, we consider unusually large loyalty point redemptions. Modelling redemption behaviour supports the analysis of purchasing patterns and the financial planning of loyalty programmes~\citep{dorotic2014redemption,goic2025breakage}.

\paragraph{RecSys.}
Music recommendation systems use listening histories to model user preferences. For example, \citet{hansen2020contextual} learn context-dependent user embeddings from Spotify listening data to predict which tracks users will stream next.

Event counts measure short-term activity, one aspect of user engagement~\citep{tang2020fate}. On Taobao, the purchase-to-view ratio helps distinguish frequent buyers from frequent browsers. We also ask whether shoppers buy an item they saved without adding it to the cart in between. On Zvuk and 30Music, we measure total listening time alongside variation in play duration. This distinguishes consistently short plays from a mix of short and long plays with the same total duration. The dominant track cluster on Zvuk captures future preferences. On Yambda, we distinguish organic from recommended listening and measure the total duration of selected tracks. The dislike-to-listen ratio captures negative feedback, a useful signal for music recommendations~\citep{mei2024negative}.

\paragraph{Time Series.}
Retail demand planning requires sales forecasts at different horizons~\citep{makridakis2022m5}. On Favorita and Rossmann, next-day sales can inform staffing and cumulative sales can guide replenishment. Sales peaks pose a further forecasting challenge~\citep{wolters2021joint}. On Rossmann, we predict unusually large sales peaks relative to median daily sales over the next 60 days.

Nearby branches of the same chain can compete for customers~\citep{pancras2012empirical}. We test whether sales histories reveal store type on both datasets and, on Favorita, whether a store is the chain's only branch in its city.

For equipment monitoring, we use power readings to identify device types and predict changes in demand on Electric Devices~\citep{data_electric_devices}. On ETT, we predict changes in transformer oil temperature~\citep{data_ett}.

\paragraph{Text.}
Twitter spam detection uses message-level features such as mention frequency and punctuation usage~\citep{wang2015tweet} and has also been formulated as an anomaly detection problem~\citep{miller2014twitter}. We complement the original sentiment classification task with two targets capturing these properties. Regression estimates the number of mention markers (\texttt{@}) removed from the tweet, while anomaly detection identifies tweets with unusually dense punctuation.

\subsection{Target Construction}
\label{app:target-construction}

\paragraph{Target construction principles.}
We chose targets with a clear interpretation in each domain and omitted tasks for which the available data did not support a meaningful definition (Table~\ref{tab:task-coverage}). We screened candidate targets for trivial predictability using a GRU-based model with fixed hyperparameters and replaced those yielding near-perfect performance.

We derive targets from future observations, observed sequences and metadata. RelBench and the Temporal Graph Benchmark construct targets from future observations~\citep{robinson2024relbench,huang2023temporal}. SentEval derives probing labels directly from the input~\citep{conneau2018you}, and MTEB uses existing metadata~\citep{muennighoff2023mteb}.

Table~\ref{tab:appendix-class-anomaly} reports the number of classes, the share of the most frequent class and the prevalence of positive anomaly labels. We compute these statistics on the training examples for each task before setting aside validation data (Section~\ref{app:splits}).

\begin{figure}[t]
    \centering
    \resizebox{0.98\columnwidth}{!}{%
    \begin{tikzpicture}[
        font=\small,
        >=Stealth,
        event/.style={
            draw=blue!55!black,
            fill=blue!20,
            rounded corners=0.5pt,
            minimum width=0.32cm,
            minimum height=0.43cm,
            inner sep=0pt
        },
        futureevent/.style={
            event,
            draw=teal!65!black,
            fill=teal!20
        },
        embedding/.style={
            draw=blue!55!black,
            fill=blue!7,
            rounded corners=2pt,
            minimum width=2.65cm,
            minimum height=0.85cm,
            align=center
        },
        target/.style={
            draw=teal!65!black,
            fill=teal!7,
            rounded corners=2pt,
            minimum width=2.3cm,
            minimum height=0.85cm,
            align=center
        },
        flow/.style={
            ->,
            semithick
        },
        derive/.style={
            ->,
            dashed,
            semithick,
            teal!65!black
        }
    ]

    \node[anchor=west, font=\small\bfseries]
        at (0,0)
        {(a) Information preservation};

    \node at (3.5,-0.5)
        {Observed sequence};

    \foreach \i in {0,...,13}{
        \node[event] (a\i)
            at ({0.45+0.46*\i},-1.0) {};
    }

    \draw[gray]
        (0.25,-1.30) --
        (0.25,-1.42) --
        (6.65,-1.42) --
        (6.65,-1.30);

    \node[embedding] (za)
        at (1.65,-2.55)
        {Sequence\\embedding};

    \node[target] (ya)
        at (5.35,-2.55)
        {Observed\\property};

    \draw[flow]
        (1.65,-1.42) --
        node[left, font=\scriptsize]{Encode}
        (za.north);

    \draw[derive]
        (5.35,-1.42) --
        node[right, font=\scriptsize]{Derive}
        (ya.north);

    \draw[flow]
        (za.east) --
        node[above, font=\scriptsize]{Probe}
        (ya.west);

    \node[font=\scriptsize\itshape]
        at (3.5,-3.35)
        {What information remains recoverable?};

    \draw[gray!40]
        (0,-3.70) -- (7.0,-3.70);

    \begin{scope}[yshift=-4.15cm]

        \node[anchor=west, font=\small\bfseries]
            at (0,0)
            {(b) Predictive utility};

        \node at (1.95,-0.5)
            {Observed history};

        \node at (5.55,-0.5)
            {Target window};

        \foreach \i in {0,...,8}{
            \node[event] (b\i)
                at ({0.35+0.43*\i},-1.0) {};
        }

        \foreach \i in {0,...,4}{
            \node[futureevent] (f\i)
                at ({4.65+0.43*\i},-1.0) {};
        }

        \draw[densely dashed, gray]
            (4.25,-0.65) -- (4.25,-1.55);

        \node[embedding] (zb)
            at (1.65,-2.55)
            {Sequence\\embedding};

        \node[target] (yb)
            at (5.35,-2.55)
            {Future\\outcome};

        \draw[flow]
            (1.65,-1.32) --
            node[left, font=\scriptsize]{Encode}
            (zb.north);

        \draw[derive]
            (5.35,-1.32) --
            node[right, font=\scriptsize]{Derive}
            (yb.north);

        \draw[flow]
            (zb.east) --
            node[above, font=\scriptsize]{Probe}
            (yb.west);

        \node[font=\scriptsize\itshape]
            at (3.5,-3.35)
            {What information is predictive of future events?};

    \end{scope}

    \end{tikzpicture}%
    }
    \caption{
        Two evaluation objectives underlying constructed
        downstream targets.
        (a) Targets derived from observed sequences assess
        whether information present in the input remains
        recoverable from a fixed-dimensional embedding.
        (b) Targets derived from future observations assess
        the predictive utility of representations.
        The encoder sees only the history to the left of
        the vertical dashed line.
        Dashed arrows denote target construction, while
        solid arrows denote encoding and downstream
        prediction.
    }
    \label{fig:target_scope}
\end{figure}
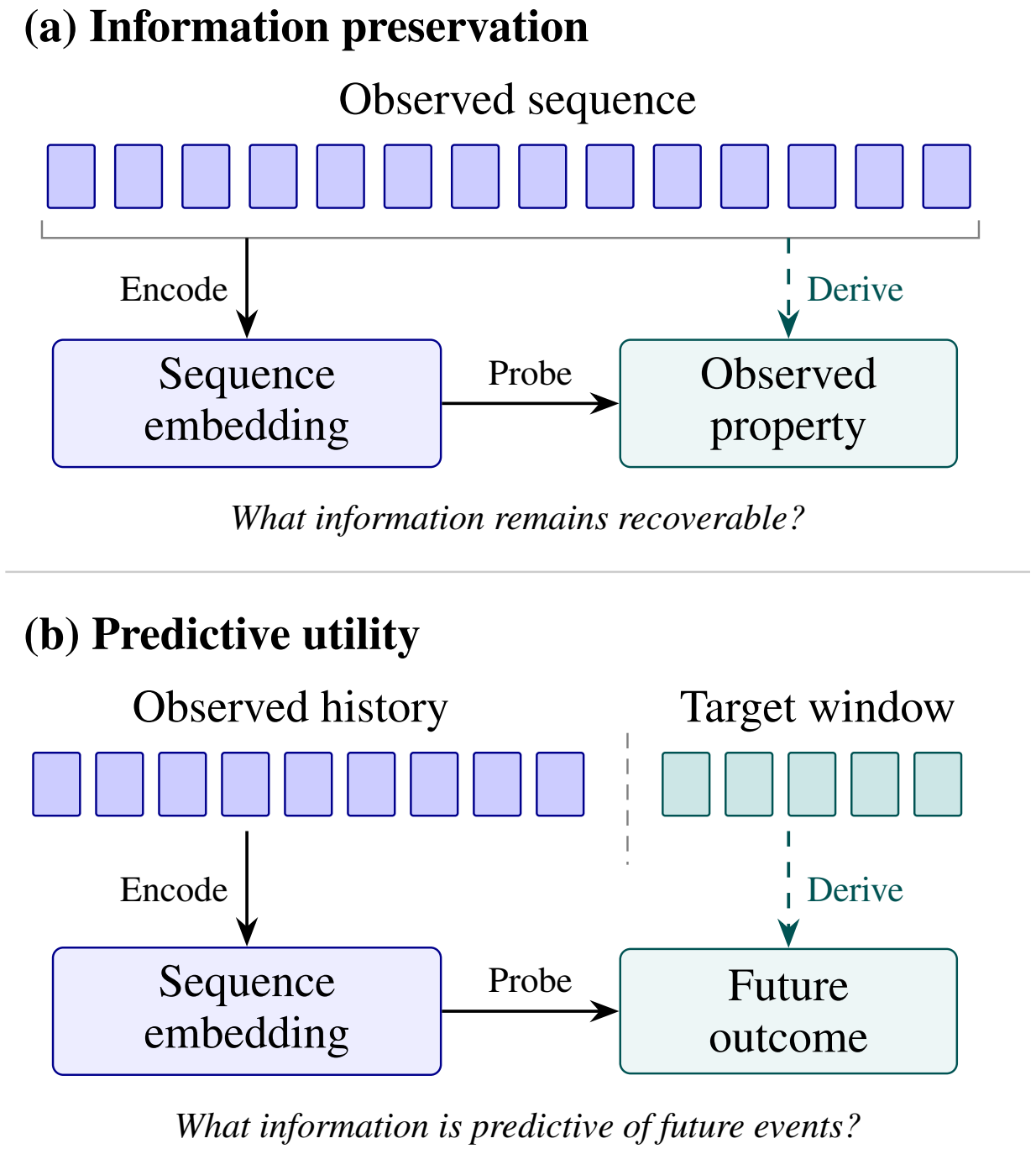

\begin{table}[!htb]
\caption{Class balance and anomaly prevalence in the training split. Percentages refer to the corresponding task.}
\label{tab:appendix-class-anomaly}
\footnotesize
\setlength{\tabcolsep}{2pt}
\renewcommand{\arraystretch}{1.25}
\centering
\begin{tabular*}{\linewidth}{@{\extracolsep{\fill}}lcrr@{}}
\toprule
\multirow{2}{*}{Dataset} & \multicolumn{2}{c}{Classification} & Anomaly detection\\
\cmidrule(lr){2-3}\cmidrule(l){4-4}
& Classes & Largest class & Positive rate\\
\midrule
\domgroup{4}{Transactions}
AGE & 4 & 25.30\% & 5.07\% \\
AlphaBattle & 5 & 51.99\% & 2.76\% \\
Retail & 4 & 27.29\% & 2.18\% \\
\addlinespace[.9pt]
\domgroup{4}{RecSys}
Taobao & 4 & 64.86\% & 4.59\% \\
Zvuk & 128 & 34.73\% & 5.00\% \\
30Music & 4 & 25.16\% & 1.66\% \\
Yambda & 2 & 57.65\% & 4.95\% \\
\addlinespace[.9pt]
\domgroup{4}{Time Series}
Electric~Devices & 7 & 26.90\% & \notarget \\
ETT & \notarget & \notarget & \notarget \\
Favorita & 5 & 37.50\% & 25.00\% \\
Rossmann & 4 & 53.74\% & 5.00\% \\
\addlinespace[.9pt]
\domgroup{4}{Text}
Twitter & 2 & 50.00\% & 4.28\% \\
\bottomrule
\end{tabular*}

\end{table}

\begin{table}[!htb]
\caption{Target horizons. G marks global targets and \notarget{} marks unavailable tasks. Local horizons use hours, days or steps.}
\label{tab:dataset-horizons}
\footnotesize
\renewcommand{\arraystretch}{1.25}
\setlength{\tabcolsep}{2pt}
\centering
\begin{tabular*}{\linewidth}{@{\extracolsep{\fill}}lcccc@{}}
\toprule
\multirow{2}{*}{Dataset} & \multicolumn{4}{c}{Target horizon} \\
\cmidrule(l){2-5}
& C & R & F & A \\
\midrule
\domgroup{5}{Transactions}
AGE & G & 30d & Rest of day & G \\
AlphaBattle & G & 30d & Rest of hour & G \\
Retail & G & 10d & Rest of hour & 10d \\
\addlinespace[.9pt]
\domgroup{5}{RecSys}
Taobao & 48h & 48h & Rest of hour & G \\
Zvuk & 40d & 40d & Rest of day & 40d \\
30Music & G & 3d & Rest of day & G \\
Yambda & G & 10d & Rest of hour & G \\
\addlinespace[.9pt]
\domgroup{5}{Time Series}
Electric~Devices & G & \notarget & 1 step & \notarget \\
ETT & \notarget & \notarget & 1 step & \notarget \\
Favorita & G & 30d & Next day & G \\
Rossmann & G & 60d & Next day & 60d \\
\addlinespace[.9pt]
\domgroup{5}{Text}
Twitter & G & G & \notarget & G \\
\bottomrule
\end{tabular*}

\end{table}

\paragraph{Global and local targets.}
A \emph{global target} assigns one label to an entity or its observed history. For example, the age group in AGE comes from the source data, whereas the mention count in Twitter is computed from the tweet itself. The latter tests whether this information remains recoverable from the embedding (Figure~\ref{fig:target_scope}a).

Each sampled time frame yields a \emph{local target} computed from events in the target window. The encoder sees only the observed history (Figure~\ref{fig:target_scope}b). On AGE, we predict total spending over 30 days and the number of transactions remaining that day. All forecasting targets and all regression targets except Twitter are local. Classification and anomaly detection include both scopes (Table~\ref{tab:dataset-horizons}).

\paragraph{Construction of anomaly targets.}
Anomaly annotations are particularly scarce in public
sequence datasets, despite their importance for applications
such as fraud detection in banking and detecting
automated activity on music platforms. Anomaly definitions
vary with the application domain and data properties.
A common statistical perspective relates anomalies to
outliers, characterised by observations in low-probability
regions or extreme values in distribution tails
\citep{scott2006learning,siffer2017anomaly}.

We construct anomaly targets from statistical properties
of sequence histories and future observations. We use
percentile-based thresholds, following existing approaches
to extreme-event prediction
\citep{ding2019modeling,shi2024refine,zhang2024novel}.
Examples include unusually high payment variability in AGE,
listening-duration variability in Zvuk, and dislike-to-listen
ratios in Yambda. We complement these statistical definitions
with source-provided anomaly labels, atypical combinations
of behavioural characteristics, and rare conditions derived
from metadata.

Although these anomaly definitions may differ from those
used in specific applications, the evaluation asks whether
sequence representations preserve information about rare
or atypical behaviour. Anomaly targets can be global or local, depending on the dataset.

\begin{figure*}[p]
\centering
\includegraphics[width=\textwidth]{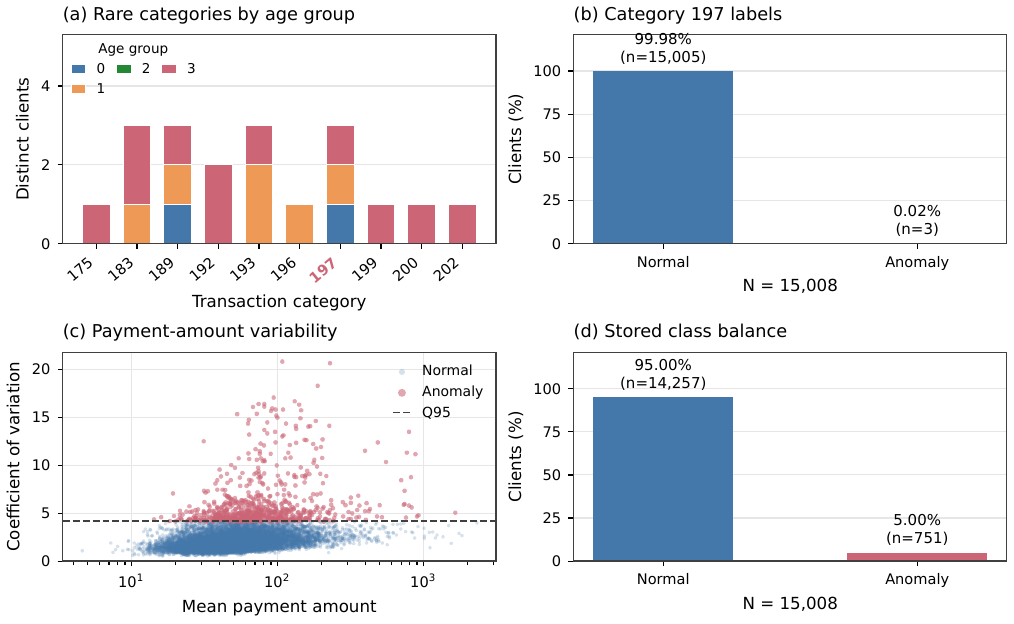}
\caption{Target construction on AGE. (a) Number of clients from each age group in rare transaction categories selected using Q05 of transaction counts. Category 197 is highlighted. (b) Class distribution of the initial target based on the occurrence of category 197. (c) Coefficient of variation (CV) against mean payment amount for normal and anomalous clients. The dashed line indicates the Q95 threshold used to identify anomalies. (d) Class distribution of the selected CV-based target. All panels use the same subset of 15,008 clients.}
\label{fig:target_design}
\end{figure*}

\paragraph{Illustrative example on AGE.}
We first considered transactions in rare categories as indicators of unusual spending. We selected categories whose transaction counts fell below the fifth percentile. Most covered only one age group, but categories 189 and 197 each covered three (Figure~\ref{fig:target_design}a).

For each of these two categories, we split transaction histories at the first occurrence of the event. The model achieved high accuracy on both candidate targets. However, positive examples were so scarce that a majority-class predictor could also achieve high accuracy (Figure~\ref{fig:target_design}b).

We therefore used the coefficient of variation of payment amounts to compare spending variability across clients with different spending levels,
\[
    \mathrm{CV} = \frac{\sigma}{\mu},
\]
where $\sigma$ and $\mu$ denote the standard deviation and mean of a client's payment amounts. We label clients above the 95th percentile of CV as anomalies. This threshold retains more positive examples than the 99th percentile while identifying clients with unusually variable payments (Figure~\ref{fig:target_design}c,d). High payment variability alone does not establish fraud.

\begin{table*}[p]
\caption{Target definitions by task. Each row describes one dataset--task pair. \defaulttarget{} marks a source-provided target.}
\label{tab:target-rules}
\newcommand{\targetrule}{\noalign{\vskip 1.3pt\color{black!22}\hrule height .28pt\vskip 1.3pt}}
{\footnotesize
\setlength{\tabcolsep}{4pt}
\renewcommand{\arraystretch}{1.04}
\begin{tabular*}{\linewidth}{@{\extracolsep{\fill}}llll@{}}
\toprule
Rule & Formula & Dataset & Description\\
\midrule
\domgroup{4}{Classification}
\multirow{7}{*}{Label or metadata} & \multirow{7}{*}{\textemdash{}} & AGE~\defaulttarget{} & Customer age group\\
 &  & Retail~\defaulttarget{} & Age group (boundaries at 35, 45 and 60 years)\\
 &  & AlphaBattle & Financial product the customer applied for\\
 &  & Electric Devices~\defaulttarget{} & Device type\\
 &  & Favorita & Store type\\
 &  & Rossmann~\defaulttarget{} & Store type\\
 &  & Twitter~\defaulttarget{} & Tweet sentiment\\
\targetrule
\multirow{2}{*}{Most frequent category} & \multirow{2}{*}{$\operatorname{mode}_{i\in W}c_i$} & Zvuk & Most frequent track cluster\\
 &  & Yambda~\defaulttarget{} & Listening source (organic or recommended)\\
\targetrule
\multirow{2}{*}{Quantile bins} & \multirow{2}{*}{$\operatorname{bin}_{Q}(v)$} & Taobao & Purchases per view, split at $Q_{40},Q_{70},Q_{85}$\\
 &  & 30Music & Listening time CV, split at $Q_{25},Q_{50},Q_{75}$\\
\domgroup{4}{Regression}
\multirow{8}{*}{Total value} & \multirow{8}{*}{$g(\sum_{i\in W}v_i)$} & AGE & Total payment amount\\
 &  & AlphaBattle & Total transaction amount\\
 &  & Retail & Sum of positive purchase amounts\\
 &  & Zvuk & Total listening time\\
 &  & 30Music & Total listening time\\
 &  & Yambda & Sum of full track lengths\\
 &  & Favorita & Total sales across product groups\\
 &  & Rossmann & Standardised total sales\\
\targetrule
\multirow{2}{*}{Count} & $L(N_W)$ & Taobao & All events in the next 48 hours\\
 & $N_{\texttt{@}}$ & Twitter & Number of \texttt{@} symbols in the original tweet\\
\domgroup{4}{Forecasting}
\multirow{7}{*}{Remaining events} & \multirow{7}{*}{$L(B)$} & AGE & Transactions left in the current day\\
 &  & AlphaBattle & Transactions left in the current hour\\
 &  & Retail & Purchase events left in the current hour\\
 &  & Taobao & Events left in the current hour\\
 &  & Zvuk & Events left in the current day\\
 &  & 30Music & Events left in the current day\\
 &  & Yambda & Events left in the current hour\\
\targetrule
\multirow{2}{*}{Next-step change} & \multirow{2}{*}{$v_{t+1}-v_t$} & Electric Devices & Change in power demand\\
 &  & ETT & Change in transformer oil temperature\\
\targetrule
\multirow{2}{*}{Next-step value} & \multirow{2}{*}{$v_{t+1}$} & Favorita & Next day's sales across product groups\\
 &  & Rossmann & Next day's sales\\
\domgroup{4}{Anomaly detection}
Recorded outcome & \textemdash{} & AlphaBattle~\defaulttarget{} & Client default\\
\targetrule
\multirow{2}{*}{High variability} & \multirow{2}{*}{$\mathcal{A}(\mathrm{CV}(v))$} & AGE & Variability of payment amounts\\
 &  & Zvuk & Variability of listening times\\
\targetrule
Conditional variability & $\mathcal{A}(\mathrm{CV}(v))\,\mathbf{1}[\bar v<Q_{95}(\bar v)]$ & 30Music & High CV with mean listening time below its $Q_{95}$\\
\targetrule
\multirow{2}{*}{High ratio} & \multirow{2}{*}{$\mathcal{A}(r)$} & Yambda & Dislikes per listen, $r=(N_{\rm dislike}+1)/(N_{\rm listen}+1)$\\
 &  & Rossmann & Sales peaks, $r=\max(v)/(\mathrm{median}(v)+10^{-6})$\\
\targetrule
\multirow{2}{*}{Fixed threshold} & \multirow{2}{*}{$\mathbf{1}[v>\tau]$} & Retail & Total loyalty points redeemed, $\tau=2$\\
 &  & Twitter & Share of punctuation in the cleaned text, $\tau=0.10$\\
\targetrule
Event order & $\mathbf{1}[\text{favourite}\to\text{purchase}]$ & Taobao & Same item, no cart addition between the two events\\
\targetrule
Store location & $\mathbf{1}[N_{\rm stores}=1]$ & Favorita & Only store of the chain in its city\\
\bottomrule
\end{tabular*}\par}
\smallskip
{\footnotesize A dash indicates that the target is obtained directly from a label or metadata field. $W$ is the observed history or future window (Table~\ref{tab:dataset-horizons}). $N_W$ counts events in $W$ and $B$ counts events left in the current hour or day. We use $L(z)=\log(1+z)$ and set $g=L$ except for Rossmann, where we standardise sales totals.\par
\smallskip
$\mathrm{CV}(v)=\sigma(v)/\bar v$ and $\mathcal{A}(z)=\mathbf{1}[z>Q_{95}(z)]$. $Q_p$ is the $p$th percentile. $\operatorname{bin}_{Q}$ assigns values to bins with boundaries $Q$. At a boundary, Taobao uses the lower bin and 30Music the upper bin. We set the Taobao ratio to zero for windows with no views.\par}

\end{table*}

\subsection{Data Sources and Preprocessing}
\label{app:dataset-sources}
\label{app:preprocessing-details}

\paragraph{Data sources and released annotations.}
Table~\ref{tab:dataset-scale} links to the original datasets. We refer to X5 Retail Hero as Retail and to Sentiment140 as Twitter. We release entity IDs, targets, split assignments and target window start indices on Hugging Face. Our GitHub scripts use these annotations and the original data to reconstruct the inputs and splits.

\paragraph{Sequence statistics.} Table~\ref{tab:dataset-scale} counts each history once, including events before the test period. Under GTS, we count entities with a valid test time frame. For AlphaBattle, we count distinct entities across the source partitions. For Twitter, we count all tweets before splitting by entity.

\begin{table*}[p]
\caption{Sequence statistics by dataset. Lengths are measured in events. K and M denote thousands and millions. Dataset names link to the original sources.}
\label{tab:dataset-scale}
\footnotesize
\renewcommand{\arraystretch}{1.18}
\setlength{\tabcolsep}{17pt}
\centering
\begin{tabular}{@{}lrrrrrr@{}}
\toprule
\multirow{2}{*}{Dataset} & \multirow{2}{*}{Sequences} & \multirow{2}{*}{Events} & \multicolumn{4}{c}{Sequence length} \\
\cmidrule(l){4-7}
& & & Min & Mean & P99 & Max \\
\midrule
\domgroup{7}{Transactions}
\href{https://ods.ai/competitions/sberbank-sirius-lesson/data}{AGE} & 30.0K & 26.4M & 700 & 882 & 1.14K & 1.15K \\
\href{https://www.kaggle.com/datasets/mrmorj/alfabattle-20}{AlphaBattle} & 1.46M & 443.4M & 6 & 304 & 1.54K & 9.58K \\
\href{https://ods.ai/competitions/x5-retailhero-uplift-modeling/data}{Retail} & 212.3K & 33.5M & 6 & 158 & 560 & 2.51K \\
\addlinespace[.9pt]
\domgroup{7}{RecSys}
\href{https://tianchi.aliyun.com/dataset/46}{Taobao} & 7.44K & 11.3M & 25 & 1.52K & 7.51K & 31.0K \\
\href{https://www.kaggle.com/datasets/alexxl/zvuk-dataset}{Zvuk} & 62.8K & 143.6M & 10 & 2.29K & 12.4K & 132.6K \\
\href{https://remaplab.deib.polimi.it/resources/}{30Music} & 21.6K & 22.7M & 11 & 1.05K & 8.33K & 89.1K \\
\href{https://huggingface.co/datasets/yandex/yambda}{Yambda} & 8.28K & 46.4M & 11 & 5.60K & 24.5K & 27.7K \\
\addlinespace[.9pt]
\domgroup{7}{Time Series}
\href{https://www.timeseriesclassification.com/description.php?Dataset=ElectricDevices}{Electric~Devices} & 8.93K & 856.9K & 96 & 96 & 96 & 96 \\
\href{https://github.com/zhouhaoyi/ETDataset}{ETT} & 206 & 138.4K & 672 & 672 & 672 & 672 \\
\href{https://www.kaggle.com/competitions/favorita-grocery-sales-forecasting/data}{Favorita} & 54 & 90.9K & 1.68K & 1.68K & 1.68K & 1.68K \\
\href{https://www.kaggle.com/competitions/rossmann-store-sales/data}{Rossmann} & 1.12K & 1.0M & 758 & 912 & 942 & 942 \\
\addlinespace[.9pt]
\domgroup{7}{Text}
\href{https://www.kaggle.com/datasets/kazanova/sentiment140/data}{Twitter} & 1.60M & 117.7M & 6 & 74 & 140 & 373 \\
\bottomrule
\end{tabular}

\end{table*}

\paragraph{Feature encoding.} We rank categories by frequency. To limit the memory required for large embedding tables, we cap the vocabulary of track or item identifiers in three datasets (Table~\ref{tab:dataset-features}). Identifiers in the tail of each frequency distribution share one embedding. The preprocessing scripts list the input features for each dataset.

\begin{table}[!htb]
\caption{Vocabulary limits for high-cardinality identifiers.}
\label{tab:dataset-features}
\footnotesize
\setlength{\tabcolsep}{7.7pt}
\renewcommand{\arraystretch}{1.12}
\centering
\begin{tabular}{@{}llrr@{}}
\toprule
Dataset & Feature & \shortstack{Original\\cardinality} & \shortstack{Vocabulary\\size} \\
\midrule
Zvuk & Track ID & 1.51M & 20K \\
30Music & Track ID & 4.52M & 15K \\
Yambda & Item ID & 934.1K & 15K \\
\bottomrule
\end{tabular}

\end{table}

We transform heavy-tailed values such as transaction amounts using $\operatorname{sign}(x)\log(1+|x|)$. For other numerical features, we divide by a dataset-specific scale derived from the 99th percentile. We express time relative to each client's first event in AlphaBattle and to a fixed reference date for calendar timestamps. For regularly sampled series, we use the observation index.

\paragraph{Time frame sampling.} For local tasks, we sample time frames by choosing where the target window begins. Each window requires at least two preceding observations and enough subsequent data to cover the target horizon. We sample without replacement within each training and test sequence, up to the limits in Table~\ref{tab:dataset-sampling}. If fewer valid time frames exist, we use all of them.

\section{Methods and Baselines}
\label{app:objective-details}

For masked modelling and next-token prediction, let $x_{bt}^{(f)}$ denote field $f$ of event $t$ in sequence $b$ of a batch. We write $\ell_{bt}^{(c)}$ for the negative log-probability of the observed category in field $c$ and $e_{bt}^{(r)}=(\hat{x}_{bt}^{(r)}-x_{bt}^{(r)})^2$ for the squared prediction error in numerical field $r$. A term with no prediction targets contributes zero.

\subsection{Masked Modelling}

MLM uses a bidirectional Transformer to reconstruct masked events, contiguous spans or individual fields from the corrupted sequence~\citep{bert4rec2019,s3rec2020,pragma2026}. Let $M_c$ contain the positions $(b,t)$ selected for categorical field $c$, and let $M$ contain all selected numerical entries $(b,t,r)$. The MLM objective sums two terms.
\begin{equation}
\begin{aligned}
\mathcal{L}^{\mathrm{MLM}}_{\mathrm{CE}}
 &= \sum_{c:\,|M_c|>0}\frac{1}{|M_c|}
     \sum_{(b,t)\in M_c}\ell_{bt}^{(c)},\\
\mathcal{L}^{\mathrm{MLM}}_{\mathrm{MSE}}
 &= \frac{1}{|M|}\sum_{(b,t,r)\in M}e_{bt}^{(r)}.
\end{aligned}
\label{eq:mlm}
\end{equation}
We average categorical errors separately for each field and numerical errors jointly across masked entries. For downstream tasks, we apply the encoder to the unmasked history.

\subsection{Joint-Embedding Predictive Learning}

JEPA predicts representations at masked positions $T$ from visible events $x_C$~\citep{ijepa2023,jepa4rec2025}. For each $i\in T$, the predictor takes the online encoder's output and the target position, $p_i=P_\phi(E_\theta(x_C),i)$. The target encoder processes the full sequence and supplies a projected, normalised target $z_i$.
\begin{equation}
\mathcal{L}_{\mathrm{JEPA}} =
\frac{1}{|T|}\sum_{i\in T}
\operatorname{SmoothL1}\!\left(p_i,\mathrm{sg}(z_i)\right).
\label{eq:jepa}
\end{equation}
Here $\mathrm{sg}$ stops gradients through the target branch. After each training step, we update the target parameters by exponential moving average, $\bar{\theta}\leftarrow\mu\bar{\theta}+(1-\mu)\theta$. We select either the online or the target encoder for downstream evaluation.

\subsection{Contrastive Learning}

All three methods use a GRU encoder and a projection head. We compute the contrastive loss on the projected views and use the encoder outputs for downstream tasks.

\subsubsection{CoLES}

CoLES~\citep{coles2022} samples five slices per entity. Slices from the same entity form positive pairs. For each slice, we select five hard negatives from other entities. Let $d_{ij}$ be the Euclidean distance between projected views $i$ and $j$. We average the following loss over the selected pairs, with margin $\rho=1$.
\begin{equation}
\ell_{ij}^{\mathrm{CoLES}} =
\begin{cases}
d_{ij}^2 & \text{positive pair},\\
\max(0,\rho-d_{ij})^2 & \text{negative pair}.
\end{cases}
\label{eq:coles}
\end{equation}

\subsubsection{InfoNCE-Based Methods}

Following SimCLR~\citep{simclr2020}, we generate two views of each of $N$ sequences. Slice-InfoNCE samples two slices independently. Mask-InfoNCE applies two independent masks to the same sequence.

Let $s_{ik}$ be the cosine similarity between projected views $i$ and $k$. For anchor $i$, we adjust only the similarity to its paired view $j$. We clip $s_{ij}$ to $[0,1]$ and add a margin of $0.5$ radians to the angle.
\begin{equation}
\begin{aligned}
\tilde{s}_{ij} &= \cos\!\left(\arccos(\operatorname{clip}(s_{ij},0,1))+0.5\right),\\
\ell_{ij} &=
-\log\frac{\exp(\tilde{s}_{ij}/\tau)}
{\sum_{k\ne i}\exp(\tilde{s}_{ik}/\tau)}.
\end{aligned}
\label{eq:infonce}
\end{equation}
For negative pairs, $\tilde{s}_{ik}=s_{ik}$. We average over the $N$ pairs at temperature $\tau$. During backpropagation, we treat the adjustment $\tilde{s}_{ij}-s_{ij}$ as constant. We omit the additive constant $-\log(2N-2)$ from the equation since it does not affect gradients.

\subsection{Next-Token Prediction}

NTP-GRU and NTP-GPT use a GRU and a causal Transformer, respectively, to predict each event from the preceding history~\citep{sasrec2018}. Let $V_b$ contain the valid prediction positions in sequence $b$, excluding the first event and padding. For a batch of $B$ sequences, let $V=\{(b,t):t\in V_b\}$. We minimise a weighted sum of the two losses.
\begin{equation}
\begin{aligned}
\mathcal{L}^{\mathrm{NTP}}_{\mathrm{CE}}
 &= \sum_c\frac{1}{|V|}\sum_{(b,t)\in V}\ell_{bt}^{(c)},\\
\mathcal{L}^{\mathrm{NTP}}_{\mathrm{MSE}}
 &= \sum_r\frac{1}{B}\sum_{b=1}^{B}
    \frac{\sum_{t\in V_b}e_{bt}^{(r)}}{\max(1,|V_b|)}.
\end{aligned}
\label{eq:ntp}
\end{equation}
Each valid event has equal weight in the categorical loss. For numerical fields, we average first within each sequence and then across sequences. We discard the prediction head and pool the hidden states for downstream evaluation.

\subsection{Random Encoder Baselines}

R-RNN and R-Tr are frozen, randomly initialised GRU and GPT-style Transformer encoders, respectively. They use the same input representation and embedding extraction rules as the corresponding pretrained encoders, to isolate the contribution of SSL pretraining from that of the architecture and input encoding.

\begin{figure*}[p]
\centering
\includegraphics[width=.84\textwidth]{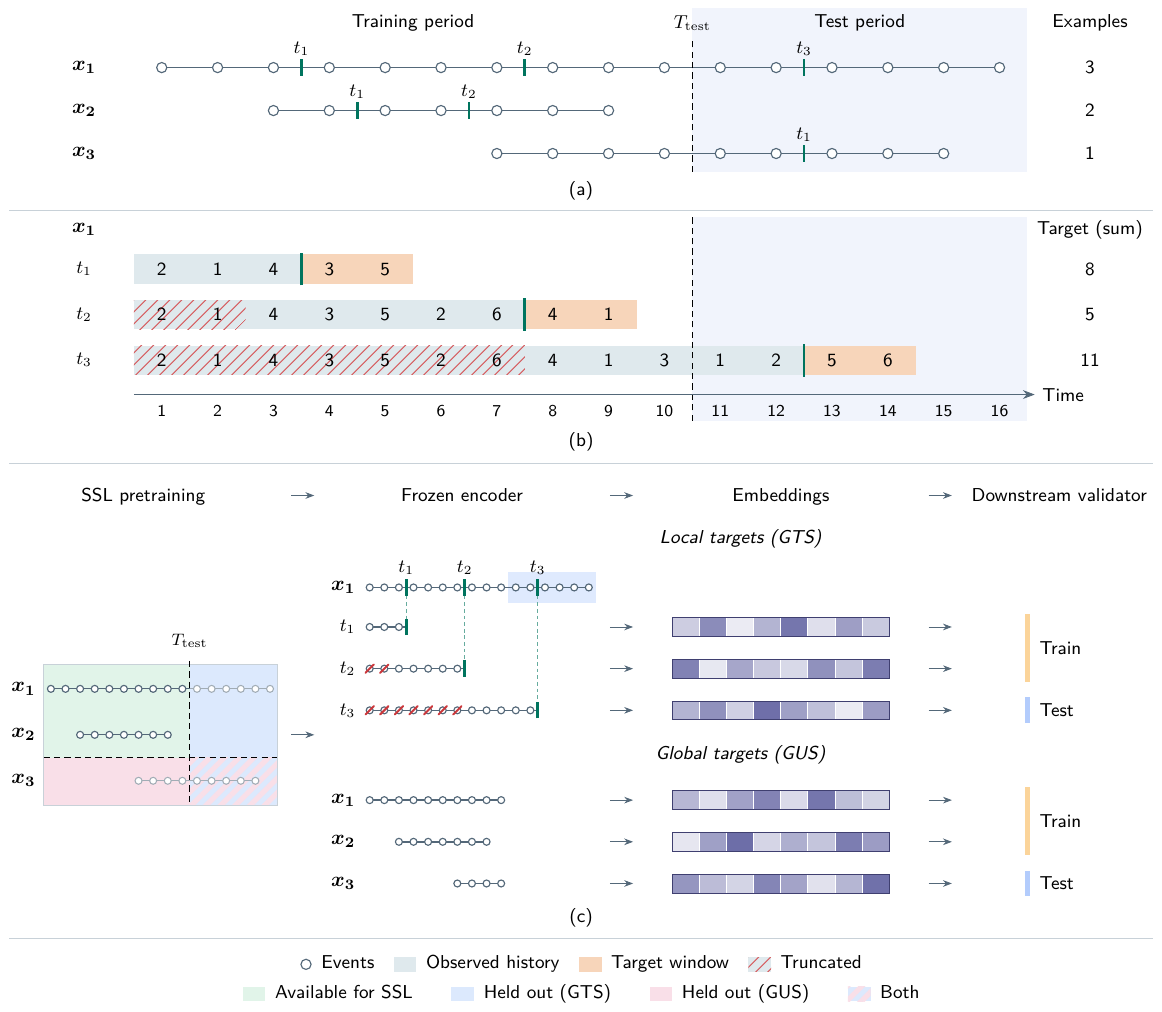}
\caption{(a) Each sampled time frame defines one local example. Green vertical lines ($t_i$) separate the observed history from the target window. (b) For $x_1$, the encoder uses up to five preceding events, and the target is the sum of the next two values. Red strokes mark earlier events excluded from the input. (c) SSL pretraining excludes the test period (GTS) and the held-out entity $x_3$ (GUS). Blue and pink stripes mark their overlap. The frozen encoder produces one embedding per time frame for local targets and one per entity for global targets. We randomly reserve part of the training set for validation.}
\label{fig:time-splits}
\end{figure*}

\begin{table*}[p]
\caption{Examples per task and limits on the number of time frames per entity. Local counts precede entity filtering. K and M denote thousands and millions. \notarget{} marks inapplicable settings.}
\label{tab:dataset-sampling}
\footnotesize
\setlength{\tabcolsep}{11.5pt}
\renewcommand{\arraystretch}{1.0}
\centering
\begin{tabular}{@{}lccrrrrrr@{}}
\toprule
\multirow{2}{*}{Dataset} & \multicolumn{2}{c}{Number of tasks} & \multicolumn{2}{c}{Global examples} & \multicolumn{2}{c}{Local examples} & \multicolumn{2}{c}{Max. time frames/entity} \\
\cmidrule(lr){2-3}\cmidrule(lr){4-5}\cmidrule(lr){6-7}\cmidrule(l){8-9}
& Global & Local & Train & Test & Train & Test & Train & Test \\
\midrule
\domgroup{9}{Transactions}
AGE & 2 & 2 & 27.0K & 3.00K & 270K & 30.0K & 9 & 1 \\
AlphaBattle & 2 & 2 & 861K & 95.7K & 8.48M & 500K & 9 & 1 \\
Retail & 1 & 3 & 318K & 35.3K & 3.07M & 212K & 9 & 1 \\
\addlinespace[.9pt]
\domgroup{9}{RecSys}
Taobao & 1 & 3 & 8.75K & 973 & 86.9K & 7.44K & 9 & 1 \\
Zvuk & 0 & 4 & \notarget & \notarget & 1.07M & 62.8K & 9 & 1 \\
30Music & 2 & 2 & 35.9K & 3.99K & 356K & 21.6K & 9 & 1 \\
Yambda & 2 & 2 & 8.28K & 920 & 82.1K & 8.28K & 9 & 1 \\
\addlinespace[.9pt]
\domgroup{9}{Time Series}
Electric~Devices & 1 & 1 & 8.03K & 893 & 241K & 26.8K & 27 & 3 \\
ETT & 0 & 1 & \notarget & \notarget & 18.9K & 2.06K & 90 & 10 \\
Favorita & 2 & 2 & 48 & 6 & 4.86K & 540 & 90 & 10 \\
Rossmann & 1 & 3 & 1.00K & 112 & 100K & 11.2K & 90 & 10 \\
\addlinespace[.9pt]
\domgroup{9}{Text}
Twitter & 3 & 0 & 1.44M & 160K & \notarget & \notarget & \notarget & \notarget \\
\bottomrule
\end{tabular}

\end{table*}

\begin{figure*}[!t]
\centering
\includegraphics[width=.96\textwidth]{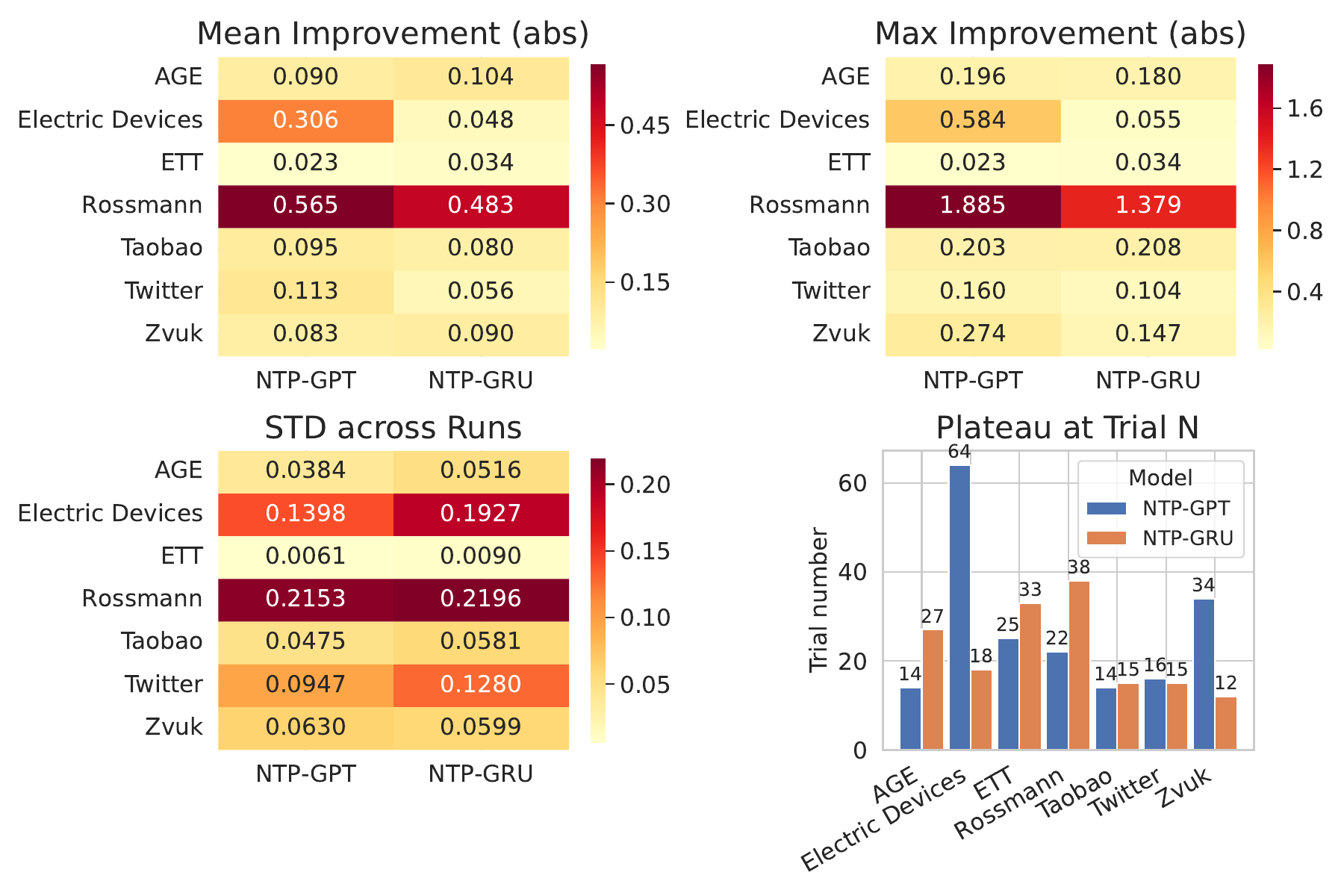}
\caption{Convergence of the fixed-budget NTP searches. Heatmaps show absolute improvement in downstream scores and variation across repeated studies. The lower-right panel gives the first trial within 2\% of the best score in that study.}
\label{fig:optuna-hpo-analysis}
\end{figure*}

\subsection{TSFresh Baseline}
\label{app:baseline:tsfresh}

This baseline isolates the predictive contribution of temporal activity patterns. We extract statistical features from event timestamps or positions without access to event attributes. TSFresh~\citep{tsfresh2018} extracts 777 time- and frequency-domain features from the intervals between events. We use $\Delta t_1=0$ and $\Delta t_i=t_i-t_{i-1}$ for $i>1$, with character positions in place of timestamps for text. We standardise the features using training-set statistics and evaluate the full vector with the same probes as the encoder embeddings.

For global targets, we use the complete history. For local targets, the released extractor computes one vector per entity from the observed history of its first listed time frame and reuses that vector across the entity's time frames.

\section{Evaluation Protocol}
\label{app:evaluation-protocol}
\subsection{Data Splitting Protocol}
\label{app:splits}
\paragraph{SSL pretraining.} For datasets with both local and global targets, we exclude all events from the test period and all histories of global test entities. In Figure~\ref{fig:time-splits}(c), only events from $x_1$ and $x_2$ before $T_{\mathrm{test}}$ are available for pretraining.

\paragraph{Global targets.} Each entity contributes one example per global task. We use the complete observed history because its label may be incorrect for a prefix. For instance, a prefix can omit mentions counted in the full tweet. Under the Global User Split, training and test entities are disjoint. We stratify by class where needed. For AlphaBattle, both sets come from the source training partition.

\paragraph{Local targets.} Each sampled time frame yields one example. Under the Global Time Split, we truncate training sequences at $T_{\mathrm{test}}$ before sampling time frames so that training target windows lie entirely within the training period. Test target windows begin at or after this boundary. For AlphaBattle, we sample time frames separately within the original chronological partitions. We fix the random seeds for entity splits and time frame sampling.

\paragraph{Example counts.} Table~\ref{tab:dataset-sampling} reports counts before the validation split. On Favorita, each local task yields 4,860 training examples across 54 stores. Excluding the six global test stores leaves 4,320 examples for training and validation. All 54 stores contribute to the 540 local test examples.

\subsection{Downstream Validators}
\label{app:validators}

We train a separate probe for each task and keep its hyperparameters fixed across datasets and encoders. We use seeds 0, 1 and 2 for the final comparison and fusion experiments, and seed 42 for all three probes in the validator sensitivity analysis.

{\interlinepenalty=10000
\paragraph{Linear probe.} We minimise cross-entropy for classification and anomaly detection and mean squared error for regression and forecasting. We train with Adam for up to 200 epochs with a learning rate of $3\times10^{-4}$, weight decay of $2\times10^{-6}$ and batch size 512. We hold out 10\% of training examples for validation, stratifying by class when possible. We stop after 20 epochs without improvement in the validation metric.\par}

\paragraph{MLP.} The MLP has two hidden layers of 256 and 128 units, ReLU activations and no dropout. We follow the linear probe training protocol with a limit of 1,000 epochs.

\paragraph{LightGBM.} We fit 1,000 trees with a learning rate of 0.02, maximum depth 12, at most 50 leaves and at least 50 observations per leaf. We set row and feature subsampling fractions to 0.75 and both $L_1$ and $L_2$ penalties to 1. We balance classes only for anomaly detection.

\begin{table*}[!t]
\caption{Hyperparameters and search budgets by method. The embedding width range applies to both categorical and numerical features. Parentheses give the number of initial random trials.}
\label{tab:hpo-search-spaces}
\small
\setlength{\tabcolsep}{3pt}
\renewcommand{\arraystretch}{1.04}
\centering
\begin{tabular*}{\textwidth}{@{\extracolsep{\fill}}llll@{}}
\toprule
Method & Parameter & Values & Budget \\
\midrule
\multirow{5}{*}{CoLES} & Embedding width & 1 to 128 & \multirow{5}{*}{100 trials (7)} \\
 & Numerical normalisation & Optional & \\
 & Slices & 5 & \\
 & Hard negatives & 5 & \\
 & Margin $\rho$ & 1 & \\
\midrule
\multirow{5}{*}{\shortstack[l]{Slice-InfoNCE\\Mask-InfoNCE}} & Embedding width & 1 to 128 & \multirow{5}{*}{100 trials (7) each} \\
 & Temperature $\tau$ & $[10^{-2},10^2]$ (log-uniform) & \\
 & Time feature & Event time or $\Delta t$ & \\
 & Numerical normalisation & Optional & \\
 & Angular margin & 0.5 radians (fixed) & \\
\midrule
\multirow{11}{*}{MLM} & Embedding width & 16 to 128 in steps of 16 & \multirow{11}{*}{$\leq 3$ days (10)} \\
 & Attention heads & 1, 2, 4 or 8 & \\
 & Block passes & 1 or 2 & \\
 & Dropout & $[0,0.3]$ & \\
 & Output width & 64, 256 or 1,024 & \\
 & Masking probability & $[0.1,0.8]$ & \\
 & Span length & 5 to 100 & \\
 & Span share & $[0.1,0.9]$ & \\
 & Random replacement & $[0,0.2]$ & \\
 & Unchanged event & $[0,0.15]$ & \\
 & Partial masking & $[0,0.5]$ (categorical or numerical fields) & \\
\midrule
\multirow{10}{*}{JEPA} & Embedding width & 32 to 128 in steps of 16 & \multirow{10}{*}{$\leq 3$ days (10)} \\
 & Attention heads & 1, 2, 4 or 8 & \\
 & Block passes & 1 or 2 & \\
 & Dropout & $[0,0.2]$ & \\
 & Output width & 64, 256 or 1,024 & \\
 & EMA decay & 0.99, 0.999 or 0.9999 & \\
 & Predictor multiplier & 0.5, 1 or 2 & \\
 & Masking probability & $[0.1,0.8]$ & \\
 & Target projection input & Predictor output or online target & \\
 & Downstream encoder & Online or target branch & \\
\midrule
\multirow{4}{*}{NTP-GRU} & Embedding width & 8 to 128 in steps of 8 & \multirow{4}{*}{70 trials (7)} \\
 & Backbone & GRU & \\
 & Numerical normalisation & Optional & \\
 & Output width & 64, 256 or 1,024 & \\
\midrule
\multirow{5}{*}{NTP-GPT} & Embedding width & 8 to 128 in steps of 8 & \multirow{5}{*}{70 trials (7)} \\
 & Backbone & Causal Transformer & \\
 & Attention heads & 1, 2, 4 or 8 & \\
 & Numerical normalisation & Optional & \\
 & Output width & 64, 256 or 1,024 & \\
\bottomrule
\end{tabular*}

\end{table*}

\section{Method Hyperparameters}
\label{app:hyperparams}

\paragraph{Training and stopping.} CoLES, Slice-InfoNCE, Mask-InfoNCE, NTP-GRU, and NTP-GPT use early stopping on SSL validation loss, with patience ranging from three to ten epochs by dataset. MLM and JEPA train for 100 epochs. After each trial, we freeze the encoder and return one validation score per downstream task to Optuna. Downstream labels guide selection among completed trials.

\paragraph{Compute budget.} For MLM and JEPA, the search ends when the study reaches its plateau criterion or the three-day limit. Depending on the dataset, this allows approximately 150 to 300 trials. For NTP, we assess the fixed budget of 70 trials retrospectively (Figure~\ref{fig:optuna-hpo-analysis}).

We sample the learning rate from $[10^{-5},10^{-2}]$ and weight decay from $[10^{-10},10^{-2}]$, both on a logarithmic scale. All methods use either mean pooling or the last hidden state. We sample backbone width logarithmically from 64 to 1,024 and depth from one to five layers. For JEPA, the ranges are 128 to 1,024 and one to four layers. Table~\ref{tab:hpo-search-spaces} lists the remaining search parameters and budgets.

\setlength{\parskip}{\originalparskip}
\newcommand{\scoreSD}[1]{{\scriptsize\color{black!80}$\pm #1$}}
\twocolumn[{
\begin{minipage}{\textwidth}
\setlength{\intextsep}{6pt}
\section{Full Benchmark Results}
\label{app:results}

\subsection{Per-Task Results}
\label{app:results:deltas}

Tables~\ref{tab:delta-regression} to~\ref{tab:delta-anomaly} report mean test scores with the SD across probe seeds below each mean where available. Within each dataset, we rank the seven pretrained methods and TSFresh. The random encoders are unranked in these tables. Figure~\ref{fig:absolute-points-all} omits negative scores. On ETT, only Mask-InfoNCE and Slice-InfoNCE achieve positive $R^2$.

Table~\ref{tab:rank-table} ranks all ten methods by dataset. The overall mean weights all 42 dataset-task settings equally.

\begin{table}[H]
\caption{Mean method ranks by dataset and overall. Bold and underlining mark the two best ranks in each row.}
\label{tab:rank-table}
\small\setlength{\tabcolsep}{3.5pt}
\centering
\resizebox{\textwidth}{!}{\begin{tabular}{lcccccccccc}
\toprule
Dataset & CoLES & Mask-InfoNCE & Slice-InfoNCE & NTP-GRU & NTP-GPT & JEPA & MLM & TSFresh & R-Tr & R-RNN \\
\midrule
\domgroup{11}{Transactions}
AGE & \textbf{2.75} & 4.00 & 3.25 & \underline{3.12} & 3.88 & 5.50 & 6.50 & 9.50 & 8.75 & 7.75 \\
AlphaBattle & \textbf{2.25} & 4.00 & 5.75 & \underline{3.50} & 4.12 & 4.75 & 7.25 & 6.38 & 8.38 & 8.62 \\
Retail & \underline{2.00} & \textbf{1.75} & 2.75 & 4.12 & 7.38 & 5.38 & 7.00 & 8.12 & 7.75 & 8.75 \\
\addlinespace[.9pt]
\domgroup{11}{RecSys}
Taobao & \textbf{2.00} & 3.88 & \underline{2.38} & 5.25 & 7.50 & 4.00 & 5.62 & 8.75 & 6.50 & 9.12 \\
Zvuk & \textbf{1.75} & 5.88 & \underline{1.88} & 6.12 & 4.38 & 8.38 & 5.88 & 6.00 & 5.12 & 9.62 \\
30Music & \underline{3.00} & \textbf{1.75} & 6.75 & 6.00 & 6.12 & 3.62 & 6.75 & 4.50 & 7.75 & 8.75 \\
Yambda & 4.50 & \underline{2.88} & \textbf{2.62} & 4.62 & 4.50 & 6.00 & 6.88 & 5.38 & 7.75 & 9.88 \\
\addlinespace[.9pt]
\domgroup{11}{Time Series}
Rossmann & \underline{2.50} & \textbf{2.00} & 4.50 & 5.88 & 4.88 & 3.88 & 4.88 & 9.00 & 8.88 & 8.62 \\
ETT & 6.50 & \textbf{1.50} & \textbf{1.50} & 6.50 & \underline{3.50} & \underline{3.50} & 6.50 & 9.00 & 10.00 & 6.50 \\
Electric Devices & 3.25 & \textbf{2.00} & 3.75 & \underline{2.75} & 4.00 & 8.25 & 6.50 & 7.25 & 9.00 & 8.25 \\
Favorita & 4.88 & 8.12 & 6.62 & \underline{3.38} & 3.50 & \textbf{3.25} & 6.38 & 6.38 & 6.00 & 6.50 \\
\addlinespace[.9pt]
\domgroup{11}{Text}
Twitter & 3.67 & 4.67 & \textbf{2.17} & \underline{2.33} & 2.50 & 7.00 & 6.00 & 9.00 & 9.33 & 8.33 \\
\midrule
Per setting & \textbf{3.01} & \underline{3.73} & 3.85 & 4.45 & 4.86 & 5.24 & 6.33 & 7.30 & 7.70 & 8.54 \\
\bottomrule
\end{tabular}
}
\end{table}

\begin{figure}[H]
\centering
\includegraphics[width=.73\textwidth]{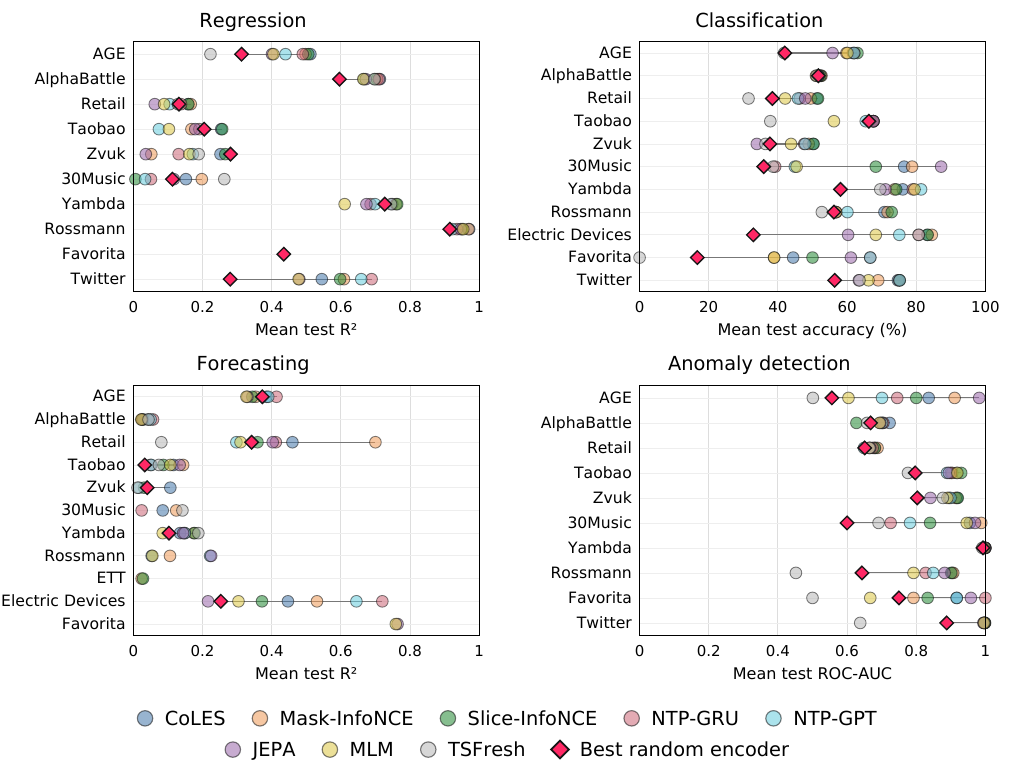}
\caption{The line connects the stronger random encoder (diamond) to the best pretrained encoder. Negative $R^2$ values are omitted.}
\label{fig:absolute-points-all}
\end{figure}

\end{minipage}
}]

\begin{table*}[tbp]
\caption{Regression $R^2$. Bold and underlining mark the first and second rank groups.}
\label{tab:delta-regression}
\centering
\small\renewcommand{\arraystretch}{0.94}
\setlength{\tabcolsep}{1.2pt}
\begin{tabular*}{\textwidth}{@{\extracolsep{\fill}}l*{10}{c}@{}}
\toprule
& \multicolumn{7}{c}{Pretrained encoders} & \multicolumn{3}{c}{Baselines} \\
\cmidrule(lr){2-8}\cmidrule(l){9-11}
Dataset & CoLES & \shortstack{Mask-\\InfoNCE} & \shortstack{Slice-\\InfoNCE} & NTP-GRU & NTP-GPT & JEPA & MLM & TSFresh & R-Tr & R-RNN \\
\midrule
\domgroup{11}{Transactions}
AGE & \textbf{0.512} & 0.498 & \underline{0.506} & 0.490 & 0.440 & 0.401 & 0.405 & 0.223 & 0.313 & 0.306 \\[-1.9pt]
 & \scoreSD{0.001} & \scoreSD{0.001} & \scoreSD{0.001} & \scoreSD{0.001} & \scoreSD{0.001} & \scoreSD{0.004} & \scoreSD{0.002} &  & \scoreSD{0.002} & \scoreSD{0.001} \\[1.6pt]
AlphaBattle & \textbf{0.713} & 0.705 & 0.699 & \underline{0.710} & 0.667 & 0.672 & 0.665 & 0.697 & 0.596 & 0.393 \\[-1.9pt]
 & \scoreSD{0.002} & \scoreSD{0.001} & \scoreSD{0.000} & \scoreSD{0.000} & \scoreSD{0.001} & \scoreSD{0.002} & \scoreSD{0.002} &  & \scoreSD{0.005} & \scoreSD{0.001} \\[1.6pt]
Retail & \textbf{0.159} & \textbf{0.166} & \textbf{0.159} & \underline{0.138} & 0.105 & 0.062 & 0.089 & 0.129 & 0.132 & 0.041 \\[-1.9pt]
 & \scoreSD{0.004} & \scoreSD{0.006} & \scoreSD{0.001} & \scoreSD{0.002} & \scoreSD{0.004} & \scoreSD{0.009} & \scoreSD{0.005} &  & \scoreSD{0.001} & \scoreSD{0.000} \\[1.6pt]
\domgroup{11}{RecSys}
Taobao & \textbf{0.254} & 0.168 & \textbf{0.257} & \underline{0.191} & 0.074 & \underline{0.179} & 0.103 & $-0.201$ & 0.205 & $-0.021$ \\[-1.9pt]
 & \scoreSD{0.008} & \scoreSD{0.001} & \scoreSD{0.002} & \scoreSD{0.002} & \scoreSD{0.003} & \scoreSD{0.012} & \scoreSD{0.023} &  & \scoreSD{0.005} & \scoreSD{0.005} \\[1.6pt]
Zvuk & \textbf{0.252} & 0.052 & \textbf{0.266} & 0.131 & 0.172 & 0.036 & 0.162 & \underline{0.189} & 0.281 & $-0.016$ \\[-1.9pt]
 & \scoreSD{0.010} & \scoreSD{0.006} & \scoreSD{0.005} & \scoreSD{0.001} & \scoreSD{0.003} & \scoreSD{0.002} & \scoreSD{0.007} &  & \scoreSD{0.001} & \scoreSD{0.000} \\[1.6pt]
30Music & 0.152 & \underline{0.198} & 0.006 & 0.051 & 0.034 & 0.117 & $-0.020$ & \textbf{0.263} & 0.113 & 0.002 \\[-1.9pt]
 & \scoreSD{0.001} & \scoreSD{0.001} & \scoreSD{0.002} & \scoreSD{0.002} & \scoreSD{0.003} & \scoreSD{0.011} & \scoreSD{0.022} &  & \scoreSD{0.003} & \scoreSD{0.001} \\[1.6pt]
Yambda & 0.749 & \underline{0.760} & \textbf{0.763} & 0.686 & 0.699 & 0.674 & 0.611 & 0.745 & 0.727 & 0.580 \\[-1.9pt]
 & \scoreSD{0.001} & \scoreSD{0.002} & \scoreSD{0.001} & \scoreSD{0.005} & \scoreSD{0.005} & \scoreSD{0.001} & \scoreSD{0.003} &  & \scoreSD{0.002} & \scoreSD{0.001} \\[1.6pt]
\domgroup{11}{Time Series}
Rossmann & \textbf{0.971} & \textbf{0.969} & 0.951 & 0.936 & 0.922 & 0.947 & \underline{0.954} & $-0.031$ & $-0.084$ & 0.915 \\[-1.9pt]
 & \scoreSD{0.001} & \scoreSD{0.002} & \scoreSD{0.000} & \scoreSD{0.001} & \scoreSD{0.002} & \scoreSD{0.000} & \scoreSD{0.000} &  & \scoreSD{0.049} & \scoreSD{0.001} \\[1.6pt]
Favorita & $-0.742$ & $-3.061$ & $-1.421$ & \underline{$-0.154$} & $-0.781$ & $-1.447$ & $-2.393$ & $\bm{-0.016}$ & 0.435 & 0.163 \\[-1.9pt]
 & \scoreSD{0.129} & \scoreSD{0.290} & \scoreSD{0.000} & \scoreSD{0.017} & \scoreSD{0.054} & \scoreSD{0.503} & \scoreSD{0.805} &  & \scoreSD{0.054} & \scoreSD{0.043} \\[1.6pt]
\domgroup{11}{Text}
Twitter & 0.545 & 0.609 & 0.598 & \textbf{0.689} & \underline{0.659} & 0.480 & 0.478 & $-0.017$ & 0.067 & 0.280 \\[-1.9pt]
 & \scoreSD{0.000} & \scoreSD{0.000} & \scoreSD{0.000} & \scoreSD{0.000} & \scoreSD{0.000} & \scoreSD{0.000} & \scoreSD{0.000} &  & \scoreSD{0.000} & \scoreSD{0.002} \\[1.6pt]
\midrule
Mean rank & 2.3 & 3.6 & 3.2 & 4.0 & 5.3 & 6.0 & 6.5 & 5.1 & -- & -- \\
\bottomrule
\end{tabular*}

\end{table*}

\begin{table*}[tbp]
\caption{Classification accuracy. Bold and underlining mark the first and second rank groups.}
\label{tab:delta-classification}
\centering
\small\renewcommand{\arraystretch}{0.94}
\setlength{\tabcolsep}{1.2pt}
\begin{tabular*}{\textwidth}{@{\extracolsep{\fill}}l*{10}{c}@{}}
\toprule
& \multicolumn{7}{c}{Pretrained encoders} & \multicolumn{3}{c}{Baselines} \\
\cmidrule(lr){2-8}\cmidrule(l){9-11}
Dataset & CoLES & \shortstack{Mask-\\InfoNCE} & \shortstack{Slice-\\InfoNCE} & NTP-GRU & NTP-GPT & JEPA & MLM & TSFresh & R-Tr & R-RNN \\
\midrule
\domgroup{11}{Transactions}
AGE & 0.617 & 0.598 & \textbf{0.630} & \underline{0.621} & \underline{0.620} & 0.558 & 0.601 & 0.418 & 0.420 & 0.399 \\[-1.9pt]
 & \scoreSD{0.002} & \scoreSD{0.001} & \scoreSD{0.004} & \scoreSD{0.001} & \scoreSD{0.003} & \scoreSD{0.002} & \scoreSD{0.002} &  & \scoreSD{0.010} & \scoreSD{0.003} \\[1.6pt]
AlphaBattle & \textbf{0.524} & \textbf{0.526} & \textbf{0.523} & \textbf{0.517} & \textbf{0.518} & \textbf{0.517} & \underline{0.510} & \underline{0.512} & 0.513 & 0.517 \\[-1.9pt]
 & \scoreSD{0.010} & \scoreSD{0.006} & \scoreSD{0.009} & \scoreSD{0.004} & \scoreSD{0.003} & \scoreSD{0.004} & \scoreSD{0.005} &  & \scoreSD{0.005} & \scoreSD{0.002} \\[1.6pt]
Retail & \textbf{0.513} & \underline{0.495} & \textbf{0.516} & 0.463 & 0.458 & 0.479 & 0.421 & 0.315 & 0.384 & 0.372 \\[-1.9pt]
 & \scoreSD{0.004} & \scoreSD{0.006} & \scoreSD{0.004} & \scoreSD{0.001} & \scoreSD{0.001} & \scoreSD{0.005} & \scoreSD{0.005} &  & \scoreSD{0.007} & \scoreSD{0.006} \\[1.6pt]
\domgroup{11}{RecSys}
Taobao & \textbf{0.676} & 0.676 & \underline{0.676} & 0.676 & 0.654 & 0.676 & 0.562 & 0.378 & 0.663 & 0.663 \\[-1.9pt]
 & \scoreSD{0.000} & \scoreSD{0.000} & \scoreSD{0.000} & \scoreSD{0.000} & \scoreSD{0.017} & \scoreSD{0.000} & \scoreSD{0.034} &  & \scoreSD{0.000} & \scoreSD{0.000} \\[1.6pt]
Zvuk & \textbf{0.502} & \underline{0.489} & \textbf{0.503} & 0.476 & 0.479 & 0.339 & 0.438 & 0.364 & 0.377 & 0.278 \\[-1.9pt]
 & \scoreSD{0.001} & \scoreSD{0.003} & \scoreSD{0.001} & \scoreSD{0.000} & \scoreSD{0.002} & \scoreSD{0.000} & \scoreSD{0.002} &  & \scoreSD{0.002} & \scoreSD{0.000} \\[1.6pt]
30Music & 0.765 & \underline{0.788} & 0.683 & 0.392 & 0.449 & \textbf{0.872} & 0.454 & 0.386 & 0.359 & 0.290 \\[-1.9pt]
 & \scoreSD{0.005} & \scoreSD{0.002} & \scoreSD{0.006} & \scoreSD{0.004} & \scoreSD{0.001} & \scoreSD{0.004} & \scoreSD{0.003} &  & \scoreSD{0.005} & \scoreSD{0.006} \\[1.6pt]
Yambda & 0.761 & 0.737 & 0.742 & \underline{0.790} & \textbf{0.814} & 0.711 & \underline{0.795} & 0.696 & 0.581 & 0.572 \\[-1.9pt]
 & \scoreSD{0.004} & \scoreSD{0.005} & \scoreSD{0.006} & \scoreSD{0.015} & \scoreSD{0.006} & \scoreSD{0.007} & \scoreSD{0.004} &  & \scoreSD{0.014} & \scoreSD{0.015} \\[1.6pt]
\domgroup{11}{Time Series}
Rossmann & \textbf{0.708} & \textbf{0.717} & \textbf{0.729} & \underline{0.568} & \underline{0.601} & \underline{0.568} & \underline{0.568} & 0.527 & 0.562 & 0.560 \\[-1.9pt]
 & \scoreSD{0.005} & \scoreSD{0.031} & \scoreSD{0.022} & \scoreSD{0.010} & \scoreSD{0.027} & \scoreSD{0.010} & \scoreSD{0.010} &  & \scoreSD{0.009} & \scoreSD{0.005} \\[1.6pt]
Electric Devices & \underline{0.832} & \textbf{0.845} & \underline{0.833} & 0.807 & 0.751 & 0.603 & 0.683 & 0.807 & 0.323 & 0.329 \\[-1.9pt]
 & \scoreSD{0.005} & \scoreSD{0.005} & \scoreSD{0.002} & \scoreSD{0.011} & \scoreSD{0.006} & \scoreSD{0.014} & \scoreSD{0.001} &  & \scoreSD{0.016} & \scoreSD{0.029} \\[1.6pt]
Favorita & \underline{0.444} & 0.389 & \underline{0.500} & \textbf{0.667} & \textbf{0.667} & \textbf{0.611} & 0.389 & 0.000 & 0.167 & 0.167 \\[-1.9pt]
 & \scoreSD{0.255} & \scoreSD{0.096} & \scoreSD{0.000} & \scoreSD{0.167} & \scoreSD{0.289} & \scoreSD{0.096} & \scoreSD{0.096} &  & \scoreSD{0.289} & \scoreSD{0.167} \\[1.6pt]
\domgroup{11}{Text}
Twitter & 0.747 & 0.690 & \textbf{0.752} & \underline{0.751} & \textbf{0.752} & 0.634 & 0.662 & 0.636 & 0.551 & 0.564 \\[-1.9pt]
 & \scoreSD{0.000} & \scoreSD{0.001} & \scoreSD{0.000} & \scoreSD{0.000} & \scoreSD{0.001} & \scoreSD{0.000} & \scoreSD{0.001} &  & \scoreSD{0.010} & \scoreSD{0.004} \\[1.6pt]
\midrule
Mean rank & 2.9 & 3.8 & 2.7 & 4.0 & 4.0 & 5.3 & 5.9 & 7.5 & -- & -- \\
\bottomrule
\end{tabular*}

\end{table*}

\begin{table*}[tbp]
\caption{Forecasting $R^2$. Bold and underlining mark the first and second rank groups.}
\label{tab:delta-forecasting}
\centering
\small\renewcommand{\arraystretch}{0.94}
\setlength{\tabcolsep}{1.2pt}
\begin{tabular*}{\textwidth}{@{\extracolsep{\fill}}l*{10}{c}@{}}
\toprule
& \multicolumn{7}{c}{Pretrained encoders} & \multicolumn{3}{c}{Baselines} \\
\cmidrule(lr){2-8}\cmidrule(l){9-11}
Dataset & CoLES & \shortstack{Mask-\\InfoNCE} & \shortstack{Slice-\\InfoNCE} & NTP-GRU & NTP-GPT & JEPA & MLM & TSFresh & R-Tr & R-RNN \\
\midrule
\domgroup{11}{Transactions}
AGE & 0.385 & 0.354 & 0.344 & \textbf{0.414} & \underline{0.390} & 0.330 & 0.327 & $-0.249$ & 0.292 & 0.373 \\[-1.9pt]
 & \scoreSD{0.001} & \scoreSD{0.002} & \scoreSD{0.001} & \scoreSD{0.001} & \scoreSD{0.004} & \scoreSD{0.007} & \scoreSD{0.001} &  & \scoreSD{0.001} & \scoreSD{0.001} \\[1.6pt]
AlphaBattle & 0.042 & 0.025 & 0.028 & \textbf{0.057} & \underline{0.050} & 0.025 & 0.023 & 0.044 & $-0.004$ & $-0.006$ \\[-1.9pt]
 & \scoreSD{0.000} & \scoreSD{0.004} & \scoreSD{0.000} & \scoreSD{0.001} & \scoreSD{0.000} & \scoreSD{0.006} & \scoreSD{0.003} &  & \scoreSD{0.003} & \scoreSD{0.003} \\[1.6pt]
Retail & \underline{0.460} & \textbf{0.700} & 0.359 & 0.412 & 0.298 & 0.403 & 0.310 & 0.081 & 0.260 & 0.342 \\[-1.9pt]
 & \scoreSD{0.000} & \scoreSD{0.001} & \scoreSD{0.002} & \scoreSD{0.002} & \scoreSD{0.002} & \scoreSD{0.108} & \scoreSD{0.029} &  & \scoreSD{0.008} & \scoreSD{0.003} \\[1.6pt]
\domgroup{11}{RecSys}
Taobao & \underline{0.116} & \textbf{0.144} & 0.087 & 0.049 & 0.052 & \textbf{0.134} & 0.107 & 0.074 & 0.033 & $-0.004$ \\[-1.9pt]
 & \scoreSD{0.000} & \scoreSD{0.004} & \scoreSD{0.002} & \scoreSD{0.000} & \scoreSD{0.008} & \scoreSD{0.007} & \scoreSD{0.006} &  & \scoreSD{0.003} & \scoreSD{0.002} \\[1.6pt]
Zvuk & \textbf{0.107} & $-0.122$ & \underline{0.031} & $-0.097$ & \underline{0.016} & $-0.098$ & $-0.001$ & 0.012 & 0.040 & $-0.135$ \\[-1.9pt]
 & \scoreSD{0.002} & \scoreSD{0.003} & \scoreSD{0.017} & \scoreSD{0.001} & \scoreSD{0.001} & \scoreSD{0.127} & \scoreSD{0.003} &  & \scoreSD{0.002} & \scoreSD{0.011} \\[1.6pt]
30Music & 0.085 & \underline{0.124} & $-0.054$ & 0.024 & $-0.003$ & $-0.019$ & $-0.033$ & \textbf{0.142} & $-0.032$ & $-0.005$ \\[-1.9pt]
 & \scoreSD{0.002} & \scoreSD{0.004} & \scoreSD{0.002} & \scoreSD{0.004} & \scoreSD{0.004} & \scoreSD{0.002} & \scoreSD{0.007} &  & \scoreSD{0.006} & \scoreSD{0.000} \\[1.6pt]
Yambda & 0.135 & \underline{0.175} & \underline{0.177} & 0.148 & 0.149 & 0.144 & 0.085 & \textbf{0.188} & 0.103 & 0.081 \\[-1.9pt]
 & \scoreSD{0.004} & \scoreSD{0.007} & \scoreSD{0.002} & \scoreSD{0.004} & \scoreSD{0.002} & \scoreSD{0.005} & \scoreSD{0.002} &  & \scoreSD{0.003} & \scoreSD{0.001} \\[1.6pt]
\domgroup{11}{Time Series}
Rossmann & 0.053 & 0.106 & $-0.606$ & $-0.018$ & \underline{0.222} & \textbf{0.225} & 0.055 & $-0.057$ & $-0.500$ & $-1.114$ \\[-1.9pt]
 & \scoreSD{0.000} & \scoreSD{0.000} & \scoreSD{0.000} & \scoreSD{0.000} & \scoreSD{0.000} & \scoreSD{0.000} & \scoreSD{0.000} &  & \scoreSD{0.000} & \scoreSD{0.000} \\[1.6pt]
ETT & $-0.012$ & \textbf{0.024} & \textbf{0.028} & $-0.010$ & \underline{$-0.007$} & \underline{$-0.009$} & $-0.010$ & $-0.045$ & $-0.399$ & $-0.011$ \\[-1.9pt]
 & \scoreSD{0.007} & \scoreSD{0.006} & \scoreSD{0.000} & \scoreSD{0.001} & \scoreSD{0.002} & \scoreSD{0.002} & \scoreSD{0.002} &  & \scoreSD{0.212} & \scoreSD{0.005} \\[1.6pt]
Electric Devices & 0.447 & 0.531 & 0.372 & \textbf{0.720} & \underline{0.645} & 0.216 & 0.304 & $-0.008$ & 0.170 & 0.253 \\[-1.9pt]
 & \scoreSD{0.009} & \scoreSD{0.002} & \scoreSD{0.004} & \scoreSD{0.001} & \scoreSD{0.001} & \scoreSD{0.006} & \scoreSD{0.008} &  & \scoreSD{0.047} & \scoreSD{0.001} \\[1.6pt]
Favorita & $-1.745$ & $-1.798$ & $-1.770$ & $-1.333$ & $-0.884$ & \textbf{0.764} & \underline{0.759} & $-0.039$ & $-1.713$ & $-1.821$ \\[-1.9pt]
 & \scoreSD{0.000} & \scoreSD{0.000} & \scoreSD{0.000} & \scoreSD{0.000} & \scoreSD{0.001} & \scoreSD{0.000} & \scoreSD{0.001} &  & \scoreSD{0.001} & \scoreSD{0.000} \\[1.6pt]
\midrule
Mean rank & 4.0 & 3.7 & 5.0 & 4.2 & 3.8 & 4.3 & 5.7 & 5.2 & -- & -- \\
\bottomrule
\end{tabular*}

\end{table*}

\begin{table*}[tbp]
\caption{Anomaly detection ROC-AUC. Bold and underlining mark the first and second rank groups.}
\label{tab:delta-anomaly}
\centering
\small\renewcommand{\arraystretch}{0.94}
\setlength{\tabcolsep}{1.2pt}
\begin{tabular*}{\textwidth}{@{\extracolsep{\fill}}l*{10}{c}@{}}
\toprule
& \multicolumn{7}{c}{Pretrained encoders} & \multicolumn{3}{c}{Baselines} \\
\cmidrule(lr){2-8}\cmidrule(l){9-11}
Dataset & CoLES & \shortstack{Mask-\\InfoNCE} & \shortstack{Slice-\\InfoNCE} & NTP-GRU & NTP-GPT & JEPA & MLM & TSFresh & R-Tr & R-RNN \\
\midrule
\domgroup{11}{Transactions}
AGE & 0.836 & \underline{0.911} & 0.800 & 0.745 & 0.701 & \textbf{0.982} & 0.604 & 0.501 & 0.513 & 0.556 \\[-1.9pt]
 & \scoreSD{0.002} & \scoreSD{0.003} & \scoreSD{0.004} & \scoreSD{0.002} & \scoreSD{0.003} & \scoreSD{0.000} & \scoreSD{0.010} &  & \scoreSD{0.024} & \scoreSD{0.005} \\[1.6pt]
AlphaBattle & \textbf{0.723} & \underline{0.702} & 0.627 & \underline{0.705} & \underline{0.701} & \underline{0.696} & \underline{0.694} & 0.658 & 0.668 & 0.645 \\[-1.9pt]
 & \scoreSD{0.003} & \scoreSD{0.009} & \scoreSD{0.005} & \scoreSD{0.005} & \scoreSD{0.019} & \scoreSD{0.014} & \scoreSD{0.008} &  & \scoreSD{0.013} & \scoreSD{0.025} \\[1.6pt]
Retail & \underline{0.681} & \textbf{0.688} & \underline{0.680} & 0.674 & 0.649 & 0.667 & 0.664 & 0.665 & 0.651 & 0.619 \\[-1.9pt]
 & \scoreSD{0.003} & \scoreSD{0.002} & \scoreSD{0.006} & \scoreSD{0.002} & \scoreSD{0.001} & \scoreSD{0.002} & \scoreSD{0.002} &  & \scoreSD{0.002} & \scoreSD{0.001} \\[1.6pt]
\domgroup{11}{RecSys}
Taobao & \underline{0.917} & 0.904 & \textbf{0.930} & 0.900 & 0.889 & 0.894 & \underline{0.919} & 0.776 & 0.797 & 0.700 \\[-1.9pt]
 & \scoreSD{0.001} & \scoreSD{0.000} & \scoreSD{0.001} & \scoreSD{0.001} & \scoreSD{0.001} & \scoreSD{0.002} & \scoreSD{0.002} &  & \scoreSD{0.002} & \scoreSD{0.003} \\[1.6pt]
Zvuk & \underline{0.918} & 0.914 & \textbf{0.920} & 0.895 & 0.899 & 0.841 & 0.890 & 0.877 & 0.794 & 0.803 \\[-1.9pt]
 & \scoreSD{0.000} & \scoreSD{0.000} & \scoreSD{0.000} & \scoreSD{0.000} & \scoreSD{0.001} & \scoreSD{0.003} & \scoreSD{0.003} &  & \scoreSD{0.000} & \scoreSD{0.002} \\[1.6pt]
30Music & 0.955 & \textbf{0.988} & 0.840 & 0.726 & 0.782 & \underline{0.970} & 0.946 & 0.691 & 0.600 & 0.479 \\[-1.9pt]
 & \scoreSD{0.001} & \scoreSD{0.000} & \scoreSD{0.001} & \scoreSD{0.005} & \scoreSD{0.004} & \scoreSD{0.002} & \scoreSD{0.001} &  & \scoreSD{0.011} & \scoreSD{0.107} \\[1.6pt]
Yambda & \underline{0.999} & \textbf{1.000} & \textbf{0.999} & \underline{0.999} & 0.999 & \underline{0.999} & 0.997 & 0.991 & 0.993 & 0.987 \\[-1.9pt]
 & \scoreSD{0.000} & \scoreSD{0.000} & \scoreSD{0.000} & \scoreSD{0.000} & \scoreSD{0.000} & \scoreSD{0.001} & \scoreSD{0.000} &  & \scoreSD{0.002} & \scoreSD{0.003} \\[1.6pt]
\domgroup{11}{Time Series}
Rossmann & \textbf{0.904} & \textbf{0.907} & \underline{0.901} & 0.827 & 0.849 & 0.882 & 0.792 & 0.452 & 0.562 & 0.643 \\[-1.9pt]
 & \scoreSD{0.001} & \scoreSD{0.002} & \scoreSD{0.001} & \scoreSD{0.001} & \scoreSD{0.000} & \scoreSD{0.001} & \scoreSD{0.000} &  & \scoreSD{0.024} & \scoreSD{0.002} \\[1.6pt]
Favorita & \textbf{0.917} & \underline{0.792} & \underline{0.833} & \textbf{1.000} & \textbf{0.917} & \textbf{0.958} & \underline{0.667} & 0.500 & 0.500 & 0.750 \\[-1.9pt]
 & \scoreSD{0.144} & \scoreSD{0.191} & \scoreSD{0.000} & \scoreSD{0.000} & \scoreSD{0.144} & \scoreSD{0.072} & \scoreSD{0.577} &  & \scoreSD{0.217} & \scoreSD{0.331} \\[1.6pt]
\domgroup{11}{Text}
Twitter & \underline{0.998} & 0.996 & \textbf{0.999} & 0.998 & 0.997 & 0.994 & 0.996 & 0.638 & 0.714 & 0.888 \\[-1.9pt]
 & \scoreSD{0.000} & \scoreSD{0.000} & \scoreSD{0.000} & \scoreSD{0.000} & \scoreSD{0.000} & \scoreSD{0.000} & \scoreSD{0.000} &  & \scoreSD{0.001} & \scoreSD{0.001} \\[1.6pt]
\midrule
Mean rank & 2.4 & 3.0 & 3.3 & 4.5 & 5.2 & 4.3 & 5.5 & 7.7 & -- & -- \\
\bottomrule
\end{tabular*}

\end{table*}

\twocolumn[{
\begin{minipage}{\textwidth}
\subsection{Non-Pretrained Baselines}
\label{app:results:baselines}
\label{app:tsfresh:importance}
\label{app:results:random-concatenation}

\begin{figure}[H]
\centering
\includegraphics[width=.97\textwidth]{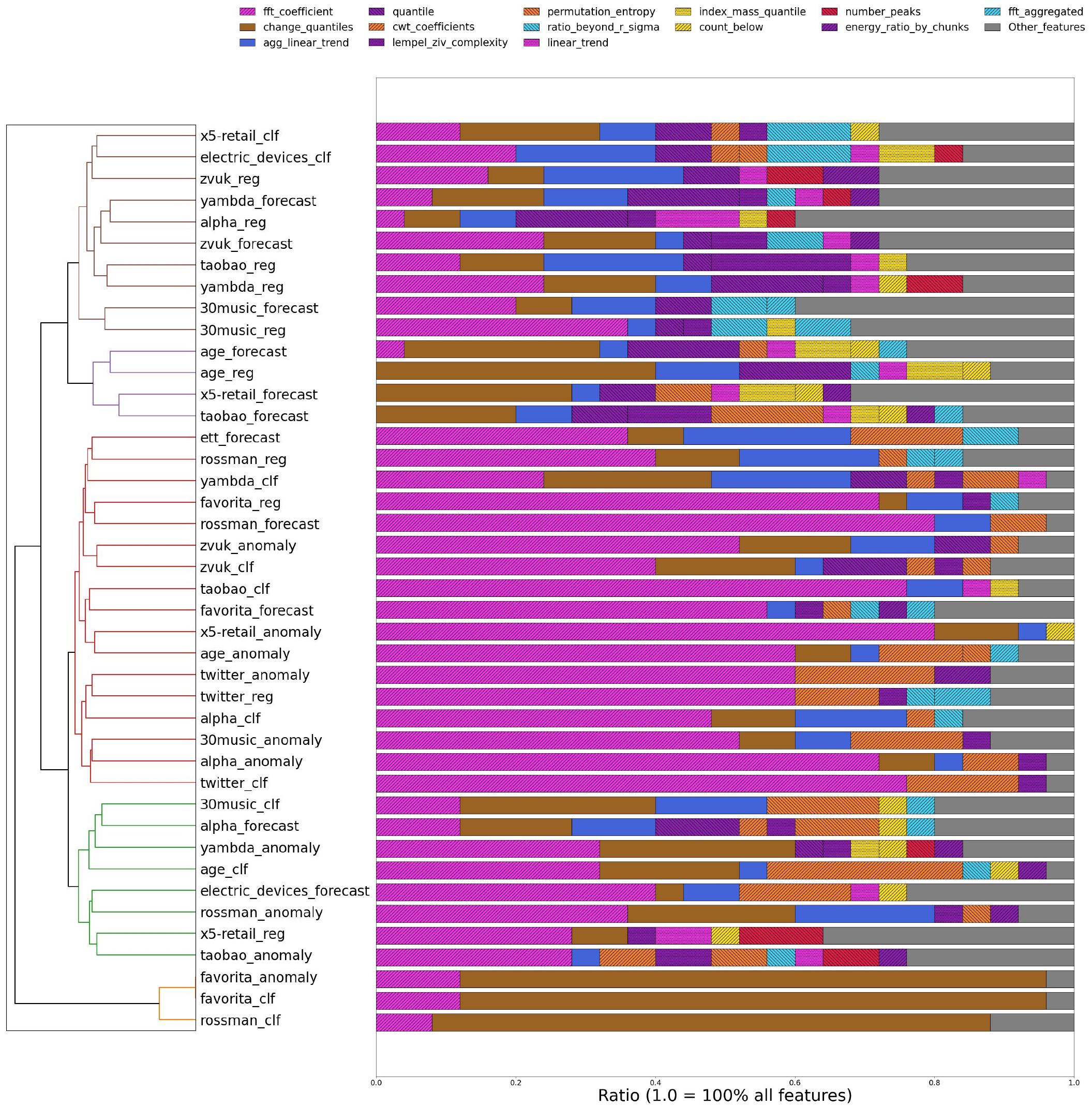}
\caption{TSFresh feature families among the top 25 features by XGBoost importance. The dendrogram clusters dataset-task pairs by their feature profiles (left). Bars show each family's share within a pair (right).}
\label{fig:tsfresh-feature-clustering}
\end{figure}
\smallskip
\end{minipage}
}]

\paragraph{TSFresh Feature Importance.}

For each dataset and task, we fit an XGBoost regressor on the training data and group its top 25 features by family. We use these rankings only to interpret TSFresh.

On AGE, Fourier coefficients appear more often among the top 25 features for anomaly detection than for regression (Figure~\ref{fig:tsfresh-feature-clustering}). The reverse holds for statistics of changes within quantile ranges.

\begin{figure*}[tbp]
\centering
\includegraphics[width=.98\textwidth]{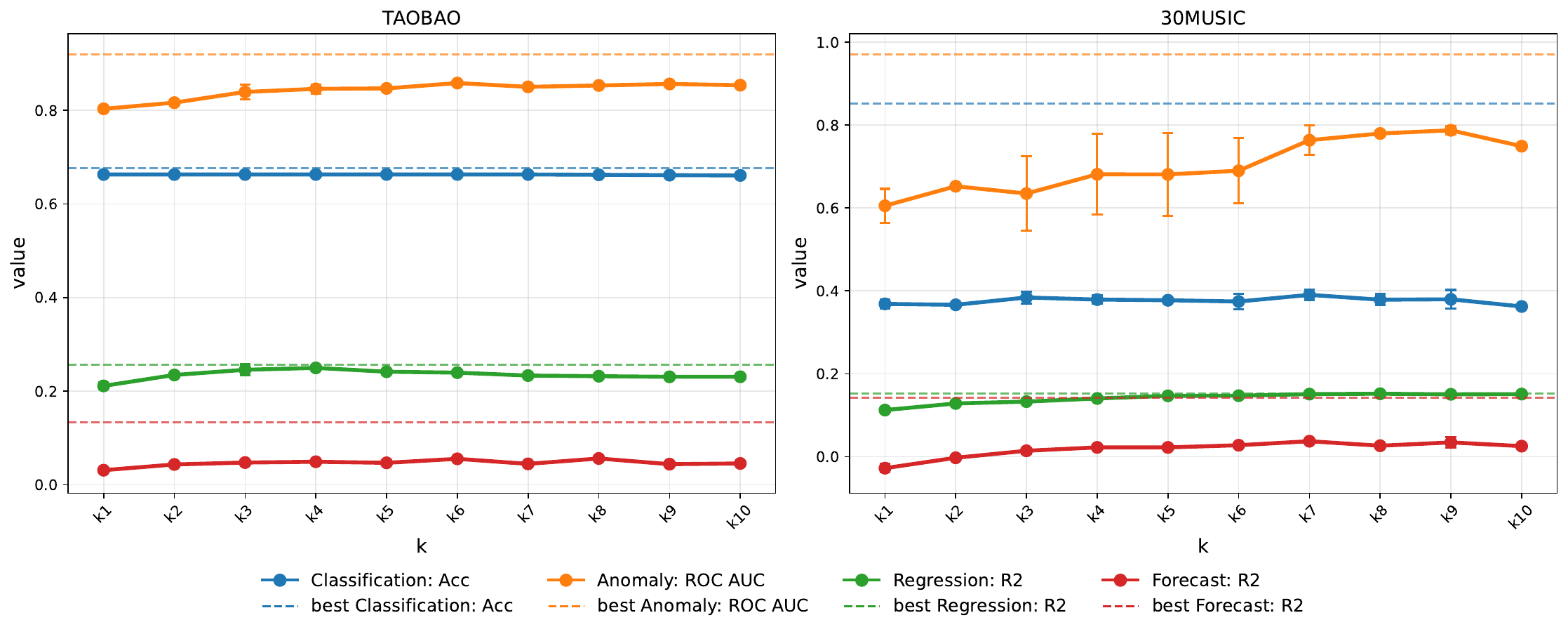}
\caption{Downstream scores (mean $\pm$ SD) by number of random encoders. Dashed lines mark the best model score for each task.}
\label{fig:random-concatenation}
\end{figure*}

\paragraph{Concatenating Random Encoder Embeddings.}
We concatenate embeddings from $k=1,\ldots,10$ untrained R-Tr encoders initialised with different seeds (Figure~\ref{fig:random-concatenation}). The largest gains occur in anomaly detection on 30Music. Classification changes little. Gains in regression and forecasting fluctuate with $k$.

\subsection{Aggregation Selection Details}
\label{app:results:aggregation}

We compare all seven methods across 41 dataset-task settings. We use the released task-specific configurations for Mask-InfoNCE and the original evaluation records for the other six methods. We exclude ETT because we cannot verify the pooling choices for NTP-GRU and NTP-GPT.

\begin{figure*}[!t]
\centering
\includegraphics[width=.96\textwidth]{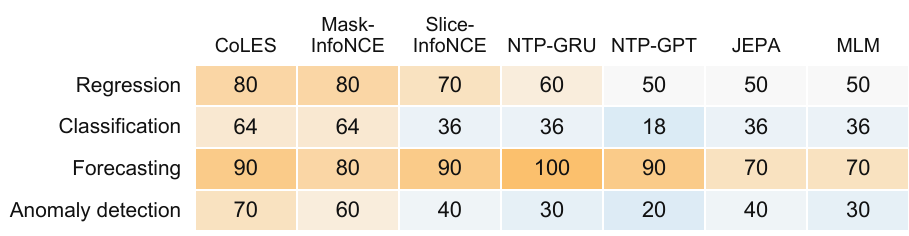}
\caption{Percentage of datasets on which each method selects the last hidden state, by task.}
\label{fig:agg-heatmap}
\end{figure*}

CoLES and Mask-InfoNCE favour the last hidden state even for classification and anomaly detection, where most methods favour mean pooling (Figure~\ref{fig:agg-heatmap}).

\begin{figure*}[!t]
\centering
\includegraphics[width=.99\textwidth]{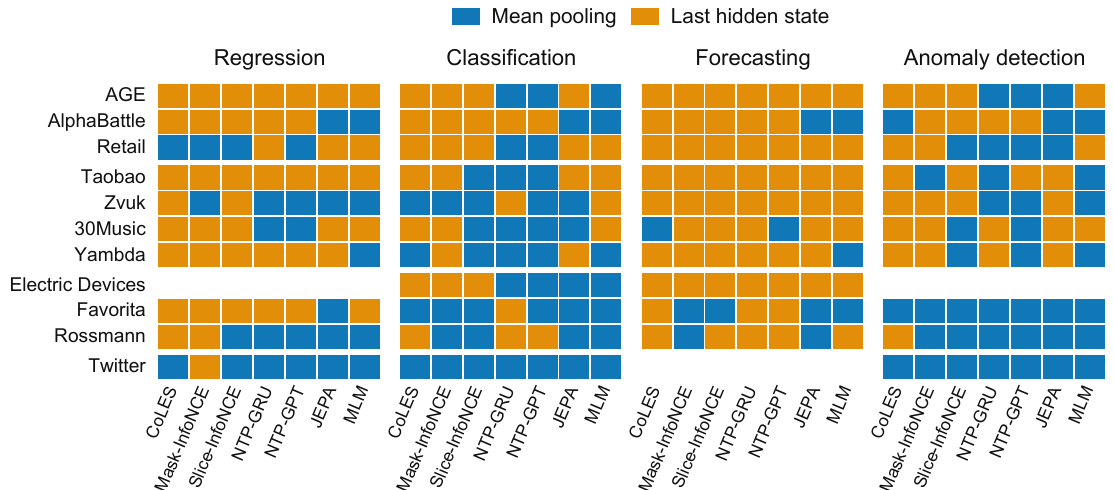}
\caption{Pooling choices by dataset and method. Blank cells indicate unavailable tasks.}
\label{fig:agg-matrix}
\end{figure*}

Pooling also varies within regression (Figure~\ref{fig:agg-matrix}). Six methods use mean pooling to predict mention counts on Twitter. All seven use the last hidden state to predict spending over the next 30 days on AGE.

\subsection{Validator Sensitivity}
\label{app:results:finding2}

\label{sec:experiments:validator-disagreement}

We compare a linear probe (LP), an MLP and LightGBM on the same embeddings across 23 settings on six datasets. We analyse the first and final ten HPO trials separately because the classification metric changes from accuracy to macro-F1.

\paragraph{Score agreement.} For each task, we compute Pearson correlations between probe scores across ten trials, then average across tasks within each dataset (Table~\ref{tab:validator-correlations-first-last}). On AGE, all three pairs reach at least 0.90 in both sets. On Twitter, the final correlations are 0.82 for LP and MLP and 0.48 for LP and LightGBM.

\paragraph{Probe rankings.} Within each setting, we rank probes by their summed ranks over ten trials. Equal sums receive the lowest numerical rank in the tie. We award the setting to the probe with the most trial wins, breaking ties in the order LP, LightGBM, MLP. LightGBM has the best mean rank overall in both sets. For forecasting, LP leads in the first ten trials and the MLP in the final ten (Table~\ref{tab:validator-first-last-detail}).

\begin{table}[H]
\caption{Mean Pearson correlations between probes, computed from trial scores recorded to three decimal places.}
\label{tab:validator-correlations-first-last}
\scriptsize\renewcommand{\arraystretch}{1.2}
\setlength{\tabcolsep}{2.3pt}
\centering
\begin{tabular}{@{}llrrrrrr@{}}
\toprule
Trials & Pair & AGE & Taobao & Twitter & Retail & Yambda & Zvuk \\
\midrule
First 10 & LightGBM--MLP & 0.981 & 0.779 & 0.459 & 0.905 & 0.920 & 0.298 \\
First 10 & LP--LightGBM & 0.976 & 0.765 & 0.226 & 0.864 & 0.870 & 0.451 \\
First 10 & LP--MLP & 0.989 & 0.764 & 0.421 & 0.944 & 0.859 & 0.611 \\
\midrule
Final 10 & LightGBM--MLP & 0.902 & 0.702 & 0.493 & 0.971 & 0.737 & 0.577 \\
Final 10 & LP--LightGBM & 0.919 & 0.544 & 0.482 & 0.940 & 0.757 & 0.549 \\
Final 10 & LP--MLP & 0.928 & 0.674 & 0.816 & 0.967 & 0.686 & 0.594 \\
\bottomrule
\end{tabular}
\end{table}

\begin{table}[H]
\caption{Probe wins and mean ranks across 23 settings. Lower ranks are better.}
\label{tab:validator-first-last-detail}
\scriptsize\renewcommand{\arraystretch}{1.2}
\setlength{\tabcolsep}{2.2pt}
\centering
\begin{tabular}{@{}llrrrrrr@{}}
\toprule
& & \multicolumn{3}{c}{First 10 Optuna trials} & \multicolumn{3}{c}{Final 10 Optuna trials} \\
\cmidrule(lr){3-5}\cmidrule(lr){6-8}
Statistic & Scope & LightGBM & MLP & LP & LightGBM & MLP & LP \\
\midrule
Winner & Total & 10 & 7 & 6 & 11 & 5 & 7 \\
Rank & Avg. & 1.783 & 1.870 & 2.261 & 1.652 & 2.000 & 2.043 \\
Rank & Cls. & 1.833 & 1.500 & 2.500 & 1.167 & 2.167 & 2.500 \\
Rank & Forecast & 2.000 & 2.200 & 1.800 & 2.000 & 1.400 & 1.800 \\
Rank & Reg. & 1.000 & 2.333 & 2.667 & 1.333 & 2.333 & 2.333 \\
Rank & Anomaly & 2.333 & 1.500 & 2.000 & 2.167 & 2.000 & 1.500 \\
\bottomrule
\end{tabular}
\end{table}

\subsection{Cross-Task Reuse and HPO Comparison}
\label{app:results:singlemulti}

\paragraph{Coverage.} Figure~\ref{fig:selection-wins} includes all seven methods on AGE, Taobao and Zvuk. We exclude Slice-InfoNCE on 30Music, JEPA on AlphaBattle and CoLES on Retail because some task-selected configurations are missing. This leaves 39 method-dataset pairs with all four selection tasks.

\paragraph{Leading encoders.} For each method, dataset and evaluation task, we compare the four encoders selected for different tasks (Figure~\ref{fig:selection-wins}, left). We count an encoder among the leaders if its mean $\pm$ SD interval overlaps that of the encoder with the highest mean test score. The encoder selected for the evaluation task meets this criterion in 102 of 156 comparisons (65.4\%). In these cases, we count only that encoder. Otherwise, we count all leaders.

\paragraph{Rank changes.} For each dataset and evaluation task, we rank the eligible SSL methods as in Figure~\ref{fig:rank-barplots-main} (Section~\ref{sec:validators}). We substitute each of the three alternative encoders in turn and recompute the ranks. The method's rank changes in 342 of 468 substitutions (73\%), dropping 264 times and rising 78 times (Figure~\ref{fig:selection-wins}, right). Shifts of at least two positions occur in 33\% of substitutions. Group membership can change even when the order by mean score stays fixed.

\paragraph{Single-target vs. multi-target HPO.} Tables~\ref{tab:sm-x5-ntpgru} to~\ref{tab:sm-tw-jepa} report test scores on reduced Retail and Twitter data by validation task (row) and evaluation task (column). The final row gives the full benchmark means from Tables~\ref{tab:delta-regression} to~\ref{tab:delta-anomaly}.

Table~\ref{tab:singlemulti} reports the diagonal of each HPO block. For example, under single-target HPO on Twitter, JEPA achieves 0.601 classification accuracy when selected for classification. The anomaly-selected encoder scores 0.647 on classification, which we report only as a measure of transfer.

\begin{figure*}[!t]
\centering
\includegraphics[width=\textwidth]{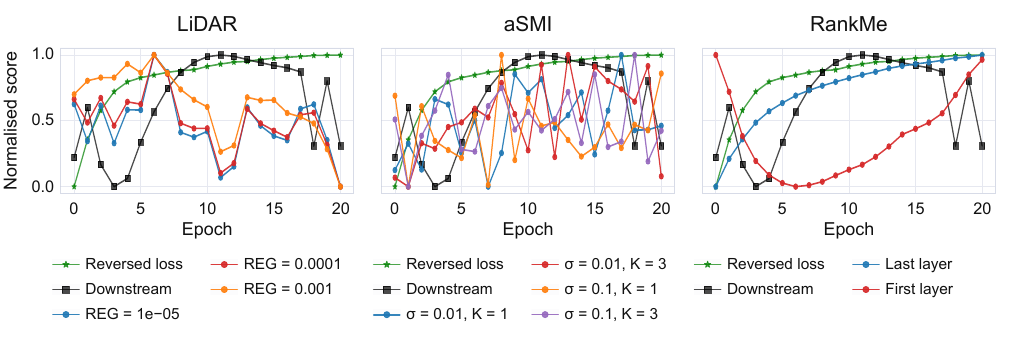}
\caption{All parameter and layer variants for the training run in Figure~\ref{fig:geometry-metric}. The main figure shows LiDAR with $\mathrm{REG}=10^{-4}$, aSMI with $\sigma=0.01$ and $K=3$, and RankMe on the last layer. Each curve is normalised independently.}
\label{fig:geometry-full-variants}
\end{figure*}

\begin{table}[H]
\caption{NTP-GRU scores on Retail.}
\label{tab:sm-x5-ntpgru}
\small\renewcommand{\arraystretch}{1.16}\setlength{\tabcolsep}{4pt}\centering
\begin{tabular*}{\columnwidth}{@{\extracolsep{\fill}}llcccc@{}}
\toprule
HPO & Selection task & R & C & F & A \\
\midrule
\multirow{4}{*}{Single} & Reg. & 0.160 & 0.417 & 0.395 & 0.668 \\
 & Clf. & 0.097 & 0.454 & 0.156 & 0.658 \\
 & Forec. & 0.060 & 0.442 & 0.431 & 0.650 \\
 & Anom. & 0.082 & 0.435 & 0.132 & 0.683 \\
\midrule
\multirow{4}{*}{Multi} & Reg. & 0.118 & 0.339 & 0.348 & 0.640 \\
 & Clf. & 0.103 & 0.443 & 0.133 & 0.658 \\
 & Forec. & 0.121 & 0.426 & 0.428 & 0.648 \\
 & Anom. & 0.076 & 0.407 & 0.140 & 0.663 \\
\midrule
\multicolumn{2}{@{}l}{Full benchmark (ref.)} & 0.138 & 0.463 & 0.412 & 0.674 \\
\bottomrule
\end{tabular*}

\end{table}

\begin{table}[H]
\caption{JEPA scores on Retail.}
\label{tab:sm-x5-jepa}
\small\renewcommand{\arraystretch}{1.16}\setlength{\tabcolsep}{4pt}\centering
\begin{tabular*}{\columnwidth}{@{\extracolsep{\fill}}llcccc@{}}
\toprule
HPO & Selection task & R & C & F & A \\
\midrule
\multirow{4}{*}{Single} & Reg. & 0.125 & 0.305 & 0.059 & 0.639 \\
 & Clf. & -0.053 & 0.463 & 0.075 & 0.673 \\
 & Forec. & 0.044 & 0.392 & 0.325 & 0.651 \\
 & Anom. & 0.070 & 0.322 & 0.094 & 0.691 \\
\midrule
\multirow{4}{*}{Multi} & Reg. & 0.146 & 0.355 & 0.272 & 0.660 \\
 & Clf. & 0.063 & 0.434 & 0.185 & 0.591 \\
 & Forec. & 0.091 & 0.441 & 0.336 & 0.657 \\
 & Anom. & 0.041 & 0.427 & 0.132 & 0.692 \\
\midrule
\multicolumn{2}{@{}l}{Full benchmark (ref.)} & 0.062 & 0.479 & 0.403 & 0.667 \\
\bottomrule
\end{tabular*}

\end{table}
\begin{table}[H]
\caption{NTP-GRU scores on Twitter.}
\label{tab:sm-tw-ntpgru}
\small\renewcommand{\arraystretch}{1.16}\setlength{\tabcolsep}{4pt}\centering
\begin{tabular*}{\columnwidth}{@{\extracolsep{\fill}}llcccc@{}}
\toprule
HPO & Selection task & R & C & F & A \\
\midrule
\multirow{3}{*}{Single} & Reg. & 0.685 & 0.718 & -- & 0.995 \\
 & Clf. & 0.626 & 0.744 & -- & 0.993 \\
 & Anom. & 0.566 & 0.700 & -- & 0.997 \\
\midrule
\multirow{3}{*}{Multi} & Reg. & 0.677 & 0.729 & -- & 0.995 \\
 & Clf. & 0.670 & 0.751 & -- & 0.996 \\
 & Anom. & 0.666 & 0.731 & -- & 0.997 \\
\midrule
\multicolumn{2}{@{}l}{Full benchmark (ref.)} & 0.689 & 0.751 & -- & 0.998 \\
\bottomrule
\end{tabular*}

\end{table}

\begin{table}[!t]
\caption{JEPA scores on Twitter.}
\label{tab:sm-tw-jepa}
\small\renewcommand{\arraystretch}{1.16}\setlength{\tabcolsep}{4pt}\centering
\begin{tabular*}{\columnwidth}{@{\extracolsep{\fill}}llcccc@{}}
\toprule
HPO & Selection task & R & C & F & A \\
\midrule
\multirow{3}{*}{Single} & Reg. & 0.389 & 0.584 & -- & 0.803 \\
 & Clf. & 0.219 & 0.601 & -- & 0.929 \\
 & Anom. & 0.450 & 0.647 & -- & 0.998 \\
\midrule
\multirow{3}{*}{Multi} & Reg. & 0.480 & 0.634 & -- & 0.994 \\
 & Clf. & 0.477 & 0.646 & -- & 0.991 \\
 & Anom. & 0.461 & 0.630 & -- & 0.994 \\
\midrule
\multicolumn{2}{@{}l}{Full benchmark (ref.)} & 0.480 & 0.634 & -- & 0.994 \\
\bottomrule
\end{tabular*}

\end{table}

\section{Label-Free Checkpoint Selection}
\label{app:unsupervised-selection}

We compute RankMe, LiDAR, and aSMI from frozen representations at successive checkpoints. We normalise each trajectory independently for plotting and compare the epoch of each metric's maximum with the epoch of the highest downstream score.

\begin{figure*}[tbp]
\centering
\includegraphics[width=\textwidth]{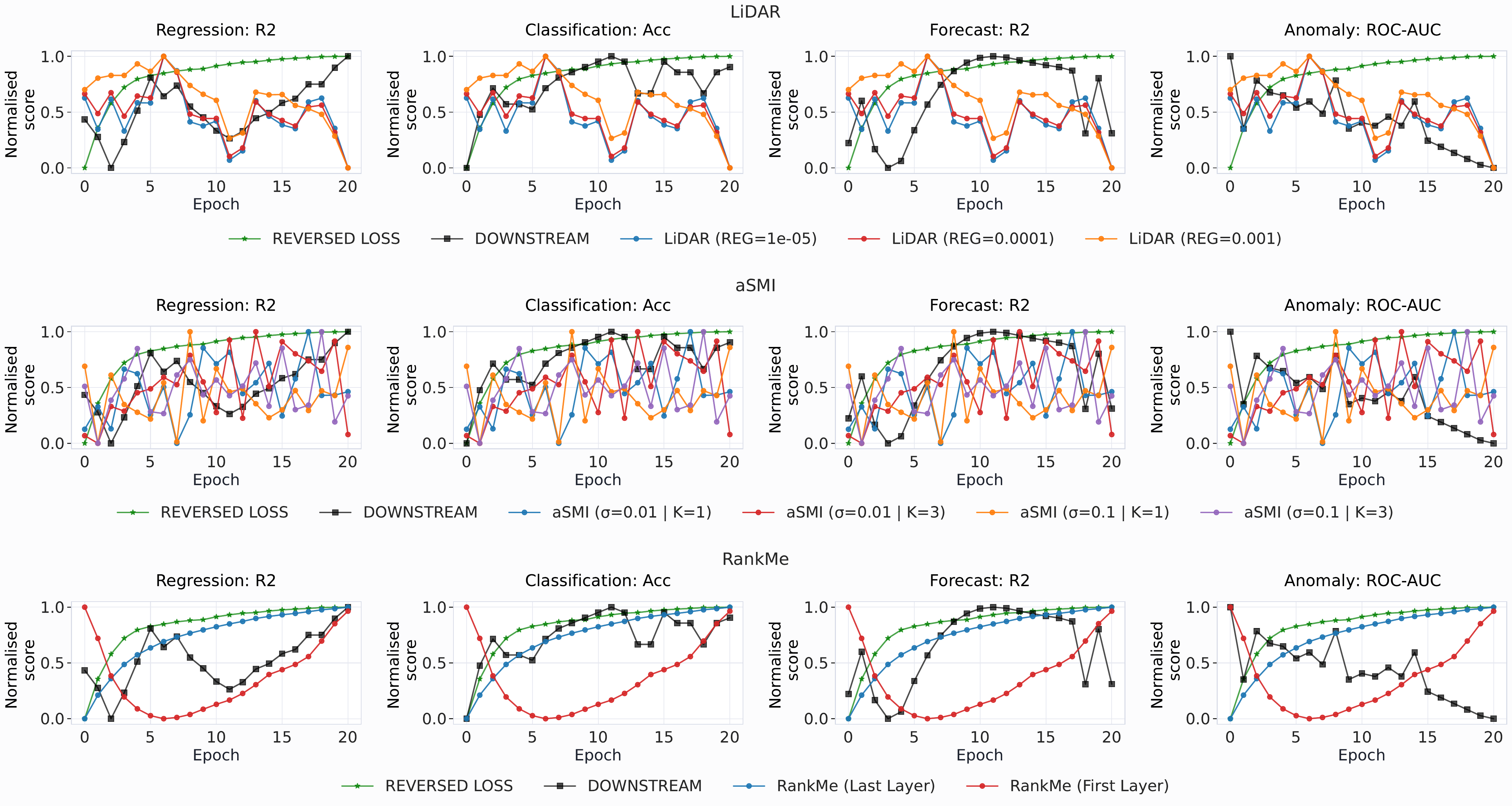}
\caption{Checkpoint trajectories for NTP-GPT selected for AGE anomaly detection and evaluated on all four downstream tasks.}
\label{fig:geometry-age-anomaly-ntp-gpt}
\end{figure*}

\begin{figure*}[tbp]
\centering
\includegraphics[width=\textwidth]{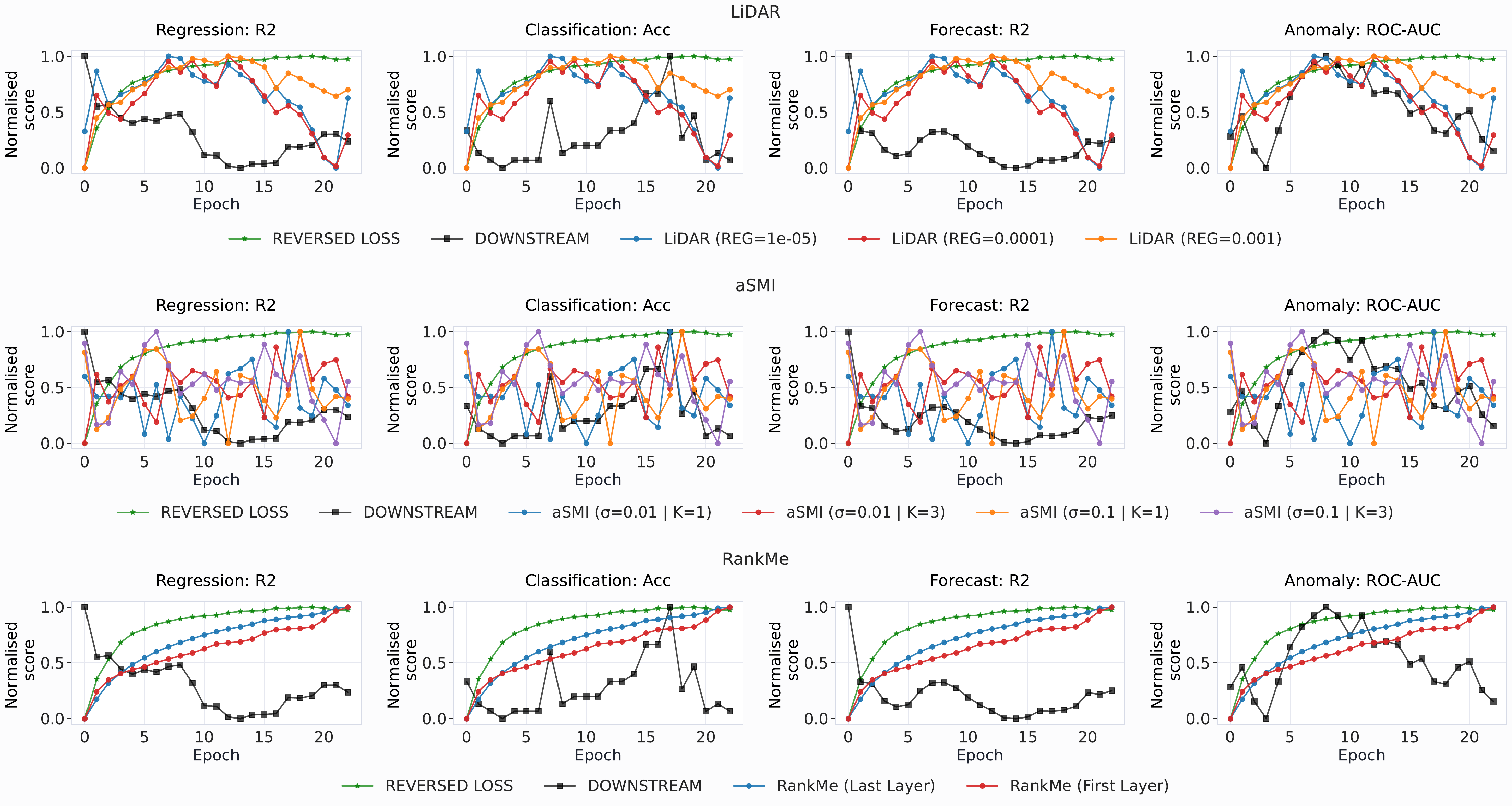}
\caption{Checkpoint trajectories for NTP-GPT selected for AGE classification and evaluated on all four downstream tasks.}
\label{fig:geometry-age-classification-ntp-gpt}
\end{figure*}

\begin{figure*}[tbp]
\centering
\includegraphics[width=\textwidth]{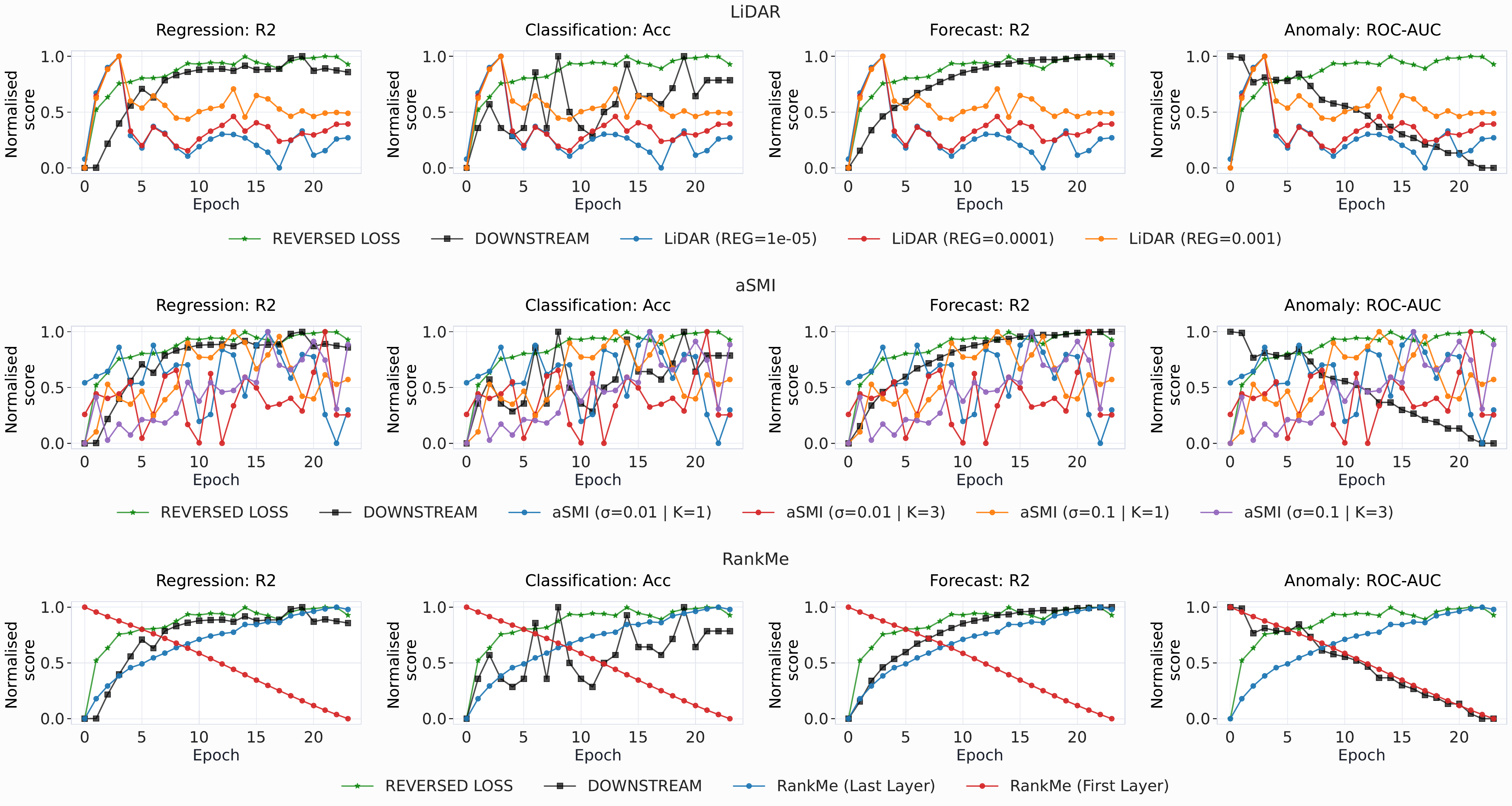}
\caption{Checkpoint trajectories for CoLES selected for AGE regression and evaluated on all four downstream tasks.}
\label{fig:geometry-age-regression-coles}
\end{figure*}

\begin{figure*}[tbp]
\centering
\includegraphics[width=\textwidth]{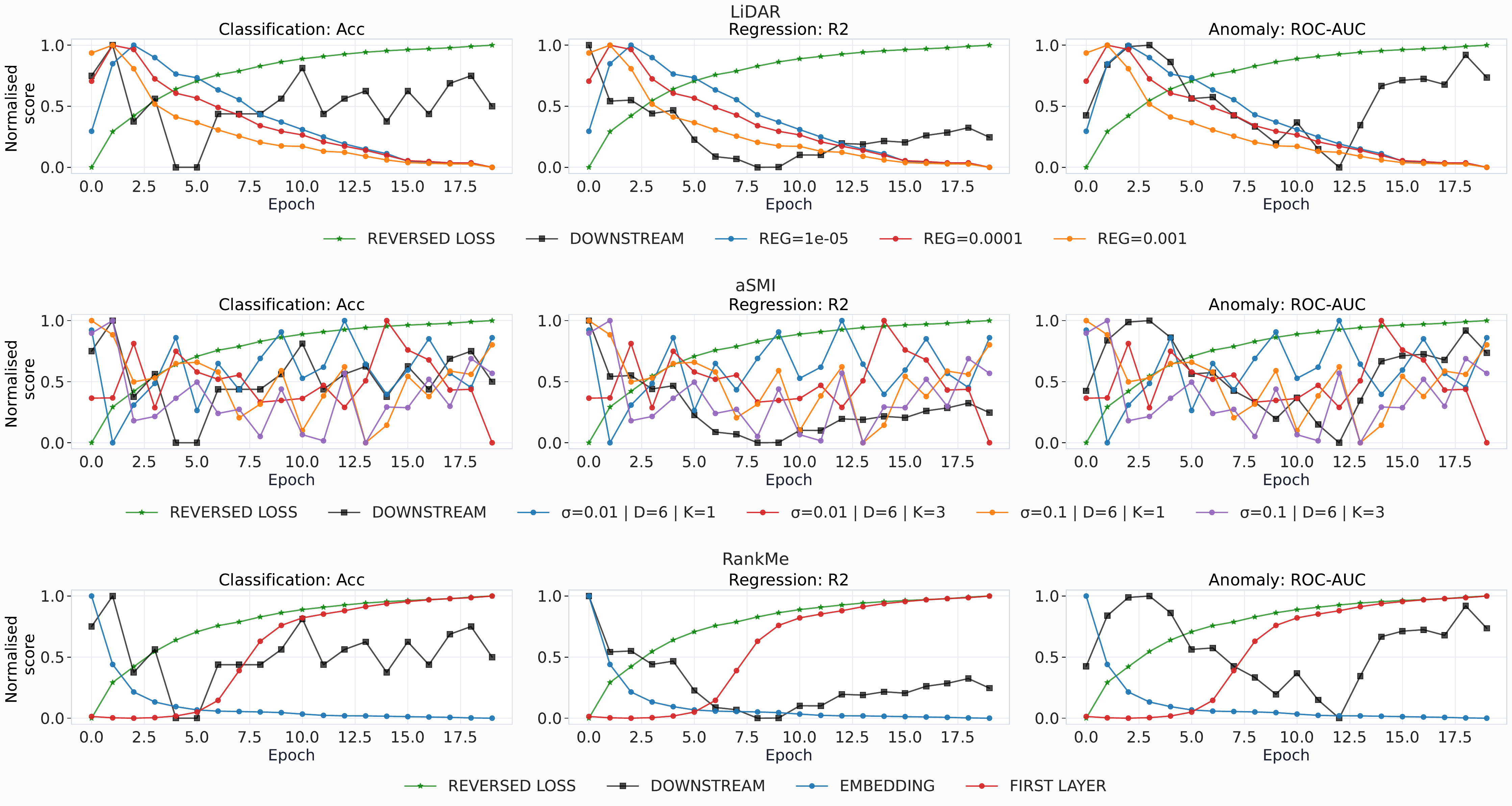}
\caption{Checkpoint trajectories for NTP-GPT selected for Twitter regression and evaluated on classification, regression, and anomaly detection.}
\label{fig:geometry-twitter-regression-ntp-gpt}
\end{figure*}

\paragraph{RankMe.} RankMe measures the effective rank of an embedding matrix via its singular values. We evaluate it on the final sequence embeddings and on the output of feature encoding before the sequence backbone. The plots label the latter variant \emph{first layer}.

{\interlinepenalty=10000
\paragraph{LiDAR.} LiDAR measures the smooth rank of a discriminant covariance estimated from groups of SSL views. The parameter \emph{REG} sets the diagonal regularisation applied before inverting the within-class covariance. We vary it to assess how the trajectory depends on regularisation.\par}

\paragraph{aSMI.} Aligned Sliced Mutual Information estimates nonlinear dependence between two sets of projected representations. We vary the Gaussian noise scale $\sigma$, the projection dimension $d$, and the number of nearest neighbours $k$ used in the estimator.

Figures~\ref{fig:geometry-age-anomaly-ntp-gpt} to~\ref{fig:geometry-twitter-regression-ntp-gpt} show additional runs on AGE and Twitter. Each row shows one representation metric and its variants. Each column shows one downstream task. Each plot includes the downstream score and reversed SSL loss for reference. The epoch of the metric maximum can change with the metric, its parameters, or the representation layer.

\clearpage
\section{Embedding Fusion}
\label{app:results:concat}

\subsection{Encoder Pairs and Fusion Procedures}

On AGE, Rossmann and Retail, we form all six pairs of four frozen encoders, one selected for each task. Each pair supplies two embeddings for the same entity or sampled time frame. We fit projections separately on global and local training examples and keep them fixed at test time. We evaluate each source and fused embedding with a linear probe and LightGBM.

The regression (R) and classification (C) encoders are CoLES and Slice-InfoNCE on all three datasets. For forecasting (F), we use NTP-GRU on AGE, JEPA on Rossmann and Mask-InfoNCE on Retail. For anomaly detection (A), we use JEPA on AGE and CoLES on Rossmann and Retail.

\paragraph{Fusion procedures.} Concatenation retains all coordinates. PCA projects the concatenated vector onto its leading principal components~\citep{PCA}. CCA averages the two projections onto correlated directions~\citep{Chapman2021,CCA}. KrossFuse multiplies two fixed random projections element by element~\citep{wu2025when}. TuckerFactorConcat projects each embedding using information from the other.

\subsection{Tucker-Based Feature Fusion}
\label{app:results:tucker}
Let $x_n\in\mathbb{R}^{d_1}$ and $y_n\in\mathbb{R}^{d_2}$ be the two embeddings of training example $n$. Their outer product contains all pairwise feature interactions. Stacking these products over $N$ examples defines a tensor with slices
\begin{equation}
\mathcal{X}_{:,:,n}=x_n y_n^\top,\qquad n=1,\ldots,N.
\end{equation}

We obtain the two feature projections from the higher-order singular value decomposition~\citep{Tucker1966,tn_part1,kolda2009tensor}. We compute the Gram matrices without storing the full tensor.
\begin{equation}
\begin{aligned}
G_1 &= \sum_{n=1}^N \|y_n\|_2^2\,x_n x_n^\top,\\
G_2 &= \sum_{n=1}^N \|x_n\|_2^2\,y_n y_n^\top.
\end{aligned}
\label{eq:tucker}
\end{equation}
Let $B$ and $C$ contain the leading $r$ orthonormal eigenvectors of $G_1$ and $G_2$, respectively. We set $r=\min(d_1,d_2)$. TuckerFactorConcat concatenates the two projections,
\begin{equation}
z=\begin{bmatrix} B^\top x \\ C^\top y \end{bmatrix}
\in\mathbb{R}^{2r}.
\label{eq:tucker-concat}
\end{equation}
If $d_1=d_2$, the output has the same width as ordinary concatenation.

\subsection{Fusion Results}
\label{app:fusion-results}

\paragraph{Individual procedures.} Across 18 pairs and four tasks, concatenation most often exceeds both source means with either probe (Table~\ref{tab:fusion-procedures}). Requiring the fusion mean $\pm$ SD interval to lie above both source intervals gives a tie between concatenation and TuckerFactorConcat under the linear probe.

\begin{table}[H]
\caption{Gains over both encoders in 72 comparisons per probe. Six divergent CCA scores count as no gain.}
\label{tab:fusion-procedures}
\centering
\footnotesize
\begin{tabular*}{\columnwidth}{@{\extracolsep{\fill}}lrrrr@{}}
\toprule
& \multicolumn{2}{c}{Linear probe} & \multicolumn{2}{c}{LightGBM} \\
\cmidrule(lr){2-3}\cmidrule(l){4-5}
Procedure & Mean & Interval & Mean & Interval \\
\midrule
Concatenation & \textbf{31} & \textbf{21} & \textbf{29} & \textbf{15} \\
PCA & 27 & 18 & 14 & 9 \\
CCA & 5 & 4 & 3 & 3 \\
KrossFuse & 13 & 9 & 12 & 9 \\
TuckerFactorConcat & 28 & \textbf{21} & 19 & 14 \\
\bottomrule
\end{tabular*}
\end{table}

\paragraph{Differences across datasets.} Table~\ref{tab:fusion-main} reports the highest fusion mean for each pair and task. Different procedures can supply different cells in a row. On AGE, this maximum exceeds the stronger encoder's mean in 20 of 24 linear-probe comparisons. On Retail it does so in 11, including all six regression comparisons (Table~\ref{tab:fusion-datasets}).

\begin{table}[H]
\caption{Highest fusion mean versus the higher source mean. Each dataset contributes six pairs and four tasks per probe. Ties use the reported precision.}
\label{tab:fusion-datasets}
\setlength{\tabcolsep}{4pt}
\centering
\footnotesize
\begin{tabular*}{\columnwidth}{@{\extracolsep{\fill}}lrrrrrr@{}}
\toprule
& \multicolumn{3}{c}{Linear probe} & \multicolumn{3}{c}{LightGBM} \\
\cmidrule(lr){2-4}\cmidrule(l){5-7}
Dataset & Higher & Tied & Lower & Higher & Tied & Lower \\
\midrule
AGE & 20 & 1 & 3 & 17 & 0 & 7 \\
Rossmann & 18 & 0 & 6 & 12 & 0 & 12 \\
Retail & 11 & 1 & 12 & 8 & 0 & 16 \\
\midrule
Total & 49 & 2 & 21 & 37 & 0 & 35 \\
\bottomrule
\end{tabular*}
\end{table}

\paragraph{One procedure across all four tasks.} For four of 18 pairs, one procedure achieves higher means than both encoders on all four tasks under the linear probe. PCA achieves this on AGE for R+F, R+A and F+A, as does TuckerFactorConcat for R+F. KrossFuse achieves it on Rossmann for F+A. With LightGBM, only concatenation on AGE for C+F meets this criterion. No pair meets the interval criterion on all four tasks.

\paragraph{Detailed scores.} Tables~\ref{tab:fusion-age-main} to~\ref{tab:fusion-x5-retail-6} give means and SDs over three probe seeds. Bold and underlining mark the best and second-best means per probe and task. Dashes indicate CCA runs with $R^2 < -10$. For tied means in Table~\ref{tab:fusion-main}, we report the SD of the higher-ranked procedure, using the first listed if ranks also tie.

\begin{table*}[tbp]
\caption{Fusion on AGE. The selection tasks are regression (CoLES) and forecasting (NTP-GRU).}
\label{tab:fusion-age-main}
\small
\centering
\begin{tabular}{llcccc}
\toprule
 & & Classification & Regression & Forecasting & Anomaly \\
 & & accuracy & $R^2$ & $R^2$ & ROC-AUC \\
\midrule
\multirow{7}{*}{\rotatebox{90}{Linear probe}} & CoLES (R) & 0.597\stddev{0.002} & 0.511\stddev{0.001} & 0.385\stddev{0.002} & 0.777\stddev{0.003} \\
 & NTP-GRU (F) & 0.602\stddev{0.003} & 0.491\stddev{0.000} & 0.411\stddev{0.002} & 0.673\stddev{0.006} \\
\cmidrule{2-6}
 & Concatenation & 0.610\stddev{0.005} & 0.511\stddev{0.003} & \underline{0.419\stddev{0.001}} & 0.780\stddev{0.006} \\
 & PCA & \underline{0.617\stddev{0.004}} & \underline{0.512\stddev{0.001}} & 0.418\stddev{0.001} & \underline{0.785\stddev{0.003}} \\
 & CCA & 0.590\stddev{0.003} & 0.510\stddev{0.002} & 0.412\stddev{0.001} & 0.764\stddev{0.001} \\
 & KrossFuse & 0.608\stddev{0.001} & 0.500\stddev{0.001} & 0.407\stddev{0.002} & 0.749\stddev{0.006} \\
 & TuckerFactorConcat & \textbf{0.620\stddev{0.002}} & \textbf{0.513\stddev{0.002}} & \textbf{0.420\stddev{0.000}} & \textbf{0.799\stddev{0.005}} \\
\midrule
\multirow{7}{*}{\rotatebox{90}{LightGBM}} & CoLES (R) & 0.599\stddev{0.004} & \textbf{0.520\stddev{0.000}} & \underline{0.409\stddev{0.001}} & 0.771\stddev{0.004} \\
 & NTP-GRU (F) & 0.597\stddev{0.001} & 0.469\stddev{0.000} & 0.405\stddev{0.000} & 0.654\stddev{0.005} \\
\cmidrule{2-6}
 & Concatenation & \textbf{0.615\stddev{0.004}} & \underline{0.518\stddev{0.000}} & \textbf{0.421\stddev{0.000}} & 0.765\stddev{0.002} \\
 & PCA & 0.604\stddev{0.006} & 0.492\stddev{0.000} & 0.400\stddev{0.001} & \underline{0.779\stddev{0.007}} \\
 & CCA & 0.581\stddev{0.003} & 0.496\stddev{0.000} & 0.408\stddev{0.000} & 0.749\stddev{0.009} \\
 & KrossFuse & \underline{0.611\stddev{0.003}} & 0.500\stddev{0.000} & 0.406\stddev{0.001} & 0.715\stddev{0.003} \\
 & TuckerFactorConcat & 0.606\stddev{0.007} & 0.507\stddev{0.000} & 0.408\stddev{0.000} & \textbf{0.800\stddev{0.006}} \\
\bottomrule
\end{tabular}
\end{table*}

\begin{table*}[tbp]
\caption{Fusion on AGE. The selection tasks are classification (Slice-InfoNCE) and anomaly detection (JEPA). Dashes mark diverged CCA runs ($R^2 < -10$).}
\label{tab:fusion-age-1}
\small
\centering
\begin{tabular}{llcccc}
\toprule
 & & Classification & Regression & Forecasting & Anomaly \\
 & & accuracy & $R^2$ & $R^2$ & ROC-AUC \\
\midrule
\multirow{7}{*}{\rotatebox{90}{Linear probe}} & Slice-InfoNCE (C) & \textbf{0.630\stddev{0.000}} & 0.459\stddev{0.002} & \textbf{0.244\stddev{0.001}} & 0.745\stddev{0.002} \\
 & JEPA (A) & 0.442\stddev{0.007} & 0.378\stddev{0.003} & -0.011\stddev{0.008} & \underline{0.982\stddev{0.000}} \\
\cmidrule{2-6}
 & Concatenation & 0.620\stddev{0.006} & 0.448\stddev{0.005} & 0.228\stddev{0.004} & 0.981\stddev{0.001} \\
 & PCA & 0.623\stddev{0.003} & \textbf{0.460\stddev{0.001}} & \underline{0.230\stddev{0.006}} & 0.982\stddev{0.001} \\
 & CCA & 0.597\stddev{0.006} & --- & --- & 0.932\stddev{0.001} \\
 & KrossFuse & \underline{0.627\stddev{0.001}} & 0.424\stddev{0.001} & 0.226\stddev{0.004} & 0.868\stddev{0.002} \\
 & TuckerFactorConcat & 0.623\stddev{0.002} & \underline{0.459\stddev{0.001}} & 0.223\stddev{0.002} & \textbf{0.988\stddev{0.000}} \\
\midrule
\multirow{7}{*}{\rotatebox{90}{LightGBM}} & Slice-InfoNCE (C) & \underline{0.627\stddev{0.004}} & \textbf{0.472\stddev{0.001}} & \textbf{0.399\stddev{0.000}} & 0.758\stddev{0.008} \\
 & JEPA (A) & 0.486\stddev{0.002} & 0.376\stddev{0.001} & -0.058\stddev{0.003} & \underline{0.988\stddev{0.000}} \\
\cmidrule{2-6}
 & Concatenation & \textbf{0.628\stddev{0.005}} & \underline{0.461\stddev{0.001}} & \underline{0.386\stddev{0.001}} & 0.987\stddev{0.000} \\
 & PCA & 0.614\stddev{0.002} & 0.431\stddev{0.000} & 0.264\stddev{0.000} & 0.978\stddev{0.001} \\
 & CCA & 0.591\stddev{0.006} & 0.419\stddev{0.000} & 0.102\stddev{0.001} & 0.946\stddev{0.003} \\
 & KrossFuse & 0.622\stddev{0.007} & 0.431\stddev{0.000} & 0.237\stddev{0.001} & 0.820\stddev{0.001} \\
 & TuckerFactorConcat & 0.617\stddev{0.005} & 0.443\stddev{0.000} & 0.277\stddev{0.000} & \textbf{0.992\stddev{0.000}} \\
\bottomrule
\end{tabular}
\end{table*}

\begin{table*}[tbp]
\caption{Fusion on AGE. The selection tasks are classification (Slice-InfoNCE) and forecasting (NTP-GRU).}
\label{tab:fusion-age-2}
\small
\centering
\begin{tabular}{llcccc}
\toprule
 & & Classification & Regression & Forecasting & Anomaly \\
 & & accuracy & $R^2$ & $R^2$ & ROC-AUC \\
\midrule
\multirow{7}{*}{\rotatebox{90}{Linear probe}} & Slice-InfoNCE (C) & \underline{0.630\stddev{0.000}} & 0.459\stddev{0.002} & 0.244\stddev{0.001} & \underline{0.745\stddev{0.002}} \\
 & NTP-GRU (F) & 0.602\stddev{0.003} & 0.491\stddev{0.000} & \textbf{0.411\stddev{0.002}} & 0.673\stddev{0.006} \\
\cmidrule{2-6}
 & Concatenation & \underline{0.630\stddev{0.002}} & \textbf{0.498\stddev{0.002}} & \textbf{0.411\stddev{0.001}} & 0.741\stddev{0.006} \\
 & PCA & 0.627\stddev{0.002} & 0.494\stddev{0.001} & 0.404\stddev{0.000} & \textbf{0.757\stddev{0.010}} \\
 & CCA & 0.620\stddev{0.003} & 0.486\stddev{0.000} & 0.321\stddev{0.001} & 0.725\stddev{0.005} \\
 & KrossFuse & 0.621\stddev{0.003} & 0.454\stddev{0.001} & 0.358\stddev{0.001} & 0.685\stddev{0.005} \\
 & TuckerFactorConcat & \textbf{0.631\stddev{0.002}} & \underline{0.497\stddev{0.001}} & \textbf{0.411\stddev{0.001}} & 0.729\stddev{0.004} \\
\midrule
\multirow{7}{*}{\rotatebox{90}{LightGBM}} & Slice-InfoNCE (C) & \underline{0.627\stddev{0.004}} & 0.472\stddev{0.001} & 0.399\stddev{0.000} & \underline{0.758\stddev{0.008}} \\
 & NTP-GRU (F) & 0.597\stddev{0.001} & 0.469\stddev{0.000} & \underline{0.405\stddev{0.000}} & 0.654\stddev{0.005} \\
\cmidrule{2-6}
 & Concatenation & \textbf{0.629\stddev{0.004}} & \textbf{0.488\stddev{0.000}} & \textbf{0.422\stddev{0.000}} & \textbf{0.760\stddev{0.006}} \\
 & PCA & 0.623\stddev{0.003} & 0.471\stddev{0.000} & 0.394\stddev{0.000} & 0.757\stddev{0.005} \\
 & CCA & 0.610\stddev{0.002} & 0.470\stddev{0.000} & 0.328\stddev{0.000} & 0.712\stddev{0.009} \\
 & KrossFuse & 0.623\stddev{0.004} & 0.442\stddev{0.000} & 0.371\stddev{0.001} & 0.684\stddev{0.011} \\
 & TuckerFactorConcat & 0.624\stddev{0.002} & \underline{0.481\stddev{0.000}} & 0.403\stddev{0.001} & 0.718\stddev{0.010} \\
\bottomrule
\end{tabular}
\end{table*}

\begin{table*}[tbp]
\caption{Fusion on AGE. The selection tasks are regression (CoLES) and classification (Slice-InfoNCE).}
\label{tab:fusion-age-3}
\small
\centering
\begin{tabular}{llcccc}
\toprule
 & & Classification & Regression & Forecasting & Anomaly \\
 & & accuracy & $R^2$ & $R^2$ & ROC-AUC \\
\midrule
\multirow{7}{*}{\rotatebox{90}{Linear probe}} & Slice-InfoNCE (C) & \textbf{0.630\stddev{0.000}} & 0.459\stddev{0.002} & 0.244\stddev{0.001} & 0.745\stddev{0.002} \\
 & CoLES (R) & 0.597\stddev{0.002} & \underline{0.511\stddev{0.001}} & \underline{0.385\stddev{0.002}} & 0.777\stddev{0.003} \\
\cmidrule{2-6}
 & Concatenation & \underline{0.625\stddev{0.003}} & \textbf{0.512\stddev{0.001}} & \textbf{0.389\stddev{0.001}} & 0.798\stddev{0.004} \\
 & PCA & 0.624\stddev{0.002} & 0.503\stddev{0.001} & 0.339\stddev{0.000} & 0.789\stddev{0.007} \\
 & CCA & 0.611\stddev{0.002} & 0.489\stddev{0.001} & 0.306\stddev{0.001} & \underline{0.803\stddev{0.004}} \\
 & KrossFuse & 0.624\stddev{0.007} & 0.486\stddev{0.001} & 0.267\stddev{0.000} & 0.731\stddev{0.005} \\
 & TuckerFactorConcat & 0.624\stddev{0.001} & 0.509\stddev{0.001} & 0.375\stddev{0.001} & \textbf{0.810\stddev{0.002}} \\
\midrule
\multirow{7}{*}{\rotatebox{90}{LightGBM}} & Slice-InfoNCE (C) & \underline{0.627\stddev{0.004}} & 0.472\stddev{0.001} & 0.399\stddev{0.000} & 0.758\stddev{0.008} \\
 & CoLES (R) & 0.599\stddev{0.004} & \textbf{0.520\stddev{0.000}} & \underline{0.409\stddev{0.001}} & 0.771\stddev{0.004} \\
\cmidrule{2-6}
 & Concatenation & \textbf{0.629\stddev{0.004}} & \underline{0.519\stddev{0.001}} & \textbf{0.423\stddev{0.000}} & \underline{0.804\stddev{0.007}} \\
 & PCA & 0.615\stddev{0.000} & 0.493\stddev{0.001} & 0.311\stddev{0.000} & 0.773\stddev{0.010} \\
 & CCA & 0.603\stddev{0.005} & 0.478\stddev{0.000} & 0.322\stddev{0.001} & 0.788\stddev{0.005} \\
 & KrossFuse & 0.624\stddev{0.004} & 0.494\stddev{0.000} & 0.278\stddev{0.000} & 0.704\stddev{0.004} \\
 & TuckerFactorConcat & 0.616\stddev{0.003} & 0.506\stddev{0.000} & 0.365\stddev{0.001} & \textbf{0.812\stddev{0.008}} \\
\bottomrule
\end{tabular}
\end{table*}

\begin{table*}[tbp]
\caption{Fusion on AGE. The selection tasks are regression (CoLES) and anomaly detection (JEPA). Dashes mark diverged CCA runs ($R^2 < -10$).}
\label{tab:fusion-age-4}
\small
\centering
\begin{tabular}{llcccc}
\toprule
 & & Classification & Regression & Forecasting & Anomaly \\
 & & accuracy & $R^2$ & $R^2$ & ROC-AUC \\
\midrule
\multirow{7}{*}{\rotatebox{90}{Linear probe}} & CoLES (R) & 0.597\stddev{0.002} & 0.511\stddev{0.001} & \underline{0.385\stddev{0.002}} & 0.777\stddev{0.003} \\
 & JEPA (A) & 0.442\stddev{0.007} & 0.378\stddev{0.003} & -0.011\stddev{0.008} & 0.982\stddev{0.000} \\
\cmidrule{2-6}
 & Concatenation & 0.588\stddev{0.001} & 0.507\stddev{0.002} & 0.370\stddev{0.002} & 0.984\stddev{0.000} \\
 & PCA & \textbf{0.605\stddev{0.001}} & \textbf{0.516\stddev{0.001}} & \textbf{0.387\stddev{0.002}} & \underline{0.991\stddev{0.000}} \\
 & CCA & 0.581\stddev{0.003} & --- & --- & 0.966\stddev{0.003} \\
 & KrossFuse & 0.592\stddev{0.002} & 0.501\stddev{0.003} & 0.361\stddev{0.003} & 0.974\stddev{0.001} \\
 & TuckerFactorConcat & \underline{0.605\stddev{0.004}} & \underline{0.513\stddev{0.002}} & 0.364\stddev{0.005} & \textbf{0.991\stddev{0.000}} \\
\midrule
\multirow{7}{*}{\rotatebox{90}{LightGBM}} & CoLES (R) & \underline{0.599\stddev{0.004}} & \textbf{0.520\stddev{0.000}} & \textbf{0.409\stddev{0.001}} & 0.771\stddev{0.004} \\
 & JEPA (A) & 0.486\stddev{0.002} & 0.376\stddev{0.001} & -0.058\stddev{0.003} & \underline{0.988\stddev{0.000}} \\
\cmidrule{2-6}
 & Concatenation & \textbf{0.603\stddev{0.004}} & \underline{0.514\stddev{0.001}} & \underline{0.403\stddev{0.001}} & 0.987\stddev{0.000} \\
 & PCA & 0.593\stddev{0.005} & 0.498\stddev{0.001} & 0.316\stddev{0.001} & 0.981\stddev{0.000} \\
 & CCA & 0.569\stddev{0.002} & 0.450\stddev{0.001} & 0.194\stddev{0.001} & 0.948\stddev{0.002} \\
 & KrossFuse & 0.587\stddev{0.001} & 0.505\stddev{0.001} & 0.307\stddev{0.000} & 0.976\stddev{0.001} \\
 & TuckerFactorConcat & 0.587\stddev{0.004} & 0.500\stddev{0.000} & 0.349\stddev{0.000} & \textbf{0.991\stddev{0.000}} \\
\bottomrule
\end{tabular}
\end{table*}

\begin{table*}[tbp]
\caption{Fusion on AGE. The selection tasks are forecasting (NTP-GRU) and anomaly detection (JEPA). Dashes mark diverged CCA runs ($R^2 < -10$).}
\label{tab:fusion-age-6}
\small
\centering
\begin{tabular}{llcccc}
\toprule
 & & Classification & Regression & Forecasting & Anomaly \\
 & & accuracy & $R^2$ & $R^2$ & ROC-AUC \\
\midrule
\multirow{7}{*}{\rotatebox{90}{Linear probe}} & JEPA (A) & 0.442\stddev{0.007} & 0.378\stddev{0.003} & -0.011\stddev{0.008} & 0.982\stddev{0.000} \\
 & NTP-GRU (F) & 0.602\stddev{0.003} & 0.491\stddev{0.000} & \underline{0.411\stddev{0.002}} & 0.673\stddev{0.006} \\
\cmidrule{2-6}
 & Concatenation & \underline{0.614\stddev{0.004}} & 0.492\stddev{0.000} & 0.410\stddev{0.001} & 0.985\stddev{0.000} \\
 & PCA & \textbf{0.616\stddev{0.001}} & \textbf{0.499\stddev{0.001}} & \textbf{0.412\stddev{0.000}} & \textbf{0.991\stddev{0.001}} \\
 & CCA & 0.579\stddev{0.009} & --- & --- & 0.947\stddev{0.008} \\
 & KrossFuse & 0.610\stddev{0.002} & 0.473\stddev{0.001} & 0.402\stddev{0.001} & 0.969\stddev{0.001} \\
 & TuckerFactorConcat & \textbf{0.616\stddev{0.004}} & \underline{0.497\stddev{0.001}} & 0.411\stddev{0.001} & \underline{0.990\stddev{0.001}} \\
\midrule
\multirow{7}{*}{\rotatebox{90}{LightGBM}} & JEPA (A) & 0.486\stddev{0.002} & 0.376\stddev{0.001} & -0.058\stddev{0.003} & \underline{0.988\stddev{0.000}} \\
 & NTP-GRU (F) & 0.597\stddev{0.001} & 0.469\stddev{0.000} & \textbf{0.405\stddev{0.000}} & 0.654\stddev{0.005} \\
\cmidrule{2-6}
 & Concatenation & \textbf{0.610\stddev{0.005}} & \textbf{0.476\stddev{0.000}} & \underline{0.404\stddev{0.000}} & 0.987\stddev{0.000} \\
 & PCA & \underline{0.605\stddev{0.004}} & \underline{0.470\stddev{0.001}} & 0.397\stddev{0.000} & 0.980\stddev{0.000} \\
 & CCA & 0.580\stddev{0.003} & 0.441\stddev{0.000} & 0.132\stddev{0.002} & 0.938\stddev{0.002} \\
 & KrossFuse & 0.604\stddev{0.001} & 0.466\stddev{0.000} & 0.401\stddev{0.000} & 0.927\stddev{0.001} \\
 & TuckerFactorConcat & 0.602\stddev{0.005} & 0.468\stddev{0.000} & 0.397\stddev{0.001} & \textbf{0.991\stddev{0.000}} \\
\bottomrule
\end{tabular}
\end{table*}

\begin{table*}[tbp]
\caption{Fusion on Rossmann. The selection tasks are classification (Slice-InfoNCE) and anomaly detection (CoLES).}
\label{tab:fusion-rossman-1}
\small
\centering
\begin{tabular}{llcccc}
\toprule
 & & Classification & Regression & Forecasting & Anomaly \\
 & & accuracy & $R^2$ & $R^2$ & ROC-AUC \\
\midrule
\multirow{7}{*}{\rotatebox{90}{Linear probe}} & Slice-InfoNCE (C) & 0.729\stddev{0.022} & \textbf{0.951\stddev{0.000}} & -0.606\stddev{0.000} & \underline{0.901\stddev{0.001}} \\
 & CoLES (A) & 0.688\stddev{0.000} & \underline{0.945\stddev{0.003}} & \underline{0.053\stddev{0.000}} & \textbf{0.904\stddev{0.001}} \\
\cmidrule{2-6}
 & Concatenation & 0.720\stddev{0.021} & 0.936\stddev{0.002} & \textbf{0.138\stddev{0.000}} & 0.884\stddev{0.001} \\
 & PCA & 0.711\stddev{0.021} & 0.933\stddev{0.001} & -2.049\stddev{0.000} & 0.865\stddev{0.002} \\
 & CCA & 0.170\stddev{0.009} & -2.801\stddev{0.065} & -2.018\stddev{0.003} & 0.659\stddev{0.003} \\
 & KrossFuse & \textbf{0.744\stddev{0.014}} & 0.918\stddev{0.002} & -0.915\stddev{0.000} & 0.882\stddev{0.001} \\
 & TuckerFactorConcat & \underline{0.735\stddev{0.014}} & 0.932\stddev{0.001} & -1.775\stddev{0.000} & 0.868\stddev{0.002} \\
\midrule
\multirow{7}{*}{\rotatebox{90}{LightGBM}} & Slice-InfoNCE (C) & 0.756\stddev{0.005} & \underline{0.961\stddev{0.000}} & 0.229\stddev{0.002} & 0.894\stddev{0.002} \\
 & CoLES (A) & \textbf{0.768\stddev{0.009}} & \textbf{0.970\stddev{0.001}} & \textbf{0.632\stddev{0.010}} & \underline{0.898\stddev{0.003}} \\
\cmidrule{2-6}
 & Concatenation & 0.744\stddev{0.005} & 0.960\stddev{0.000} & 0.224\stddev{0.003} & \textbf{0.899\stddev{0.002}} \\
 & PCA & 0.726\stddev{0.005} & 0.944\stddev{0.001} & \underline{0.248\stddev{0.002}} & 0.879\stddev{0.004} \\
 & CCA & 0.577\stddev{0.014} & 0.175\stddev{0.028} & -0.042\stddev{0.023} & 0.703\stddev{0.006} \\
 & KrossFuse & \underline{0.765\stddev{0.021}} & 0.910\stddev{0.003} & 0.238\stddev{0.004} & 0.891\stddev{0.003} \\
 & TuckerFactorConcat & 0.726\stddev{0.005} & 0.956\stddev{0.000} & 0.247\stddev{0.001} & 0.891\stddev{0.002} \\
\bottomrule
\end{tabular}
\end{table*}

\begin{table*}[tbp]
\caption{Fusion on Rossmann. The selection tasks are classification (Slice-InfoNCE) and forecasting (JEPA).}
\label{tab:fusion-rossman-2}
\small
\centering
\begin{tabular}{llcccc}
\toprule
 & & Classification & Regression & Forecasting & Anomaly \\
 & & accuracy & $R^2$ & $R^2$ & ROC-AUC \\
\midrule
\multirow{7}{*}{\rotatebox{90}{Linear probe}} & Slice-InfoNCE (C) & 0.729\stddev{0.022} & \underline{0.951\stddev{0.000}} & -0.606\stddev{0.000} & \underline{0.901\stddev{0.001}} \\
 & JEPA (F) & 0.488\stddev{0.065} & 0.920\stddev{0.001} & \textbf{0.225\stddev{0.000}} & 0.789\stddev{0.015} \\
\cmidrule{2-6}
 & Concatenation & \underline{0.747\stddev{0.019}} & \textbf{0.952\stddev{0.001}} & \underline{0.190\stddev{0.000}} & \textbf{0.902\stddev{0.002}} \\
 & PCA & 0.708\stddev{0.014} & 0.947\stddev{0.000} & -2.041\stddev{0.000} & 0.882\stddev{0.001} \\
 & CCA & 0.223\stddev{0.039} & 0.651\stddev{0.008} & -2.071\stddev{0.001} & 0.806\stddev{0.007} \\
 & KrossFuse & \textbf{0.750\stddev{0.015}} & 0.937\stddev{0.003} & 0.052\stddev{0.001} & 0.886\stddev{0.005} \\
 & TuckerFactorConcat & 0.690\stddev{0.111} & 0.947\stddev{0.000} & -1.053\stddev{0.001} & 0.886\stddev{0.001} \\
\midrule
\multirow{7}{*}{\rotatebox{90}{LightGBM}} & Slice-InfoNCE (C) & 0.756\stddev{0.005} & \textbf{0.961\stddev{0.000}} & 0.229\stddev{0.002} & 0.894\stddev{0.002} \\
 & JEPA (F) & 0.741\stddev{0.024} & 0.924\stddev{0.000} & 0.225\stddev{0.001} & 0.802\stddev{0.003} \\
\cmidrule{2-6}
 & Concatenation & 0.747\stddev{0.005} & \underline{0.958\stddev{0.000}} & 0.230\stddev{0.002} & \underline{0.894\stddev{0.002}} \\
 & PCA & 0.747\stddev{0.010} & 0.946\stddev{0.002} & \underline{0.242\stddev{0.001}} & 0.887\stddev{0.004} \\
 & CCA & 0.658\stddev{0.010} & 0.529\stddev{0.005} & 0.138\stddev{0.003} & 0.834\stddev{0.002} \\
 & KrossFuse & \underline{0.765\stddev{0.010}} & 0.915\stddev{0.001} & 0.236\stddev{0.001} & \textbf{0.896\stddev{0.001}} \\
 & TuckerFactorConcat & \textbf{0.768\stddev{0.009}} & 0.953\stddev{0.000} & \textbf{0.242\stddev{0.000}} & 0.871\stddev{0.005} \\
\bottomrule
\end{tabular}
\end{table*}

\begin{table*}[tbp]
\caption{Fusion on Rossmann. The selection tasks are regression (CoLES) and classification (Slice-InfoNCE).}
\label{tab:fusion-rossman-3}
\small
\centering
\begin{tabular}{llcccc}
\toprule
 & & Classification & Regression & Forecasting & Anomaly \\
 & & accuracy & $R^2$ & $R^2$ & ROC-AUC \\
\midrule
\multirow{7}{*}{\rotatebox{90}{Linear probe}} & Slice-InfoNCE (C) & \textbf{0.729\stddev{0.022}} & 0.951\stddev{0.000} & \underline{-0.606\stddev{0.000}} & \textbf{0.901\stddev{0.001}} \\
 & CoLES (R) & 0.637\stddev{0.066} & \underline{0.972\stddev{0.001}} & -1.032\stddev{0.000} & \underline{0.747\stddev{0.001}} \\
\cmidrule{2-6}
 & Concatenation & \underline{0.688\stddev{0.018}} & 0.966\stddev{0.000} & \textbf{-0.163\stddev{0.000}} & 0.713\stddev{0.007} \\
 & PCA & 0.604\stddev{0.054} & 0.964\stddev{0.000} & -2.062\stddev{0.000} & 0.638\stddev{0.005} \\
 & CCA & 0.208\stddev{0.014} & 0.573\stddev{0.001} & -2.062\stddev{0.000} & 0.722\stddev{0.012} \\
 & KrossFuse & 0.583\stddev{0.055} & 0.933\stddev{0.001} & -1.615\stddev{0.000} & 0.716\stddev{0.004} \\
 & TuckerFactorConcat & 0.601\stddev{0.036} & \textbf{0.974\stddev{0.000}} & -1.903\stddev{0.000} & 0.737\stddev{0.004} \\
\midrule
\multirow{7}{*}{\rotatebox{90}{LightGBM}} & Slice-InfoNCE (C) & \underline{0.756\stddev{0.005}} & 0.961\stddev{0.000} & 0.229\stddev{0.002} & \textbf{0.894\stddev{0.002}} \\
 & CoLES (R) & 0.747\stddev{0.010} & \textbf{0.980\stddev{0.000}} & \textbf{0.845\stddev{0.001}} & \underline{0.867\stddev{0.001}} \\
\cmidrule{2-6}
 & Concatenation & \textbf{0.759\stddev{0.009}} & 0.966\stddev{0.001} & \underline{0.843\stddev{0.001}} & 0.706\stddev{0.006} \\
 & PCA & 0.717\stddev{0.014} & 0.867\stddev{0.004} & 0.621\stddev{0.003} & 0.583\stddev{0.004} \\
 & CCA & 0.592\stddev{0.010} & 0.613\stddev{0.002} & 0.500\stddev{0.001} & 0.769\stddev{0.002} \\
 & KrossFuse & 0.717\stddev{0.005} & 0.927\stddev{0.001} & 0.624\stddev{0.001} & 0.643\stddev{0.006} \\
 & TuckerFactorConcat & 0.738\stddev{0.005} & \underline{0.967\stddev{0.001}} & 0.817\stddev{0.002} & 0.785\stddev{0.002} \\
\bottomrule
\end{tabular}
\end{table*}

\begin{table*}[tbp]
\caption{Fusion on Rossmann. The selection tasks are regression (CoLES) and anomaly detection (CoLES).}
\label{tab:fusion-rossman-4}
\small
\centering
\begin{tabular}{llcccc}
\toprule
 & & Classification & Regression & Forecasting & Anomaly \\
 & & accuracy & $R^2$ & $R^2$ & ROC-AUC \\
\midrule
\multirow{7}{*}{\rotatebox{90}{Linear probe}} & CoLES (A) & \underline{0.688\stddev{0.000}} & 0.945\stddev{0.003} & \underline{0.053\stddev{0.000}} & 0.904\stddev{0.001} \\
 & CoLES (R) & 0.637\stddev{0.066} & \textbf{0.972\stddev{0.001}} & -1.032\stddev{0.000} & 0.747\stddev{0.001} \\
\cmidrule{2-6}
 & Concatenation & \textbf{0.702\stddev{0.021}} & 0.935\stddev{0.002} & \textbf{0.097\stddev{0.000}} & 0.912\stddev{0.002} \\
 & PCA & 0.676\stddev{0.029} & 0.918\stddev{0.002} & -2.056\stddev{0.000} & \textbf{0.920\stddev{0.001}} \\
 & CCA & 0.262\stddev{0.031} & 0.938\stddev{0.001} & -2.055\stddev{0.002} & 0.881\stddev{0.005} \\
 & KrossFuse & 0.682\stddev{0.019} & \underline{0.959\stddev{0.001}} & -1.059\stddev{0.000} & 0.898\stddev{0.001} \\
 & TuckerFactorConcat & 0.598\stddev{0.086} & 0.936\stddev{0.001} & -1.818\stddev{0.000} & \underline{0.920\stddev{0.001}} \\
\midrule
\multirow{7}{*}{\rotatebox{90}{LightGBM}} & CoLES (A) & \underline{0.768\stddev{0.009}} & 0.970\stddev{0.001} & 0.632\stddev{0.010} & 0.898\stddev{0.003} \\
 & CoLES (R) & 0.747\stddev{0.010} & \textbf{0.980\stddev{0.000}} & \textbf{0.845\stddev{0.001}} & 0.867\stddev{0.001} \\
\cmidrule{2-6}
 & Concatenation & \textbf{0.771\stddev{0.014}} & 0.971\stddev{0.000} & 0.740\stddev{0.003} & \underline{0.904\stddev{0.003}} \\
 & PCA & 0.756\stddev{0.010} & 0.956\stddev{0.001} & 0.725\stddev{0.001} & \textbf{0.909\stddev{0.002}} \\
 & CCA & 0.637\stddev{0.005} & 0.970\stddev{0.000} & 0.758\stddev{0.001} & 0.874\stddev{0.006} \\
 & KrossFuse & 0.762\stddev{0.010} & \underline{0.975\stddev{0.000}} & 0.776\stddev{0.001} & 0.904\stddev{0.000} \\
 & TuckerFactorConcat & 0.756\stddev{0.005} & 0.958\stddev{0.000} & \underline{0.818\stddev{0.002}} & 0.904\stddev{0.001} \\
\bottomrule
\end{tabular}
\end{table*}

\begin{table*}[tbp]
\caption{Fusion on Rossmann. The selection tasks are regression (CoLES) and forecasting (JEPA).}
\label{tab:fusion-rossman-5}
\small
\centering
\begin{tabular}{llcccc}
\toprule
 & & Classification & Regression & Forecasting & Anomaly \\
 & & accuracy & $R^2$ & $R^2$ & ROC-AUC \\
\midrule
\multirow{7}{*}{\rotatebox{90}{Linear probe}} & CoLES (R) & 0.637\stddev{0.066} & 0.972\stddev{0.001} & -1.032\stddev{0.000} & 0.747\stddev{0.001} \\
 & JEPA (F) & 0.488\stddev{0.065} & 0.920\stddev{0.001} & \underline{0.225\stddev{0.000}} & 0.789\stddev{0.015} \\
\cmidrule{2-6}
 & Concatenation & \underline{0.693\stddev{0.010}} & \underline{0.974\stddev{0.000}} & \textbf{0.233\stddev{0.000}} & 0.766\stddev{0.002} \\
 & PCA & 0.304\stddev{0.082} & 0.924\stddev{0.001} & -1.995\stddev{0.000} & \textbf{0.892\stddev{0.001}} \\
 & CCA & 0.253\stddev{0.068} & 0.971\stddev{0.000} & -2.057\stddev{0.001} & 0.882\stddev{0.004} \\
 & KrossFuse & \textbf{0.702\stddev{0.005}} & \textbf{0.977\stddev{0.001}} & 0.050\stddev{0.000} & 0.787\stddev{0.003} \\
 & TuckerFactorConcat & 0.571\stddev{0.015} & 0.951\stddev{0.001} & -1.097\stddev{0.001} & \underline{0.887\stddev{0.001}} \\
\midrule
\multirow{7}{*}{\rotatebox{90}{LightGBM}} & CoLES (R) & 0.747\stddev{0.010} & \textbf{0.980\stddev{0.000}} & \underline{0.845\stddev{0.001}} & 0.867\stddev{0.001} \\
 & JEPA (F) & 0.741\stddev{0.024} & 0.924\stddev{0.000} & 0.225\stddev{0.001} & 0.802\stddev{0.003} \\
\cmidrule{2-6}
 & Concatenation & \underline{0.753\stddev{0.005}} & 0.976\stddev{0.000} & \textbf{0.846\stddev{0.001}} & 0.861\stddev{0.002} \\
 & PCA & \textbf{0.774\stddev{0.014}} & 0.944\stddev{0.001} & 0.776\stddev{0.001} & 0.874\stddev{0.003} \\
 & CCA & 0.649\stddev{0.022} & \underline{0.977\stddev{0.000}} & 0.629\stddev{0.002} & \textbf{0.898\stddev{0.003}} \\
 & KrossFuse & 0.750\stddev{0.009} & 0.975\stddev{0.000} & 0.805\stddev{0.001} & 0.841\stddev{0.002} \\
 & TuckerFactorConcat & 0.750\stddev{0.009} & 0.961\stddev{0.000} & 0.824\stddev{0.001} & \underline{0.881\stddev{0.004}} \\
\bottomrule
\end{tabular}
\end{table*}

\begin{table*}[tbp]
\caption{Fusion on Rossmann. The selection tasks are forecasting (JEPA) and anomaly detection (CoLES).}
\label{tab:fusion-rossman-6}
\small
\centering
\begin{tabular}{llcccc}
\toprule
 & & Classification & Regression & Forecasting & Anomaly \\
 & & accuracy & $R^2$ & $R^2$ & ROC-AUC \\
\midrule
\multirow{7}{*}{\rotatebox{90}{Linear probe}} & CoLES (A) & 0.688\stddev{0.000} & 0.945\stddev{0.003} & 0.053\stddev{0.000} & 0.904\stddev{0.001} \\
 & JEPA (F) & 0.488\stddev{0.065} & 0.920\stddev{0.001} & \underline{0.225\stddev{0.000}} & 0.789\stddev{0.015} \\
\cmidrule{2-6}
 & Concatenation & \underline{0.702\stddev{0.027}} & 0.936\stddev{0.002} & 0.138\stddev{0.000} & 0.884\stddev{0.001} \\
 & PCA & 0.637\stddev{0.014} & 0.939\stddev{0.003} & -1.989\stddev{0.000} & \textbf{0.917\stddev{0.002}} \\
 & CCA & 0.244\stddev{0.059} & \textbf{0.954\stddev{0.003}} & -2.047\stddev{0.002} & 0.824\stddev{0.026} \\
 & KrossFuse & \textbf{0.723\stddev{0.009}} & \underline{0.952\stddev{0.004}} & \textbf{0.241\stddev{0.000}} & 0.906\stddev{0.000} \\
 & TuckerFactorConcat & 0.625\stddev{0.101} & 0.944\stddev{0.002} & -0.983\stddev{0.001} & \underline{0.917\stddev{0.002}} \\
\midrule
\multirow{7}{*}{\rotatebox{90}{LightGBM}} & CoLES (A) & \textbf{0.768\stddev{0.009}} & \textbf{0.970\stddev{0.001}} & 0.632\stddev{0.010} & 0.898\stddev{0.003} \\
 & JEPA (F) & 0.741\stddev{0.024} & 0.924\stddev{0.000} & 0.225\stddev{0.001} & 0.802\stddev{0.003} \\
\cmidrule{2-6}
 & Concatenation & 0.750\stddev{0.015} & 0.960\stddev{0.000} & 0.224\stddev{0.003} & \underline{0.899\stddev{0.002}} \\
 & PCA & 0.750\stddev{0.018} & 0.957\stddev{0.000} & 0.661\stddev{0.003} & 0.898\stddev{0.003} \\
 & CCA & 0.565\stddev{0.026} & 0.757\stddev{0.154} & 0.406\stddev{0.032} & 0.872\stddev{0.005} \\
 & KrossFuse & \underline{0.753\stddev{0.005}} & \underline{0.966\stddev{0.000}} & \textbf{0.691\stddev{0.000}} & \textbf{0.913\stddev{0.001}} \\
 & TuckerFactorConcat & 0.741\stddev{0.000} & 0.956\stddev{0.000} & \underline{0.670\stddev{0.001}} & 0.892\stddev{0.002} \\
\bottomrule
\end{tabular}
\end{table*}
\begin{table*}[tbp]
\caption{Fusion on Retail. The selection tasks are classification (Slice-InfoNCE) and forecasting (Mask-InfoNCE).}
\label{tab:fusion-x5-retail-1}
\small
\centering
\begin{tabular}{llcccc}
\toprule
 & & Classification & Regression & Forecasting & Anomaly \\
 & & accuracy & $R^2$ & $R^2$ & ROC-AUC \\
\midrule
\multirow{7}{*}{\rotatebox{90}{Linear probe}} & Slice-InfoNCE (C) & \underline{0.517\stddev{0.005}} & 0.145\stddev{0.002} & 0.309\stddev{0.007} & \textbf{0.680\stddev{0.006}} \\
 & Mask-InfoNCE (F) & 0.312\stddev{0.003} & 0.045\stddev{0.006} & \textbf{0.371\stddev{0.001}} & 0.643\stddev{0.001} \\
\cmidrule{2-6}
 & Concatenation & 0.511\stddev{0.000} & \textbf{0.169\stddev{0.008}} & 0.222\stddev{0.069} & 0.665\stddev{0.011} \\
 & PCA & \textbf{0.517\stddev{0.001}} & \underline{0.169\stddev{0.003}} & 0.314\stddev{0.007} & \underline{0.679\stddev{0.001}} \\
 & CCA & 0.442\stddev{0.002} & 0.007\stddev{0.001} & -0.074\stddev{0.005} & 0.607\stddev{0.004} \\
 & KrossFuse & 0.448\stddev{0.003} & 0.134\stddev{0.001} & 0.091\stddev{0.004} & 0.613\stddev{0.003} \\
 & TuckerFactorConcat & 0.514\stddev{0.002} & 0.166\stddev{0.001} & \underline{0.319\stddev{0.005}} & 0.679\stddev{0.001} \\
\midrule
\multirow{7}{*}{\rotatebox{90}{LightGBM}} & Slice-InfoNCE (C) & \textbf{0.525\stddev{0.002}} & 0.158\stddev{0.001} & \textbf{0.481\stddev{0.002}} & \textbf{0.677\stddev{0.000}} \\
 & Mask-InfoNCE (F) & 0.325\stddev{0.001} & 0.061\stddev{0.000} & \underline{0.374\stddev{0.000}} & 0.625\stddev{0.001} \\
\cmidrule{2-6}
 & Concatenation & \underline{0.519\stddev{0.006}} & \textbf{0.171\stddev{0.000}} & 0.272\stddev{0.183} & \underline{0.674\stddev{0.017}} \\
 & PCA & 0.506\stddev{0.001} & 0.170\stddev{0.001} & 0.300\stddev{0.001} & 0.663\stddev{0.004} \\
 & CCA & 0.432\stddev{0.006} & 0.073\stddev{0.000} & 0.066\stddev{0.000} & 0.584\stddev{0.013} \\
 & KrossFuse & 0.480\stddev{0.004} & 0.161\stddev{0.000} & 0.199\stddev{0.001} & 0.636\stddev{0.003} \\
 & TuckerFactorConcat & 0.511\stddev{0.003} & \underline{0.170\stddev{0.000}} & 0.333\stddev{0.001} & 0.666\stddev{0.005} \\
\bottomrule
\end{tabular}
\end{table*}

\begin{table*}[tbp]
\caption{Fusion on Retail. The selection tasks are classification (Slice-InfoNCE) and anomaly detection (CoLES).}
\label{tab:fusion-x5-retail-2}
\small
\centering
\begin{tabular}{llcccc}
\toprule
 & & Classification & Regression & Forecasting & Anomaly \\
 & & accuracy & $R^2$ & $R^2$ & ROC-AUC \\
\midrule
\multirow{7}{*}{\rotatebox{90}{Linear probe}} & Slice-InfoNCE (C) & 0.517\stddev{0.005} & 0.145\stddev{0.002} & 0.309\stddev{0.007} & 0.680\stddev{0.006} \\
 & CoLES (A) & 0.502\stddev{0.005} & 0.052\stddev{0.004} & 0.271\stddev{0.003} & 0.681\stddev{0.003} \\
\cmidrule{2-6}
 & Concatenation & \underline{0.520\stddev{0.001}} & 0.141\stddev{0.008} & \underline{0.360\stddev{0.007}} & 0.678\stddev{0.002} \\
 & PCA & 0.516\stddev{0.002} & \underline{0.146\stddev{0.002}} & 0.321\stddev{0.009} & \textbf{0.686\stddev{0.002}} \\
 & CCA & 0.513\stddev{0.002} & 0.104\stddev{0.004} & 0.330\stddev{0.005} & 0.681\stddev{0.002} \\
 & KrossFuse & 0.511\stddev{0.003} & \textbf{0.153\stddev{0.001}} & 0.259\stddev{0.005} & 0.674\stddev{0.001} \\
 & TuckerFactorConcat & \textbf{0.520\stddev{0.002}} & 0.139\stddev{0.001} & \textbf{0.365\stddev{0.002}} & \underline{0.683\stddev{0.000}} \\
\midrule
\multirow{7}{*}{\rotatebox{90}{LightGBM}} & Slice-InfoNCE (C) & \textbf{0.525\stddev{0.002}} & \textbf{0.158\stddev{0.001}} & \underline{0.481\stddev{0.002}} & 0.677\stddev{0.000} \\
 & CoLES (A) & 0.498\stddev{0.001} & 0.051\stddev{0.000} & 0.371\stddev{0.001} & 0.674\stddev{0.003} \\
\cmidrule{2-6}
 & Concatenation & \underline{0.517\stddev{0.004}} & \underline{0.155\stddev{0.000}} & \textbf{0.530\stddev{0.001}} & 0.679\stddev{0.001} \\
 & PCA & 0.512\stddev{0.002} & 0.139\stddev{0.001} & 0.324\stddev{0.000} & \textbf{0.682\stddev{0.003}} \\
 & CCA & 0.497\stddev{0.001} & 0.112\stddev{0.000} & 0.269\stddev{0.001} & 0.673\stddev{0.003} \\
 & KrossFuse & 0.501\stddev{0.003} & 0.147\stddev{0.000} & 0.271\stddev{0.000} & 0.676\stddev{0.002} \\
 & TuckerFactorConcat & 0.515\stddev{0.003} & 0.141\stddev{0.001} & 0.359\stddev{0.001} & \underline{0.680\stddev{0.003}} \\
\bottomrule
\end{tabular}
\end{table*}

\begin{table*}[tbp]
\caption{Fusion on Retail. The selection tasks are forecasting (Mask-InfoNCE) and anomaly detection (CoLES).}
\label{tab:fusion-x5-retail-3}
\small
\centering
\begin{tabular}{llcccc}
\toprule
 & & Classification & Regression & Forecasting & Anomaly \\
 & & accuracy & $R^2$ & $R^2$ & ROC-AUC \\
\midrule
\multirow{7}{*}{\rotatebox{90}{Linear probe}} & Mask-InfoNCE (F) & 0.312\stddev{0.003} & 0.045\stddev{0.006} & \underline{0.371\stddev{0.001}} & \underline{0.643\stddev{0.001}} \\
 & CoLES (A) & \textbf{0.502\stddev{0.005}} & 0.052\stddev{0.004} & 0.271\stddev{0.003} & \textbf{0.681\stddev{0.003}} \\
\cmidrule{2-6}
 & Concatenation & 0.312\stddev{0.009} & \textbf{0.143\stddev{0.002}} & \textbf{0.383\stddev{0.007}} & 0.642\stddev{0.001} \\
 & PCA & \underline{0.318\stddev{0.004}} & \underline{0.137\stddev{0.003}} & 0.309\stddev{0.004} & 0.640\stddev{0.004} \\
 & CCA & 0.295\stddev{0.001} & 0.049\stddev{0.001} & 0.110\stddev{0.001} & 0.575\stddev{0.003} \\
 & KrossFuse & 0.300\stddev{0.006} & 0.107\stddev{0.002} & 0.187\stddev{0.002} & 0.614\stddev{0.003} \\
 & TuckerFactorConcat & 0.309\stddev{0.005} & 0.133\stddev{0.001} & 0.270\stddev{0.002} & 0.635\stddev{0.006} \\
\midrule
\multirow{7}{*}{\rotatebox{90}{LightGBM}} & Mask-InfoNCE (F) & \underline{0.325\stddev{0.001}} & 0.061\stddev{0.000} & \underline{0.374\stddev{0.000}} & 0.625\stddev{0.001} \\
 & CoLES (A) & \textbf{0.498\stddev{0.001}} & 0.051\stddev{0.000} & 0.371\stddev{0.001} & \textbf{0.674\stddev{0.003}} \\
\cmidrule{2-6}
 & Concatenation & 0.323\stddev{0.004} & \textbf{0.123\stddev{0.000}} & \textbf{0.379\stddev{0.001}} & 0.623\stddev{0.003} \\
 & PCA & 0.304\stddev{0.002} & 0.119\stddev{0.000} & 0.326\stddev{0.001} & 0.624\stddev{0.001} \\
 & CCA & 0.299\stddev{0.003} & 0.112\stddev{0.001} & 0.167\stddev{0.000} & 0.581\stddev{0.008} \\
 & KrossFuse & 0.300\stddev{0.002} & 0.112\stddev{0.000} & 0.211\stddev{0.001} & 0.614\stddev{0.002} \\
 & TuckerFactorConcat & 0.300\stddev{0.004} & \underline{0.122\stddev{0.000}} & 0.304\stddev{0.001} & \underline{0.626\stddev{0.002}} \\
\bottomrule
\end{tabular}
\end{table*}

\begin{table*}[tbp]
\caption{Fusion on Retail. The selection tasks are regression (CoLES) and classification (Slice-InfoNCE).}
\label{tab:fusion-x5-retail-4}
\small
\centering
\begin{tabular}{llcccc}
\toprule
 & & Classification & Regression & Forecasting & Anomaly \\
 & & accuracy & $R^2$ & $R^2$ & ROC-AUC \\
\midrule
\multirow{7}{*}{\rotatebox{90}{Linear probe}} & Slice-InfoNCE (C) & \textbf{0.517\stddev{0.005}} & 0.145\stddev{0.002} & \textbf{0.309\stddev{0.007}} & \textbf{0.680\stddev{0.006}} \\
 & CoLES (R) & 0.513\stddev{0.005} & 0.159\stddev{0.004} & 0.170\stddev{0.005} & \underline{0.676\stddev{0.001}} \\
\cmidrule{2-6}
 & Concatenation & 0.507\stddev{0.003} & \textbf{0.192\stddev{0.001}} & \underline{0.193\stddev{0.003}} & 0.663\stddev{0.004} \\
 & PCA & 0.496\stddev{0.004} & 0.146\stddev{0.000} & 0.129\stddev{0.002} & 0.658\stddev{0.003} \\
 & CCA & 0.385\stddev{0.006} & 0.033\stddev{0.002} & -0.016\stddev{0.002} & 0.580\stddev{0.003} \\
 & KrossFuse & 0.466\stddev{0.003} & 0.026\stddev{0.002} & 0.084\stddev{0.001} & 0.611\stddev{0.003} \\
 & TuckerFactorConcat & \underline{0.515\stddev{0.003}} & \underline{0.192\stddev{0.001}} & 0.158\stddev{0.005} & 0.670\stddev{0.002} \\
\midrule
\multirow{7}{*}{\rotatebox{90}{LightGBM}} & Slice-InfoNCE (C) & \textbf{0.525\stddev{0.002}} & 0.158\stddev{0.001} & \textbf{0.481\stddev{0.002}} & \textbf{0.677\stddev{0.000}} \\
 & CoLES (R) & \underline{0.515\stddev{0.002}} & 0.169\stddev{0.000} & 0.165\stddev{0.000} & \underline{0.658\stddev{0.005}} \\
\cmidrule{2-6}
 & Concatenation & 0.507\stddev{0.001} & \underline{0.188\stddev{0.001}} & \underline{0.173\stddev{0.001}} & 0.651\stddev{0.003} \\
 & PCA & 0.501\stddev{0.003} & 0.152\stddev{0.001} & 0.151\stddev{0.000} & 0.632\stddev{0.004} \\
 & CCA & 0.383\stddev{0.002} & 0.062\stddev{0.000} & 0.039\stddev{0.000} & 0.571\stddev{0.007} \\
 & KrossFuse & 0.479\stddev{0.003} & 0.091\stddev{0.001} & 0.128\stddev{0.001} & 0.628\stddev{0.005} \\
 & TuckerFactorConcat & 0.507\stddev{0.003} & \textbf{0.194\stddev{0.001}} & 0.158\stddev{0.001} & 0.658\stddev{0.006} \\
\bottomrule
\end{tabular}
\end{table*}

\begin{table*}[tbp]
\caption{Fusion on Retail. The selection tasks are regression (CoLES) and forecasting (Mask-InfoNCE).}
\label{tab:fusion-x5-retail-5}
\small
\centering
\begin{tabular}{llcccc}
\toprule
 & & Classification & Regression & Forecasting & Anomaly \\
 & & accuracy & $R^2$ & $R^2$ & ROC-AUC \\
\midrule
\multirow{7}{*}{\rotatebox{90}{Linear probe}} & Mask-InfoNCE (F) & 0.312\stddev{0.003} & 0.045\stddev{0.006} & \textbf{0.371\stddev{0.001}} & 0.643\stddev{0.001} \\
 & CoLES (R) & \textbf{0.513\stddev{0.005}} & 0.159\stddev{0.004} & 0.170\stddev{0.005} & \textbf{0.676\stddev{0.001}} \\
\cmidrule{2-6}
 & Concatenation & \underline{0.506\stddev{0.004}} & \textbf{0.174\stddev{0.001}} & \underline{0.179\stddev{0.015}} & \underline{0.664\stddev{0.008}} \\
 & PCA & 0.504\stddev{0.002} & \underline{0.173\stddev{0.001}} & 0.162\stddev{0.001} & 0.654\stddev{0.003} \\
 & CCA & 0.442\stddev{0.002} & 0.022\stddev{0.002} & -0.129\stddev{0.002} & 0.581\stddev{0.010} \\
 & KrossFuse & 0.474\stddev{0.002} & 0.103\stddev{0.002} & 0.098\stddev{0.001} & 0.609\stddev{0.002} \\
 & TuckerFactorConcat & 0.505\stddev{0.003} & 0.167\stddev{0.001} & 0.175\stddev{0.003} & 0.655\stddev{0.002} \\
\midrule
\multirow{7}{*}{\rotatebox{90}{LightGBM}} & Mask-InfoNCE (F) & 0.325\stddev{0.001} & 0.061\stddev{0.000} & \textbf{0.374\stddev{0.000}} & 0.625\stddev{0.001} \\
 & CoLES (R) & \textbf{0.515\stddev{0.002}} & \underline{0.169\stddev{0.000}} & 0.165\stddev{0.000} & \textbf{0.658\stddev{0.005}} \\
\cmidrule{2-6}
 & Concatenation & \underline{0.511\stddev{0.003}} & \textbf{0.170\stddev{0.001}} & \underline{0.166\stddev{0.000}} & \underline{0.655\stddev{0.001}} \\
 & PCA & 0.494\stddev{0.006} & 0.147\stddev{0.000} & 0.150\stddev{0.001} & 0.631\stddev{0.009} \\
 & CCA & 0.414\stddev{0.006} & 0.044\stddev{0.001} & 0.021\stddev{0.000} & 0.577\stddev{0.008} \\
 & KrossFuse & 0.488\stddev{0.007} & 0.141\stddev{0.000} & 0.142\stddev{0.000} & 0.646\stddev{0.004} \\
 & TuckerFactorConcat & 0.504\stddev{0.002} & 0.166\stddev{0.001} & 0.164\stddev{0.000} & 0.655\stddev{0.002} \\
\bottomrule
\end{tabular}
\end{table*}

\begin{table*}[tbp]
\caption{Fusion on Retail. The selection tasks are regression (CoLES) and anomaly detection (CoLES).}
\label{tab:fusion-x5-retail-6}
\small
\centering
\begin{tabular}{llcccc}
\toprule
 & & Classification & Regression & Forecasting & Anomaly \\
 & & accuracy & $R^2$ & $R^2$ & ROC-AUC \\
\midrule
\multirow{7}{*}{\rotatebox{90}{Linear probe}} & CoLES (A) & 0.502\stddev{0.005} & 0.052\stddev{0.004} & \textbf{0.271\stddev{0.003}} & \textbf{0.681\stddev{0.003}} \\
 & CoLES (R) & 0.513\stddev{0.005} & 0.159\stddev{0.004} & 0.170\stddev{0.005} & \underline{0.676\stddev{0.001}} \\
\cmidrule{2-6}
 & Concatenation & 0.513\stddev{0.002} & \underline{0.183\stddev{0.005}} & \underline{0.178\stddev{0.009}} & 0.674\stddev{0.001} \\
 & PCA & \textbf{0.518\stddev{0.002}} & \textbf{0.184\stddev{0.001}} & 0.136\stddev{0.004} & 0.673\stddev{0.001} \\
 & CCA & 0.394\stddev{0.004} & 0.023\stddev{0.001} & 0.003\stddev{0.004} & 0.576\stddev{0.005} \\
 & KrossFuse & 0.498\stddev{0.005} & 0.170\stddev{0.001} & 0.135\stddev{0.001} & 0.658\stddev{0.002} \\
 & TuckerFactorConcat & \underline{0.516\stddev{0.002}} & 0.179\stddev{0.002} & 0.138\stddev{0.004} & 0.667\stddev{0.001} \\
\midrule
\multirow{7}{*}{\rotatebox{90}{LightGBM}} & CoLES (A) & 0.498\stddev{0.001} & 0.051\stddev{0.000} & \textbf{0.371\stddev{0.001}} & \textbf{0.674\stddev{0.003}} \\
 & CoLES (R) & \textbf{0.515\stddev{0.002}} & 0.169\stddev{0.000} & 0.165\stddev{0.000} & \underline{0.658\stddev{0.005}} \\
\cmidrule{2-6}
 & Concatenation & \underline{0.514\stddev{0.002}} & \textbf{0.184\stddev{0.000}} & \underline{0.168\stddev{0.001}} & 0.654\stddev{0.007} \\
 & PCA & 0.509\stddev{0.001} & 0.180\stddev{0.001} & 0.153\stddev{0.000} & 0.653\stddev{0.005} \\
 & CCA & 0.397\stddev{0.004} & 0.065\stddev{0.001} & 0.037\stddev{0.001} & 0.563\stddev{0.013} \\
 & KrossFuse & 0.499\stddev{0.003} & 0.172\stddev{0.001} & 0.150\stddev{0.001} & 0.637\stddev{0.006} \\
 & TuckerFactorConcat & 0.506\stddev{0.002} & \underline{0.181\stddev{0.001}} & 0.152\stddev{0.001} & 0.652\stddev{0.004} \\
\bottomrule
\end{tabular}
\end{table*}

\end{document}